\pdfoutput=1
\documentclass[twoside,11pt]{article}
\usepackage[preprint]{jmlr2e}
\usepackage[utf8]{inputenc}
\usepackage[T1]{fontenc}
\usepackage{lmodern,microtype,booktabs,enumitem,xcolor}
\usepackage{amsmath,mathtools}
\usepackage{tikz}
\usetikzlibrary{arrows.meta,calc}
\usepackage{pgfplots}
\pgfplotsset{compat=1.17}
\hypersetup{colorlinks=true,allcolors=blue!50!black}
\definecolor{figblue}{HTML}{257DE0}
\definecolor{figorange}{HTML}{F47230}

\newtheorem{assumption}{Assumption}

\newcommand{\C}{\mathbb{C}}
\newcommand{\R}{\mathbb{R}}
\newcommand{\Z}{\mathbb{Z}}
\newcommand{\F}{\mathcal{F}}
\newcommand{\Fib}{\mathcal{I}_N}
\newcommand{\Rep}{\mathcal{R}}
\newcommand{\Npop}{\mathcal{N}_{\mathrm{pop}}}
\newcommand{\Ntr}{\mathcal{N}_{N}}
\newcommand{\Sg}{\mathcal{S}}
\newcommand{\Om}{\Omega}
\newcommand{\ev}{\mathrm{ev}_N}
\newcommand{\gopt}{g_{\mathrm{opt}}}
\newcommand{\grad}{\operatorname{grad}}
\newcommand{\Ker}{\operatorname{ker}}
\newcommand{\Ran}{\operatorname{Ran}}
\newcommand{\rank}{\operatorname{rank}}
\newcommand{\spn}{\operatorname{span}}
\newcommand{\tr}{\operatorname{tr}}

\newcommand{\ip}[2]{\langle #1,#2\rangle}
\newcommand{\norm}[1]{\lVert #1\rVert}
\newcommand{\abs}[1]{\lvert #1\rvert}
\newcommand{\xlow}{\underline{x}}
\newcommand{\ebar}{\bar\eta}
\newcommand{\fs}{f^\star}
\newcommand{\Lpop}{L_{\mathrm{pop}}}
\newcommand{\Kx}{K_{\cdot N}}

\ShortHeadings{Grokking on Interpolation Fibers}{Kim}
\firstpageno{1}

\begin{document}

\title{Grokking on Interpolation Fibers: Kernel Tracking and\\ Weight-Decay Clocks in Deep Nonlinear Networks}

\author{\name Taeyoung Kim \email taeyoungkim@kias.re.kr \\
       \addr Center for AI and Natural Sciences\\
       Korea Institute for Advanced Study\\
       Seoul 02455, Republic of Korea}
\maketitle
\thispagestyle{plain}

\begin{abstract}%
A neural network trained with weight decay can fit its training data early and generalize much later. This delay is known as grokking, and for deep nonlinear networks it is only partly understood. We study gradient flow with weight decay and derive an exact equation for the network function at every input. For homogeneous networks, the equation says that the function relaxes toward the kernel ridge predictor built from the current tangent kernel of the network. After the data are fitted, the test error therefore follows the error of this predictor, and it keeps falling only as long as the tangent kernel improves. We compute the relaxation rates at the end of training, the sample sizes at which the data leave no freedom in each layer, and bounds on the weight decay at which all weights collapse to zero. For analytic activations, finitely many samples determine every network that fits the data. For ReLU no finite number does, although the equation for the function remains valid along the nonsmooth flow. For modular addition, we solve the dynamics in closed form and prove that the tangent kernel ends up predicting the target. Experiments on small networks confirm the results.
\end{abstract}


\section{Introduction}\label{sec:intro}
A neural network trained with weight decay can fit its training data early and generalize much later. This delay, known as grokking, was first reported for small algorithmic data sets \citep{power2022grokking}. Later studies identified the features that appear during the transition \citep{nanda2023progress,gromov2023grokking}. The delay itself has been explained as a change from an early kernel phase to a late phase of feature learning \citep{kumar2024grokking} or of small weight norm \citep{lyu2024dichotomy,mohamadi2024why}, as norm minimization on the set of parameters that fit the data \citep{boursier2025grokking,musat2025geometry}, and, in linear models, as relaxation at the rate of weight decay \citep{kim2026clock}.

These works describe training in two phases. In the first phase, the loss drives the network to fit the data. In the second phase, the fit hardly changes, and weight decay moves the network slowly through the many solutions that fit the data equally well. For linear models, the second phase is well understood. For deep nonlinear networks, less is known about how the network function changes during this phase, how fast it changes, and where it ends. This paper studies these questions for gradient flow with weight decay.

\subsection{A Two-Parameter Example}\label{sec:toy}
The main ideas can be seen in a model with two parameters. The input is a vector $x=(x^{(1)},x^{(2)})\in\R^2$, where the superscript denotes the coordinate, and the model is
\begin{equation}\label{eq:toy}
f_\theta(x)=a_1^3\,x^{(1)}+a_2^3\,x^{(2)},\qquad\theta=(a_1,a_2).
\end{equation}
The numbers $a_1$ and $a_2$ are the trainable weights. The model is linear in $x$, and its coefficients are $\beta_1=a_1^3$ and $\beta_2=a_2^3$. We write $\beta=(\beta_1,\beta_2)$. As in a linear network with three layers, the output is of degree three in the weights. Models of this kind were studied by \citet{woodworth2020kernel}.

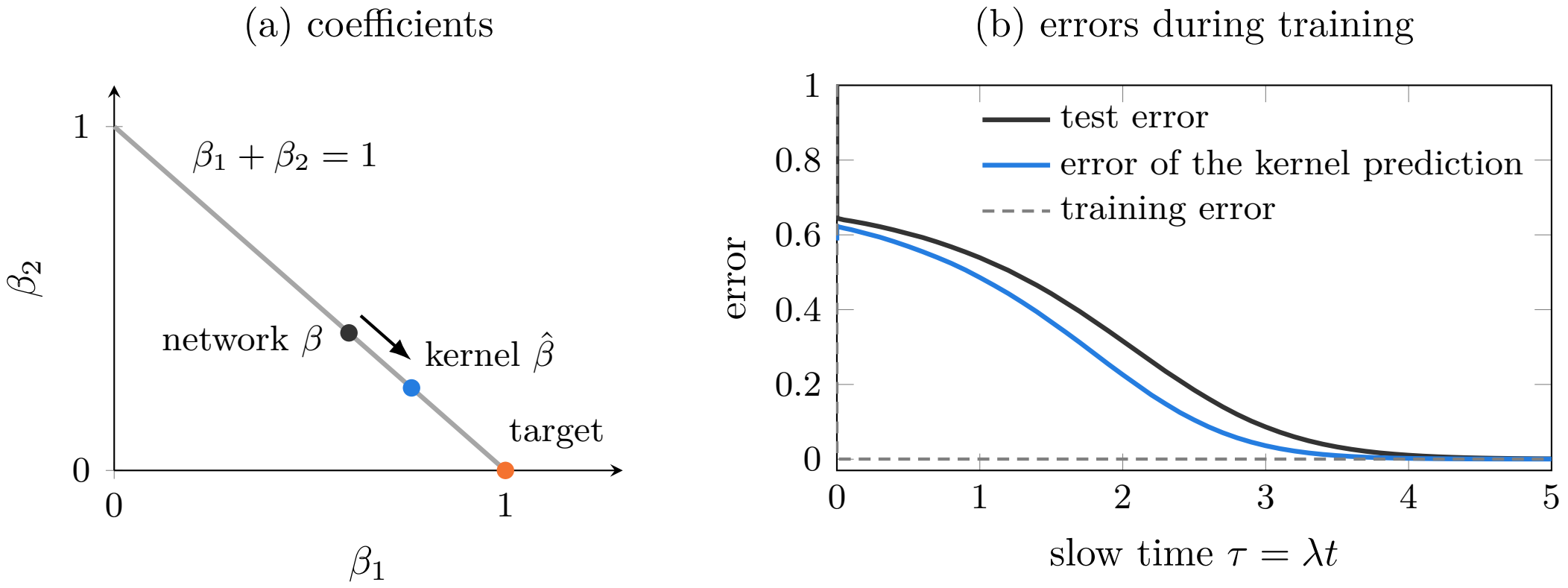
\begin{figure}[t]
\centering
\begin{tikzpicture}
\begin{axis}[name=L,width=0.40\linewidth,height=5.0cm,xmin=0,xmax=1.3,ymin=0,ymax=1.12,axis lines=left,clip=false,
  xlabel={$\beta_1$},ylabel={$\beta_2$},xtick={0,1},ytick={0,1},tick label style={font=\footnotesize},label style={font=\small},title={\small (a) coefficients}]
\addplot[very thick,black!35] coordinates {(0,1) (1,0)};
\addplot[only marks,mark=*,mark size=2pt,black!80] coordinates {(0.6,0.4)};
\addplot[only marks,mark=*,mark size=2pt,figblue] coordinates {(0.76,0.24)};
\addplot[only marks,mark=*,mark size=2pt,figorange] coordinates {(1,0)};
\draw[-{Latex[length=2mm]},thick] (axis cs:0.63,0.45)--(axis cs:0.76,0.32);
\node[font=\footnotesize,anchor=east] at (axis cs:0.575,0.375) {network $\beta$};
\node[font=\footnotesize,anchor=south west] at (axis cs:0.755,0.24) {kernel $\hat\beta$};
\node[font=\footnotesize,anchor=south west] at (axis cs:0.97,0.02) {target};
\node[font=\footnotesize,anchor=south west] at (axis cs:0.16,0.82) {$\beta_1+\beta_2=1$};
\end{axis}
\begin{axis}[at={($(L.east)+(1.9cm,0)$)},anchor=west,width=0.52\linewidth,height=5.0cm,xmin=0,xmax=5,ymin=-0.03,ymax=1,
  xlabel={slow time $\tau=\lambda t$},ylabel={error},tick label style={font=\footnotesize},label style={font=\small},title={\small (b) errors during training},
  legend cell align=left,legend style={font=\footnotesize,draw=none,fill=none,at={(0.99,0.99)},anchor=north east}]
\addplot[very thick,black!80] coordinates {(0,1.52) (0.0001,0.668) (0.0001759,0.641) (0.0003095,0.64) (0.0005446,0.643) (0.0009582,0.643) (0.001686,0.643) (0.002966,0.643) (0.005218,0.643) (0.009181,0.643) (0.01615,0.643) (0.02842,0.642) (0.05,0.64) (0.1,0.637) (0.2,0.63) (0.3,0.622) (0.4,0.613) (0.5,0.603) (0.6,0.593) (0.7,0.581) (0.8,0.568) (0.9,0.554) (1,0.539) (1.1,0.522) (1.2,0.505) (1.3,0.485) (1.4,0.465) (1.5,0.443) (1.6,0.419) (1.7,0.395) (1.8,0.369) (1.9,0.343) (2,0.316) (2.1,0.289) (2.2,0.262) (2.3,0.235) (2.4,0.21) (2.5,0.185) (2.6,0.162) (2.7,0.14) (2.8,0.12) (2.9,0.102) (3,0.0863) (3.1,0.0722) (3.2,0.0599) (3.3,0.0493) (3.4,0.0403) (3.5,0.0328) (3.6,0.0265) (3.7,0.0212) (3.8,0.0169) (3.9,0.0135) (4,0.0107) (4.1,0.00841) (4.2,0.00662) (4.3,0.0052) (4.4,0.00408) (4.5,0.0032) (4.6,0.00252) (4.7,0.00199) (4.8,0.00158) (4.9,0.00127) (5,0.00103)};
\addlegendentry{test error}
\addplot[very thick,figblue] coordinates {(0,0.585) (0.0001,0.613) (0.0001759,0.618) (0.0003095,0.621) (0.0005446,0.622) (0.0009582,0.623) (0.001686,0.623) (0.002966,0.622) (0.005218,0.622) (0.009181,0.622) (0.01615,0.621) (0.02842,0.62) (0.05,0.618) (0.1,0.614) (0.2,0.604) (0.3,0.594) (0.4,0.582) (0.5,0.569) (0.6,0.555) (0.7,0.54) (0.8,0.524) (0.9,0.506) (1,0.486) (1.1,0.465) (1.2,0.443) (1.3,0.419) (1.4,0.394) (1.5,0.367) (1.6,0.34) (1.7,0.312) (1.8,0.283) (1.9,0.254) (2,0.226) (2.1,0.199) (2.2,0.172) (2.3,0.148) (2.4,0.125) (2.5,0.105) (2.6,0.0867) (2.7,0.0708) (2.8,0.0572) (2.9,0.0457) (3,0.0361) (3.1,0.0282) (3.2,0.0219) (3.3,0.0168) (3.4,0.0128) (3.5,0.00972) (3.6,0.00732) (3.7,0.00549) (3.8,0.0041) (3.9,0.00307) (4,0.0023) (4.1,0.00173) (4.2,0.00132) (4.3,0.00102) (4.4,0.000808) (4.5,0.000659) (4.6,0.000556) (4.7,0.000485) (4.8,0.000436) (4.9,0.000403) (5,0.000381)};
\addlegendentry{error of the kernel prediction}
\addplot[thick,black!50,densely dashed] coordinates {(0,2.06) (0.0001,0.388) (0.0001759,0.184) (0.0003095,0.0609) (0.0005446,0.0103) (0.0009582,0.000129) (0.001686,0.000416) (0.002966,0.000419) (0.005218,0.000419) (0.009181,0.000419) (0.01615,0.000419) (0.02842,0.000419) (0.05,0.000419) (0.1,0.000419) (0.2,0.000419) (0.3,0.000419) (0.4,0.000418) (0.5,0.000418) (0.6,0.000418) (0.7,0.000417) (0.8,0.000416) (0.9,0.000416) (1,0.000415) (1.1,0.000414) (1.2,0.000412) (1.3,0.000411) (1.4,0.000409) (1.5,0.000407) (1.6,0.000405) (1.7,0.000402) (1.8,0.000399) (1.9,0.000396) (2,0.000392) (2.1,0.000389) (2.2,0.000385) (2.3,0.00038) (2.4,0.000376) (2.5,0.000372) (2.6,0.000368) (2.7,0.000364) (2.8,0.00036) (2.9,0.000357) (3,0.000353) (3.1,0.00035) (3.2,0.000348) (3.3,0.000345) (3.4,0.000343) (3.5,0.000342) (3.6,0.00034) (3.7,0.000339) (3.8,0.000338) (3.9,0.000337) (4,0.000336) (4.1,0.000336) (4.2,0.000335) (4.3,0.000335) (4.4,0.000334) (4.5,0.000334) (4.6,0.000334) (4.7,0.000334) (4.8,0.000334) (4.9,0.000334) (5,0.000334)};
\addlegendentry{training error}
\end{axis}
\end{tikzpicture}
\caption{The two-parameter example. (a) Every point on the line fits the training sample. The network moves toward the prediction of its own tangent kernel, which lies closer to the target. The distance between the two is enlarged for visibility. (b) Errors for $\lambda=10^{-3}$ and the initial weights $a_1(0)=1.2$, $a_2(0)=1.1$. The test error is the distance from $\beta$ to $(1,0)$, the error of the kernel prediction is the distance from $\hat\beta$ to $(1,0)$, and the training error is $\abs{r}=\abs{\beta_1+\beta_2-1}$.}
\label{fig:toy}
\end{figure}

\paragraph{Task.} The target is $\fs(x)=x^{(1)}$, which corresponds to $\beta=(1,0)$. The only training sample is the input $x_1=(1,1)$ with the label $y_1=\fs(x_1)=1$. Since $f_\theta(x_1)=\beta_1+\beta_2$, the sample requires only that $\beta_1+\beta_2=1$. Every point on this line fits the data, and only the point $(1,0)$ is the target (Figure~\ref{fig:toy}a).

\paragraph{Training.} Let $r=\beta_1+\beta_2-1$ be the error on the training sample, let $\lambda>0$ be the weight decay, and let $t\ge0$ be the training time. Gradient flow on the regularized loss $\frac12r^2+\frac\lambda2(a_1^2+a_2^2)$ is
\begin{equation}\label{eq:toyflow}
\frac{da_j}{dt}=-3\,r\,a_j^2-\lambda\,a_j,\qquad j=1,2 .
\end{equation}
The first term comes from the training sample and the second from weight decay. Suppose that both weights start positive and that $a_1$ is slightly larger than $a_2$. Dividing Equation~\ref{eq:toyflow} by $-a_j^2$ gives $\frac{d}{dt}\frac1{a_j}=3r+\lambda\frac1{a_j}$. The term $3r$ is the same for both weights and cancels in the difference, so
\[
\frac1{a_2(t)}-\frac1{a_1(t)}=e^{\lambda t}\Bigl(\frac1{a_2(0)}-\frac1{a_1(0)}\Bigr).
\]
The data are fitted quickly, while $a_1$ and $a_2$ are still almost equal, at a point with $\beta_1\approx\beta_2\approx\frac12$. From then on $\beta_1+\beta_2$ stays close to $1$, so the larger weight $a_1$ cannot become small. The difference on the left can therefore grow only if $a_2$ tends to zero. This happens when $e^{\lambda t}$ has become large, that is, after a time of order $1/\lambda$. The network then generalizes, although its training error has been small for a long time.

\paragraph{Prediction of the kernel.} The tangent kernel explains the direction of this motion. It compares two inputs $x$ and $x'$ through the gradients of the output with respect to the weights. Since $\partial f_\theta(x)/\partial a_j=3a_j^2x^{(j)}$,
\[
K(x,x')=\nabla_\theta f_\theta(x)\cdot\nabla_\theta f_\theta(x')=9\bigl(a_1^4\,x^{(1)}x'^{(1)}+a_2^4\,x^{(2)}x'^{(2)}\bigr).
\]
The kernel depends on the current weights. If we keep it fixed and use it to predict the target from the single sample, we obtain the function
\[
\hat f(x)=\frac{K(x,x_1)}{K(x_1,x_1)}\,y_1=\hat\beta_1x^{(1)}+\hat\beta_2x^{(2)},\qquad
\hat\beta_j=\frac{a_j^4}{a_1^4+a_2^4}.
\]
Here $\beta$ describes the network and $\hat\beta$ the prediction of its kernel. Both fit the sample, because $\hat\beta_1+\hat\beta_2=1$. The network has coefficients proportional to $a_j^3$ and the prediction has coefficients proportional to $a_j^4$, so the prediction gives more weight to the larger coefficient. For $\beta=(0.6,0.4)$, for example, $a_1^4\approx0.51$ and $a_2^4\approx0.29$, hence $\hat\beta\approx(0.63,0.37)$. This is closer to the target $(1,0)$ than the network itself.

\paragraph{The network follows the prediction.} We measure time in units of $1/\lambda$ and write $\tau=\lambda t$ for this slow time. Multiplying Equation~\ref{eq:toyflow} by $3a_j^2/\lambda$ gives $\partial_\tau\beta_j=-\frac{9r}\lambda a_j^4-3\beta_j$, where $\partial_\tau$ is the derivative with respect to $\tau$. In the second phase and for small $\lambda$, the sum $\beta_1+\beta_2$ stays at $1$, so the two derivatives add up to zero. This determines the remaining error, $-\frac{9r}\lambda=\frac3{a_1^4+a_2^4}$, and we obtain
\[
\partial_\tau\beta_j=-3\,(\beta_j-\hat\beta_j),\qquad j=1,2.
\]
Each coefficient moves toward the prediction of the kernel, and the rate $3$ is the degree of the model in its weights. As $\beta$ moves, the kernel changes, and its prediction moves further toward the target. Figure~\ref{fig:toy}b shows that the error of the kernel prediction falls first and the test error follows. The motion ends at $(1,0)$, where the network and the prediction of its kernel agree.

This paper shows how much of this picture is true for deep networks. The equation for $\partial_\tau\beta_j$ holds, up to a term that vanishes once the training outputs stand still, for every network that is homogeneous in its weights, with $3$ replaced by the degree of homogeneity. A similar equation holds without homogeneity. The last step is different. In general, the network and its kernel agree at the end of training, but whether they agree on the target depends on the task.

\subsection{Contributions}
We extend our previous analysis of linear models \citep{kim2026clock} to deep networks with nonlinear activations. The main components of our results are as follows.
\begin{itemize}[leftmargin=1.6em,itemsep=2pt,topsep=3pt]
\item \textbf{Equation for the network function.} We eliminate the training residuals from the dynamics of the network function under weight decay. The resulting equation is exact and holds at every input, seen or unseen, also for networks that are not homogeneous. If the network is homogeneous of degree $Q$ in its weights, the function relaxes at the rate $Q\lambda$ toward the ridge predictor of its current tangent kernel (Section~\ref{sec:tracking}). For small weight decay and weights of minimal norm, the difference between the two is, up to the factor $1/Q$, the gradient of a cost, namely half the smallest squared norm of weights that represent the function (Section~\ref{sec:slow}).
\item \textbf{Free directions and layers.} We count, layer by layer, the parameter directions that change the function but not the fit. As samples are added, these directions disappear first in the lower layers (Section~\ref{sec:bundle}).
\item \textbf{Rates and limits.} We compute the relaxation rates at the end of training, determine when a dead neuron can grow again, and bound the weight decay at which all weights collapse to zero (Sections~\ref{sec:laws}, \ref{sec:clocks}, and~\ref{sec:collapse}).
\item \textbf{Activations.} For analytic activations, finitely many samples determine every network that fits the data, and training always converges (Section~\ref{sec:analytic}). For ReLU, the equations remain valid when neurons switch on and off during training, but no number of samples determines every network that fits the data (Section~\ref{sec:relu}).
\item \textbf{Modular addition.} From a symmetric initialization, we solve the training dynamics and prove that the kernel ends up predicting the target. Without weight decay it does not (Section~\ref{sec:modular}).
\end{itemize}

\subsection{Related Work}
\paragraph{Two phases of training.} \citet{lyu2024dichotomy} proved that homogeneous networks with large initialization and small weight decay pass from an early kernel bias to a late bias toward solutions of small norm. \citet{kumar2024grokking} attributed grokking to a late transition from a fixed kernel to feature learning. \citet{liu2023omnigrok} related it to the norm of the weights and predicted a time to generalize that is inversely proportional to the weight decay. \citet{truong2026why} derived bounds on the delay that grow with the logarithm of a ratio of weight norms. \citet{boursier2025grokking} showed that, as the weight decay tends to zero, the trajectory first follows the unregularized flow and then the Riemannian gradient flow of the squared norm on the manifold of minimizers. \citet{musat2025geometry} obtained a related result on norm minimization at zero loss and illustrated it with two weights and one training sample. For stochastic gradient descent, the noise causes a similar slow motion along the minimizers \citep{li2022happens}. We take the slow flow as our starting point and ask what it does to the function. \citet{kim2026clock} treated linear models with momentum and introduced the training-invisible but population-visible subspace that we use here.

\paragraph{Tangent kernels with weight decay.} \citet{lewkowycz2020l2} studied the training dynamics of networks with $L_2$ regularization. For homogeneous networks with weight decay, \citet{bordelon2022self} wrote the change of the function at any input as a kernel term, which contains the training residuals, minus a decay term proportional to the function. From the stationary points of this equation, they concluded that the final function is the ridge predictor of the final tangent kernel. \citet{lauditi2025adaptive} studied such predictors for infinitely wide networks that learn features. Our analysis of homogeneous networks starts from the same equation. By eliminating the residuals, we show that the function relaxes at all times toward the ridge predictor of its current kernel (Theorem~\ref{thm:track-hom}). To our knowledge, the equation for networks that are not homogeneous, the description as a gradient on the interpolation fiber, and the response of the kernel predictor to a change of the network are new. Closest to our work, \citet{pracher2026spectral} derived the equation for the training residual of a homogeneous network under weight decay and reduced grokking on modular addition to a two-variable system for the residual and the kernel eigenvalue of one Fourier mode. Their analysis is formulated on the training data and for a single decoupled mode. We follow unseen inputs and several modes at once.

\paragraph{Symmetry and collapse.} Gradient flow without weight decay conserves the differences of the squared norms of consecutive layers \citep{du2018balanced}, and \citet{marcotte2023abide} showed how to compute the number of independent conservation laws of an architecture. \citet{kunin2021mechanics} proved for rescaling symmetries that weight decay makes the conserved quantity decay exponentially at the rate $2\lambda$. Theorem~\ref{thm:moment} extends this to all linear symmetries with a symmetric generator, and Theorem~\ref{thm:structure} relates it to the relaxation rates. For deep linear networks, \citet{ziyin2022exact} showed that weight decay can create a local minimum at zero if there is more than one hidden layer. \citet{ziyin2022phase} showed that networks with one hidden layer lose their nontrivial solution continuously as the weight decay grows, whereas deeper networks lose it abruptly. Theorem~\ref{thm:collapse} gives an inequality of this type for every homogeneous network, and Theorem~\ref{thm:relu2} gives the exact threshold for two-layer ReLU networks, which is related to the convex formulations of \citet{bach2017breaking} and \citet{pilanci2020convex}.

\paragraph{Sample sizes, fibers, and nonsmooth flows.} \citet{sontag2002experiments} showed that $2r+1$ generic experiments suffice to identify the parameters of an analytic system with $r$ parameters. The finite witness theorem of \citet{amir2023neural} states that $D+1$ generic points suffice to decide which members of a $D$-dimensional analytic family of functions vanish everywhere. \citet{zhang2023optimistic}, \citet{zhang2023structure}, and \citet{zhang2025local} studied the sample sizes at which a nonlinear model can recover a target locally. Theorem~\ref{thm:sampling} rests on the same kind of count. \citet{grigsby2022functional} studied the fibers of the map from parameters to functions for ReLU networks and the dimension of the set of functions near a given parameter. For the nonsmooth flow, we rely on the calculus of Clarke subdifferentials for semialgebraic functions \citep{bolte2007clarke,davis2020tame}, which has been used before to study the margins and the directional convergence of homogeneous networks \citep{lyu2020margin,ji2020directional}.

\paragraph{Modular addition.} \citet{gromov2023grokking} gave explicit solutions of modular addition with quadratic activation, and \citet{morwani2024feature} proved that networks of maximal margin use Fourier features. \citet{mohamadi2024why} proved that a constant fraction of all pairs is needed in the kernel regime and that fewer samples suffice beyond it. \citet{mallinar2025emergence} showed that kernel machines with learned features also exhibit grokking on modular arithmetic. \citet{tian2025provable} divided the training of two-layer networks on group operations into a lazy stage and two stages of feature learning. \citet{kunin2025agf} described the order in which Fourier features are learned from small initialization, and \citet{he2026mechanism} analyzed the competition between frequencies inside each neuron. We follow the motion of the tangent kernel itself in closed form.

\subsection{Organization}
Sections~\ref{sec:prelim}--\ref{sec:collapse} develop the general theory. Sections~\ref{sec:analytic} and~\ref{sec:relu} treat analytic and ReLU-type activations. Section~\ref{sec:numerics} reports the numerical checks, and Section~\ref{sec:modular} treats modular addition. Longer proofs are given in the appendices. No prior knowledge of tangent kernels is assumed. Table~\ref{tab:map} lists the main results.

\begin{table}[t]
\centering\footnotesize\setlength{\tabcolsep}{3pt}
\begin{tabular}{@{}llll@{}}
\toprule
Topic & Result & Where & Activation\\
\midrule
Free directions & geometry, decomposition by layers & Prop.~\ref{prop:bundle}, Thm.~\ref{thm:filtration} & any $C^2$\\
 & number of samples that removes them & Thms.~\ref{thm:closure-gen}, \ref{thm:sampling}, \ref{thm:persist} & any / analytic / ReLU\\
Exact decay & symmetries, unreached weights & Thms.~\ref{thm:moment}, \ref{thm:null} & homog.\ / any\\
Network function & relaxation toward its kernel & Thms.~\ref{thm:track-gen}, \ref{thm:track-hom}, \ref{thm:relu} & any / homog.\ / ReLU\\
 & gradient of the representation cost & Thm.~\ref{thm:fibergrad} & any $C^2$\\
End of training & relaxation rates $\kappa\lambda$ & Thms.~\ref{thm:spectrum}--\ref{thm:carry} & any / homog.\\
 & growth of dead neurons & Thm.~\ref{thm:birth} & any\\
 & convergence & Thms.~\ref{thm:lojasiewicz}, \ref{thm:relu} & analytic / ReLU\\
Collapse & bounds on the weight decay & Thms.~\ref{thm:collapse}, \ref{thm:growth}, \ref{thm:relu2} & homog.\ / linear / ReLU\\
Modular addition & the kernel predicts the target & Thm.~\ref{thm:alignment} & trilinear\\
\bottomrule
\end{tabular}
\caption{Main results. The last column states the class of activations: positively homogeneous (homog.), of at most linear growth (linear), or as named.}
\label{tab:map}
\end{table}

\section{Networks, Tangent Features, and Homogeneity}\label{sec:prelim}
This section fixes the notation. The later sections mostly use two things from it: a splitting of the parameter space into three subspaces (Definition~\ref{def:subspaces}) and Euler's identity for homogeneous networks (Lemma~\ref{lem:euler}).

\subsection{Networks and Training}
Let $\mu$ be a probability measure on $\R^{d_0}$ with compact support $\mathcal K$. A depth-$L$ network with parameter $\theta=(W_1,\dots,W_L)\in\R^P$, $W_\ell\in\R^{d_{\ell-1}\times d_\ell}$, acts on row vectors by
\begin{equation}\label{eq:net}
h_0=x,\qquad h_\ell=\sigma(h_{\ell-1}W_\ell)\ \ (1\le\ell<L),\qquad f_\theta(x)=h_{L-1}W_L\in\R^{d},\quad d=d_L .
\end{equation}
A bias is a weight attached to a constant coordinate of $h_{\ell-1}$. The target is a continuous function $\fs$, the training inputs are $x_1,\dots,x_N\in\mathcal K$, and
\[
F(\theta)=(f_\theta(x_i))_{i\le N}\in\R^{Nd},\qquad y=(\fs(x_i))_{i\le N}\in\R^{Nd}.
\]
Training is gradient flow on the regularized squared loss,
\begin{equation}\label{eq:gf}
\dot\theta=-\nabla L_N(\theta)-\lambda\theta,\qquad L_N(\theta)=\tfrac1{2N}\norm{F(\theta)-y}^2,\qquad \Lpop(\theta)=\tfrac12\norm{f_\theta-\fs}^2_{L^2_\mu}.
\end{equation}
The \emph{slow time} is $\tau=\lambda t$. A \emph{stationary point} is a $\theta$ with $\nabla L_N(\theta)=-\lambda\theta$.

We use $\tau$ because $1/\lambda$ is the time that weight decay needs to shrink a weight on which the loss has no effect. The time needed to fit the data depends only weakly on $\lambda$. For small $\lambda$, the first phase of training is therefore concentrated near $\tau=0$, and the second phase takes place at $\tau$ of order one. We write $\partial_\tau=\frac1\lambda\frac{d}{dt}$.

\paragraph{Scope.} We consider full-batch gradient flow on the squared loss. Discrete steps and momentum appear only in Proposition~\ref{prop:discrete}. The network has the form of Equation~\ref{eq:net}, its width is finite, and we make no assumption on the initialization unless we say so.

Unless stated otherwise, we assume the following.

\begin{assumption}\label{ass:smooth}
The activation $\sigma$ is $C^2$.
\end{assumption}

\begin{remark}[Kinks]\label{rem:relu}
The activation $\max(z,0)^2$ is $C^1$ with a Lipschitz derivative. Results that involve only first derivatives hold for it without change, and results that involve second derivatives hold where no preactivation vanishes. For $\mathrm{ReLU}$, all pointwise identities below hold at parameters where no preactivation vanishes, both on the training inputs and at the test input in question. Section~\ref{sec:relu} removes this restriction for one-homogeneous activations.
\end{remark}

\subsection{Tangent Features and Three Subspaces}
For $x\in\mathcal K$ let $J_x(\theta)=\partial_\theta f_\theta(x)\in\R^{d\times P}$. Write $(Jv)(x)=J_xv$ for the map $J:\R^P\to L^2_\mu$, and $J_N\in\R^{Nd\times P}$ for its values on the training inputs. The \emph{tangent kernel} \citep{jacot2018ntk} is $K(x,x')=J_xJ_{x'}^\top$, with blocks $K_{NN}=J_NJ_N^\top$ and $\Kx=JJ_N^\top$. The Gram matrices are
\[
G_N=\tfrac1NJ_N^\top J_N,\qquad G_{\mathrm{pop}}=\int J_x^\top J_x\,d\mu(x).
\]

\begin{definition}[Free directions]\label{def:subspaces}
The \emph{training-null}, \emph{population-null} and \emph{grokking} subspaces at $\theta$ are
\[
\Ntr=\Ker G_N,\qquad \Npop=\Ker G_{\mathrm{pop}},\qquad \Sg=\Ntr\cap\Npop^\perp .
\]
We write $\Pi_N,\Pi_{\mathrm{pop}},\Pi_g$ for the orthogonal projections onto them.
\end{definition}

\citet{kim2026clock} introduced these subspaces for linear models, where they stay the same during training. Here they depend on $\theta$. The following lemma states that a direction that does not change the function on $\mathcal K$ does not change the training outputs either.

\begin{lemma}[Kernel inclusion]\label{lem:inclusion}
Under Assumption~\ref{ass:smooth}, $\Npop\subseteq\Ntr$ for every $\theta$ and every training set in $\mathcal K$. Hence $\R^P=\Ntr^\perp\oplus\Sg\oplus\Npop$ orthogonally.
\end{lemma}
\begin{proof}
If $v\in\Npop$, then $\int\norm{J_xv}^2d\mu=0$. The integrand is continuous, so it vanishes on $\mathcal K=\operatorname{supp}\mu$, in particular at each $x_i$.
\end{proof}
A small step in $\Ntr^\perp$ changes the outputs on the training data, so the loss reacts to it. A step in $\Npop$ changes no output at all to first order. A step in $\Sg$ changes the function but, to first order, none of the training outputs. The loss does not react to such a step, and only weight decay moves the network in these directions. The test error, however, depends on them. In the example of Section~\ref{sec:toy}, $\Sg$ corresponds to the direction along the line $\beta_1+\beta_2=1$ once the data are fitted.

\subsection{Homogeneous Activations}
Weight decay shrinks all weights by the same factor. For the following activations, the effect of this on the function is simple.

\begin{definition}\label{def:homog}
The activation is \emph{$k$-homogeneous} if $\sigma(cz)=c^k\sigma(z)$ for all $c>0$, with $k\ge1$.
\end{definition}

\begin{lemma}[Euler identities]\label{lem:euler}
Let $\sigma$ be $k$-homogeneous. Then $f_\theta$ is homogeneous of degree $q_\ell=k^{L-\ell}$ in $W_\ell$, and of degree $Q=\sum_{\ell=1}^Lq_\ell$ in $\theta$. With $\theta^{(\ell)}$ the vector that keeps only the block $W_\ell$ of $\theta$,
\begin{equation}\label{eq:euler}
J\theta^{(\ell)}=q_\ell f_\theta,\qquad J\theta=Q f_\theta .
\end{equation}
\end{lemma}
\begin{proof}
Scaling $W_\ell$ by $c$ scales $h_\ell$ by $c^k$, $h_{\ell+1}$ by $c^{k^2}$, and so on up to $h_{L-1}$, which scales by $c^{k^{L-\ell}}$. The last layer is linear. Differentiate at $c=1$.
\end{proof}
Weight decay alone moves the parameters in the direction $-\theta$. By Equation~\ref{eq:euler}, this changes a homogeneous network by $-Qf_\theta$: the function keeps its shape and becomes smaller. For other activations the change is $-J\theta$, which in general has a different shape than $f_\theta$.

\begin{example}[Degrees]\label{ex:degrees}
The following table lists the degrees for common activations.
\begin{center}\small
\begin{tabular}{@{}lccc@{}}
\toprule
activation & $k$ & $q_\ell$ & $Q$\\
\midrule
linear, ReLU, leaky ReLU & $1$ & $1$ & $L$\\
$z^2$, $\max(z,0)^2$, depth $2$ & $2$ & $(2,1)$ & $3$\\
$z^2$, $\max(z,0)^2$, depth $3$ & $2$ & $(4,2,1)$ & $7$\\
tanh, GELU, softplus & \multicolumn{3}{c}{not homogeneous}\\
\bottomrule
\end{tabular}
\end{center}
A bias in the first layer keeps homogeneity, because the constant is part of the input. Biases in later layers break it.
\end{example}

Table~\ref{tab:notation} collects the notation.

\begin{table}[t]
\centering\footnotesize
\begin{tabular}{@{}lll@{}}
\toprule
Symbol & Meaning & Defined in\\
\midrule
$f_\theta,\ F(\theta),\ y$ & network, its outputs on the training inputs, labels & Equation~\ref{eq:net}\\
$\tau=\lambda t$ & slow time & Equation~\ref{eq:gf}\\
$J,\ J_N,\ K$ & tangent map, its training part, tangent kernel & Section~\ref{sec:prelim}\\
$\Ntr,\ \Npop,\ \Sg$ & training-null, population-null, grokking subspace & Definition~\ref{def:subspaces}\\
$k,\ q_\ell,\ Q$ & degree of the activation, of layer $\ell$, of the network & Lemma~\ref{lem:euler}\\
$\F,\ \Fib(f)$ & function manifold, interpolation fiber through $f$ & Proposition~\ref{prop:bundle}\\
$\Rep(f)$ & representation cost & Definition~\ref{def:repcost}\\
$\mathsf I_\theta$ & interpolation operator of the current kernel & Section~\ref{sec:tracking}\\
$f^\lambda_\theta,\ f^0_\theta$ & predictor of the current kernel, with and without ridge & Equation~\ref{eq:ridge}\\
$e,\ \varepsilon$ & test error $f_\theta-\fs$, kernel error $f^\lambda_\theta-\fs$ & Theorem~\ref{thm:track-hom}\\
$\kappa$ & relative curvature & Definition~\ref{def:kappa}\\
$\rho$ & growth number of a dead neuron & Equation~\ref{eq:birth}\\
\bottomrule
\end{tabular}
\caption{Main notation.}
\label{tab:notation}
\end{table}

\section{The Two-Stage Map and Its Fibers}\label{sec:bundle}
Different parameters can represent the same function, and different functions can agree on the training data. This section describes both kinds of freedom geometrically. It then asks how the second kind, which matters for generalization, is distributed over the layers.

\subsection{Realization and Evaluation}
Let $\Phi:\theta\mapsto f_\theta\in L^2_\mu$ and let $\ev$ evaluate a continuous function at $x_1,\dots,x_N$, so $\ev\circ\Phi=F$.

The parameters that represent a given function form a smooth manifold if the rank of $G_{\mathrm{pop}}$ does not change, and the functions with given training outputs form one if the rank of $G_N$ does not change either. We assume this here. Section~\ref{sec:analytic} shows that for analytic activations it holds near almost every parameter.

\begin{assumption}[Constant rank]\label{ass:rank}
On an open set $U\subseteq\R^P$ the ranks $r_{\mathrm{pop}}=\rank G_{\mathrm{pop}}$ and $r_N=\rank G_N$ are constant.
\end{assumption}

\begin{figure}[t]
\centering
\begin{tikzpicture}[>=Latex,font=\small]
\draw[rounded corners=10pt,thick,black!55] (0,0) rectangle (3.5,3.5);
\node at (1.75,3.85) {parameters $U$};
\foreach \x in {0.55,1.15,2.35,2.95} \draw[black!35] (\x,0.3) .. controls (\x+0.25,1.3) and (\x-0.25,2.2) .. (\x,3.2);
\draw[thick,figblue] (1.75,0.3) .. controls (2.0,1.3) and (1.5,2.2) .. (1.75,3.2);
\fill (1.755,1.75) circle (1.8pt) node[right=2pt] {$\theta$};
\node[font=\footnotesize,align=center] at (1.75,-0.42) {fiber of $\Phi$: same function\\tangent space $\Npop$};
\draw[rounded corners=10pt,thick,black!55] (5.3,0) rectangle (9.3,3.5);
\node at (7.3,3.85) {functions $\F$};
\foreach \x in {5.85,6.55,8.25,8.85} \draw[black!35] (\x,0.3)--(\x,3.2);
\draw[very thick,figorange] (7.4,0.3)--(7.4,3.2);
\fill (7.4,2.75) circle (1.8pt) node[right=2pt] {$f_\theta$};
\fill (7.4,0.8) circle (1.8pt) node[right=2pt] {$\fs$};
\draw[->,thick] (7.12,2.65)--(7.12,1.0) node[midway,left,font=\footnotesize,align=right] {weight\\decay};
\node[font=\footnotesize,align=center] at (7.3,-0.42) {interpolation fiber $\Fib(\fs)$: same fit\\tangent space $J\Sg$};
\draw[thick,black!55] (11.1,1.75)--(14.0,1.75);
\node at (12.55,3.85) {training outputs};
\fill (12.75,1.75) circle (1.8pt) node[above=2pt] {$y$};
\node[font=\footnotesize,align=center] at (12.55,-0.42) {all that the\\loss can see};
\draw[->,thick] (3.7,1.75)--(5.1,1.75) node[midway,above] {$\Phi$};
\draw[->,thick] (9.5,1.75)--(10.9,1.75) node[midway,above] {$\ev$};
\end{tikzpicture}
\caption{The two-stage map in Equation~\ref{eq:ladder}. Parameters on one curve represent the same function, and functions on one vertical line have the same values on the training inputs. After interpolation, weight decay moves the network along the orange line, which the training loss cannot see.}
\label{fig:fibration}
\end{figure}
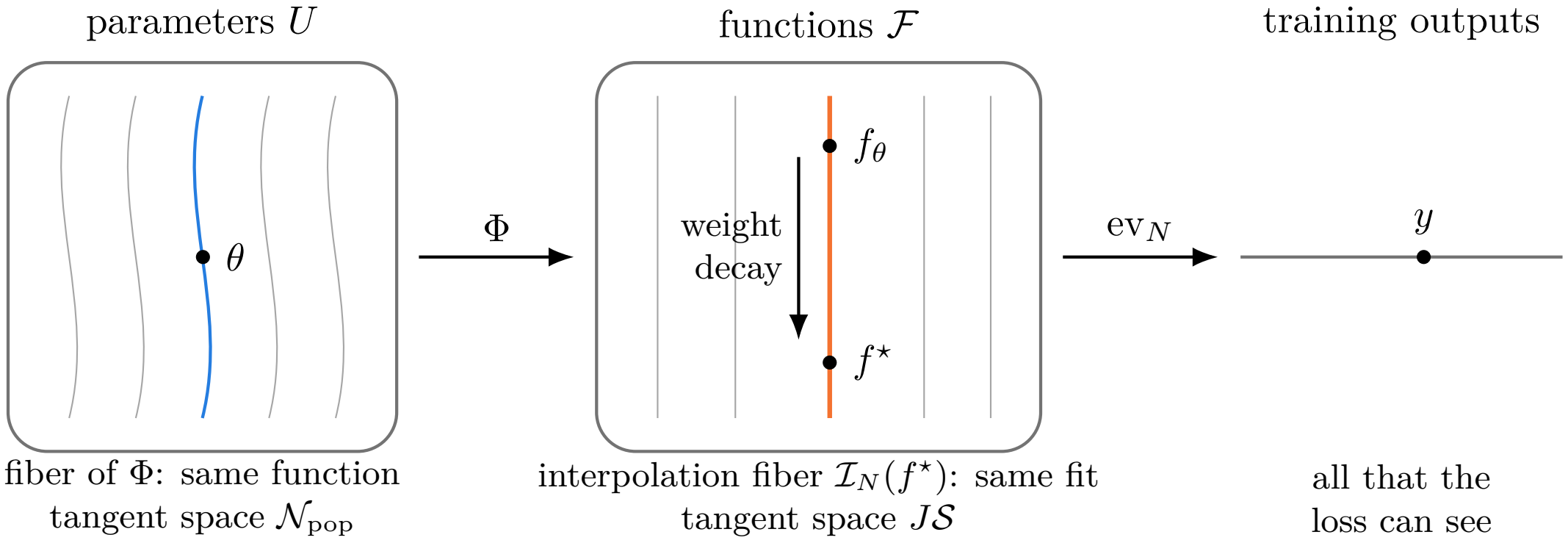

\begin{proposition}[Two-stage submersion]\label{prop:bundle}
Under Assumptions~\ref{ass:smooth} and~\ref{ass:rank}, after shrinking $U$:
\begin{enumerate}[label=(\roman*),leftmargin=2em,itemsep=1pt,topsep=2pt]
\item $\F=\Phi(U)$ is an embedded submanifold of $L^2_\mu$ of dimension $r_{\mathrm{pop}}$, and $\Phi:U\to\F$ is a submersion whose fibers have tangent space $\Npop$.
\item $\ev:\F\to F(U)$ is a submersion onto a manifold of dimension $r_N$.
\item For $f\in\F$ the \emph{interpolation fiber} $\Fib(f)=\{g\in\F:\ev g=\ev f\}$ is a submanifold of dimension $\dim\Sg=r_{\mathrm{pop}}-r_N$, and $J:\Sg(\theta)\to T_f\Fib(f)$ is an isomorphism for every $\theta\in\Phi^{-1}(f)\cap U$.
\end{enumerate}
\begin{equation}\label{eq:ladder}
U\ \xrightarrow{\ \ \Phi\ \ }\ \F\ \xrightarrow{\ \ \ev\ \ }\ F(U)\subset\R^{Nd}.
\end{equation}
\end{proposition}
\begin{proof}
(i) $\Phi$ is a $C^2$ map from a finite-dimensional space into a Hilbert space with constant finite rank. The constant-rank theorem for Banach targets \citep{abraham1988manifolds} gives the claim, and $\Ker d\Phi_\theta=\Npop$.

(ii) Near $f$ choose a local section $s$ of $\Phi$. Then $\ev=F\circ s$ on $\F$, so $\ev$ is $C^2$. Its differential has rank $\rank J_N=r_N$, because $J_N=d(\ev)\circ J$ and $J$ maps onto $T_f\F$.

(iii) The fiber of a submersion is a submanifold of the stated dimension. On $\Npop^\perp$ the map $J$ is an isomorphism onto $T_f\F$, and $Jv\in\Ker d(\ev)$ if and only if $J_Nv=0$, that is $v\in\Ntr\cap\Npop^\perp=\Sg$.
\end{proof}
The proposition describes two maps (Figure~\ref{fig:fibration}). The first map sends parameters to functions, and each of its fibers contains the parameters that represent the same function. The second map evaluates a function on the training inputs, and each of its fibers contains the functions that agree there. After interpolation the training outputs no longer change, so the function stays in one fiber. If the network can represent the target, this is the fiber $\Fib(\fs)$, which contains the target, and the test error is the distance to it. In the example of Section~\ref{sec:toy}, this fiber is the line $\beta_1+\beta_2=1$.

\begin{remark}[Fibers and bundles]\label{rem:bundle}
The fibers of these maps need not all look alike, so we speak of fibers and not of a fiber bundle. For ReLU networks, \citet{grigsby2022functional} gave examples of fibers of $\Phi$ that are disconnected and of fibers on which the rank changes. Proposition~\ref{prop:mabundle} gives a case in which $\Phi$ is a principal bundle.
\end{remark}

\subsection{Metric and Representation Cost}
To describe how weight decay moves the function within a fiber, we need two quantities. One measures how far the parameters must move to change the function by a given amount. The other measures how large the parameters must be to represent the function.

For $h\in T_f\F$ and $\theta\in\Phi^{-1}(f)$ let $\tilde h_\theta\in\Npop(\theta)^\perp$ be the horizontal lift, $J\tilde h_\theta=h$. The \emph{optimizer metric} at $\theta$ is
\begin{equation}\label{eq:gopt}
\gopt(h,h')_\theta=\ip{\tilde h_\theta}{\tilde h'_\theta}=\ip{h}{(K|_{T_f\F})^{-1}h'}_{L^2_\mu}.
\end{equation}
It is the inverse of the tangent kernel: a change of the function is cheap in the directions in which the kernel is large. It is a metric on $\F$ itself only where $K$ is constant along the fibers of $\Phi$.

The second quantity is the smallest norm at which a function can be represented. \citet{dai2021representation} computed it for several linear networks under the name representation cost.

\begin{definition}[Representation cost]\label{def:repcost}
$\Rep(f)=\inf\{\frac12\norm\theta^2:\theta\in U,\ \Phi(\theta)=f\}$ for $f\in\F$. A parameter is \emph{norm-minimal} if $\frac12\norm\theta^2=\Rep(\Phi(\theta))$.
\end{definition}

In the example, the cost of the function with nonnegative coefficients $\beta$ is $\frac12(\beta_1^{2/3}+\beta_2^{2/3})$. On the line $\beta_1+\beta_2=1$ it is smallest at the two end points, $(1,0)$ and $(0,1)$.

Parameters of minimal norm, and also all stationary points, have no component along directions that leave the function unchanged.

\begin{lemma}[Horizontality]\label{lem:horizontal}
A norm-minimal $\theta\in U$ satisfies $\theta\perp\Npop$. Every stationary point of Equation~\ref{eq:gf} with $\lambda>0$ satisfies $\theta\perp\Ntr$, hence also $\theta\perp\Npop$.
\end{lemma}
\begin{proof}
The tangent space of $\Phi^{-1}(f)$ is $\Npop$, which gives the first claim. At a stationary point $\lambda\theta=-\frac1NJ_N^\top(F-y)\in\Ran J_N^\top=\Ntr^\perp$.
\end{proof}

\subsection{Layers}
We now ask at which layer the free directions are hidden. A change of the weights in the first layers may leave the hidden representations of all training inputs unchanged. It may also change these representations and cancel only at the output. The following definitions separate the two cases.

For $\ell=1,\dots,L$ let $H_\ell(\theta)\in\R^{N\times d_\ell}$ collect the layer-$\ell$ outputs on the training inputs ($H_L=F$, $H_0=X$). Define
\begin{align*}
A_\ell&=\{v:\ v_{>\ell}=0,\ dH_\ell[v]=0\}, & B_\ell&=\{v:\ v_{>\ell}=0,\ dh_\ell(x)[v]=0\ \forall x\in\mathcal K\},
\end{align*}
with $A_0=B_0=\{0\}$.

The space $A_\ell$ contains the changes of the first $\ell$ layers that do not alter the output of layer $\ell$ on any training input. The space $B_\ell$ contains those that do not alter it on any input.

\begin{theorem}[Decomposition by layers]\label{thm:filtration}
At every $\theta$: $B_\ell\subseteq A_\ell$; $A_0\subseteq\cdots\subseteq A_L=\Ntr$; $B_0\subseteq\cdots\subseteq B_L=\Npop$. The spaces $\Sg_{\le\ell}=\Pi_g(A_\ell)$ increase to $\Sg$, and the increments $\Sg_\ell=\Sg_{\le\ell}\cap\Sg_{\le\ell-1}^\perp$ give
\begin{equation}\label{eq:filtration}
\Sg=\bigoplus_{\ell=1}^L\Sg_\ell,\qquad \dim\Sg_{\le\ell}=\dim A_\ell-\dim(A_\ell\cap\Npop).
\end{equation}
\end{theorem}
\begin{proof}
If $v\in A_\ell$, then $v_{\ell+1}=0$ and, by the chain rule, $dH_{\ell+1}[v]$ is a linear image of $dH_\ell[v]=0$. So $A_\ell\subseteq A_{\ell+1}$; the same argument applies to $B_\ell$. Evaluation on the training inputs gives $B_\ell\subseteq A_\ell$. On $\Ntr$ the projection $\Pi_g$ is onto $\Sg$ with kernel $\Npop$, which gives the dimension formula and $\Sg_{\le L}=\Sg$.
\end{proof}
Up to a part in $\Npop$, which has no effect on the function, the directions in $\Sg_{\le L-1}$ do not even change the last hidden layer on the training inputs. The remaining directions, in $\Sg_L$, change this layer or the output weights, and the changes cancel at the output on the training inputs. The next theorem gives lower bounds on the sample sizes at which the two kinds disappear and shows that the first kind disappears no later than the second.

\begin{theorem}[Free directions and sample size]\label{thm:closure-gen}
Let $P_{\le\ell}=\sum_{i\le\ell}d_{i-1}d_i$ and let $k_\ell=P_{\le\ell}-\dim(\Npop\cap\{v_{>\ell}=0\})$ be the number of visible directions in the first $\ell$ layers. At every $\theta$:
\begin{enumerate}[label=(\roman*),leftmargin=2em,itemsep=1pt,topsep=2pt]
\item $\dim\Sg_{\le\ell}\ge k_\ell-N\,d_\ell$. Hence $\Sg_{\le\ell}=\{0\}$ requires $N\ge k_\ell/d_\ell$.
\item Along any nested sequence of training sets, $\dim\Sg_{\le\ell}$ is nonincreasing. If $N_\ell$ is the first size at which it vanishes, then $N_1\le N_2\le\cdots\le N_L$.
\item If $\sigma'\neq0$ at all layer-one preactivations on the training inputs, and $\spn\{x_i\}=\spn\mathcal K$, then $\Sg_{\le1}=\{0\}$.
\end{enumerate}
\end{theorem}
\begin{proof}
(i) The condition $dH_\ell[v]=0$ is at most $Nd_\ell$ linear equations on $\{v_{>\ell}=0\}$, so $\dim A_\ell\ge P_{\le\ell}-Nd_\ell$. Subtract $\dim(A_\ell\cap\Npop)\le\dim(\Npop\cap\{v_{>\ell}=0\})$ and use Equation~\ref{eq:filtration}.

(ii) Adding inputs shrinks $A_\ell$ to some $A_\ell'\subseteq A_\ell$. The quotient $A'_\ell/(A'_\ell\cap\Npop)$ embeds in $A_\ell/(A_\ell\cap\Npop)$. Moreover $\Sg_{\le\ell+1}=\{0\}$ forces $\Sg_{\le\ell}=\{0\}$.

(iii) If $v\in A_1$ then $\sigma'(x_iw_r)\,x_iv_r=0$ for all $i$ and all columns $r$, so $x_iv_r=0$ for all $i$, hence $xv_r=0$ on $\mathcal K$ and $v\in B_1\subseteq\Npop$.
\end{proof}
The proof counts equations. To leave hidden layer $\ell$ unchanged, a direction must satisfy $d_\ell$ equations per training input, one for each neuron. To leave a scalar output unchanged, it must satisfy only one. The bound for the free directions that are hidden inside the network is therefore of the order of the width times the depth, whereas the others, for a scalar output, persist at least until $N$ reaches the number of visible directions $k_L$. Table~\ref{tab:closure} shows this for a network with four layers.

The bound in part (i) is only necessary. For analytic activations, Theorem~\ref{thm:sampling} gives a number of samples that is also sufficient, even for trained parameters. For ReLU, no number of samples is sufficient for all parameters (Theorem~\ref{thm:persist}).

\section{Two Quantities That Decay Exactly}\label{sec:laws}
Two kinds of quantities evolve independently of the loss. The first kind comes from rescaling symmetries of the network. The second consists of components of the weights that no training input reaches. We use both later to check rates and to describe the end point of training.

\subsection{Symmetries}
Without weight decay, every continuous linear symmetry of the network with a symmetric generator gives a conserved quantity \citep{du2018balanced,kunin2021mechanics,marcotte2023abide}. For rescaling symmetries, \citet{kunin2021mechanics} showed that weight decay makes this quantity decay at the rate $2\lambda$. The same holds for all symmetries of this kind, whatever the loss is.

\begin{theorem}[Decay of conserved quantities]\label{thm:moment}
Let $A$ be a symmetric $P\times P$ matrix with $f_{e^{sA}\theta}=f_\theta$ for all $s\in\R$ and all $\theta$. Along the flow in Equation~\ref{eq:gf}, with $L_N$ replaced by any differentiable function of $F$,
\begin{equation}\label{eq:moment}
m_A(\theta)=\tfrac12\ip\theta{A\theta}\qquad\text{satisfies}\qquad \frac{d m_A}{d\tau}=-2\,m_A .
\end{equation}
In particular $m_A=0$ at every stationary point with $\lambda>0$.
\end{theorem}
\begin{proof}
Differentiating $L_N(e^{sA}\theta)=L_N(\theta)$ at $s=0$ gives $\ip{\nabla L_N}{A\theta}=0$. Hence $\frac{d}{dt}m_A=\ip{\dot\theta}{A\theta}=-\lambda\ip\theta{A\theta}=-2\lambda m_A$.
\end{proof}
For a homogeneous activation, we can multiply the incoming weights of a neuron by a constant and divide its outgoing weights by the corresponding power without changing the function. For this symmetry the theorem reads as follows.

\begin{corollary}[Neuron balance]\label{cor:balance}
Let $\sigma$ be $k$-homogeneous. For a hidden neuron with incoming weights $u$ and outgoing weights $w$, $\norm u^2-k\norm w^2$ decays exactly as $e^{-2\tau}$. At every stationary point with $\lambda>0$,
\[
\norm{W_\ell}^2=k\,\norm{W_{\ell+1}}^2,\qquad \norm{W_\ell}^2=q_\ell\norm{W_L}^2,\qquad \norm\theta^2=Q\,\norm{W_L}^2 .
\]
\end{corollary}
\begin{proof}
The map $(u,w)\mapsto(e^su,e^{-ks}w)$ preserves $f$. Its generator is $A=\mathrm{diag}(1,-k)$ on $(u,w)$. Sum over the neurons of a layer.
\end{proof}
At the end of training, the squared norm is therefore distributed over the layers in fixed proportions. For ReLU, all layers have the same norm. For the quadratic activation and depth three, the squared norms are in the proportion $4:2:1$ (Table~\ref{tab:checks}).

\begin{example}[Linear networks]\label{ex:linear-balance}
For $\sigma(z)=z$ every symmetric matrix $S$ generates the symmetry $(W_\ell,W_{\ell+1})\mapsto(W_\ell e^{sS},e^{-sS}W_{\ell+1})$. The theorem gives $\frac{d}{d\tau}D_\ell=-2D_\ell$ for the full matrix $D_\ell=W_\ell^\top W_\ell-W_{\ell+1}W_{\ell+1}^\top$. A nonlinear one-homogeneous activation keeps only the diagonal of this statement.
\end{example}

\subsection{Weights That the Data Do Not Reach}
The second quantity is the part of a weight matrix that is orthogonal to all its inputs from the training data.

Let $P_\ell$ be the orthogonal projection of $\R^{d_{\ell-1}}$ onto $\Ker H_{\ell-1}$ and let $Z_\ell=P_\ell W_\ell$. This part of $W_\ell$ has no effect on any training input.

\begin{theorem}[Decay of unreached weights]\label{thm:null}
Under Assumption~\ref{ass:smooth}, along the flow in Equation~\ref{eq:gf},
\[
Z_1(\tau)=e^{-\tau}Z_1(0).
\]
For $\ell\ge2$, on any time interval on which $\rank H_{\ell-1}$ is constant,
\begin{equation}\label{eq:null2}
\tfrac12\frac{d}{d\tau}\norm{Z_\ell}^2=-\norm{Z_\ell}^2-\bigl\langle Z_\ell,\,P_\ell(\partial_\tau H_{\ell-1})^\top(H_{\ell-1}^+)^\top W_\ell\bigr\rangle .
\end{equation}
At every stationary point with $\lambda>0$, $Z_\ell=0$ for all $\ell$.
\end{theorem}
\begin{proof}
By backpropagation $\nabla_{W_\ell}L_N=H_{\ell-1}^\top\Delta_\ell$ for some $\Delta_\ell\in\R^{N\times d_\ell}$, so $P_\ell\nabla_{W_\ell}L_N=0$. For $\ell=1$, $H_0=X$ is fixed, so $P_1$ is constant and $\partial_\tau Z_1=-Z_1$. For $\ell\ge2$, $\partial_\tau Z_\ell=-Z_\ell+(\partial_\tau P_\ell)W_\ell$. Differentiating $H_{\ell-1}P_\ell=0$ gives $(I-P_\ell)\,\partial_\tau P_\ell\,P_\ell=-H_{\ell-1}^+(\partial_\tau H_{\ell-1})P_\ell$. Transposing and using $P_\ell(\partial_\tau P_\ell)P_\ell=0$,
\[
P_\ell(\partial_\tau P_\ell)=-P_\ell(\partial_\tau H_{\ell-1})^\top(H_{\ell-1}^+)^\top .
\]
Take the inner product with $Z_\ell=P_\ell Z_\ell$. At a stationary point $\lambda Z_\ell=-P_\ell\nabla_{W_\ell}L_N=0$.
\end{proof}
For linear models, \citet{kim2026clock} showed that these components decay as $e^{-\tau}$ and called this rate the weight-decay clock. Theorem~\ref{thm:null} shows the same for the first layer of a network of any depth, because the span of the training inputs is fixed. In deeper layers, the input of $W_\ell$ is a hidden representation, which changes during training. This adds the last term in Equation~\ref{eq:null2}. The proof uses only that $W_\ell$ multiplies a representation, so the theorem also holds for weight matrices inside other architectures.

\subsection{Discrete Time and Momentum}
In practice, one uses discrete steps and momentum. Weight decay is either added to the gradient (coupled) or applied directly to the weights (decoupled). The component $Z_1$ can be computed exactly in both cases.

\begin{proposition}[Coupled and decoupled decay]\label{prop:discrete}
Consider full-batch heavy ball with step $\eta$ and momentum $\beta\in[0,1)$ started at rest. For decoupled decay, $\theta_{n+1}=(1-\eta\lambda)\theta_n-\eta b_{n+1}$ with $b_{n+1}=\beta b_n+\nabla L_N(\theta_n)$, the first-layer null component is $Z_{1,n}=(1-\eta\lambda)^nZ_{1,0}$. For coupled decay, $b_{n+1}=\beta b_n+\nabla L_N(\theta_n)+\lambda\theta_n$ and $\theta_{n+1}=\theta_n-\eta b_{n+1}$, and if $\eta\lambda<(1-\sqrt\beta)^2$, its slow factor is
\[
\rho_0=\tfrac12\Bigl(1+\beta-\eta\lambda+\sqrt{(1+\beta-\eta\lambda)^2-4\beta}\Bigr)=1-\frac{\eta\lambda}{1-\beta}+O((\eta\lambda)^2).
\]
Hence the ratio of coupled to decoupled relaxation times of $Z_1$ tends to $1-\beta$ as $\eta\lambda\to0$.
\end{proposition}
\begin{proof}
$P_1\nabla_{W_1}L_N=0$ at every step. In the decoupled case the null component of $b$ stays zero. In the coupled case $Z_{n+1}=(1+\beta-\eta\lambda)Z_n-\beta Z_{n-1}$.
\end{proof}
For $\beta=0.9$ and the same $\lambda$, coupled decay is therefore ten times faster, as \citet{kim2026clock} found for linear models. The two schemes also converge to different solutions.

\begin{remark}\label{rem:leff}
A fixed point of the decoupled scheme satisfies $\nabla L_N=-(1-\beta)\lambda\theta$. It is a stationary point of Equation~\ref{eq:gf} for the decay $(1-\beta)\lambda$. At equal $\lambda$, the two schemes therefore have different end points.
\end{remark}

\section{Kernel Tracking}\label{sec:tracking}
This section derives the equation for the network function. We first treat arbitrary activations and then homogeneous ones, for which the result is easier to interpret.

\subsection{Arbitrary Activations}
Let $\mathsf I_\theta=\Kx K_{NN}^{+}=JJ_N^+$ be the \emph{interpolation operator} of the current kernel: it maps training values to the minimum-norm kernel interpolant. Let $g_\theta=J\theta$, the derivative of $f_\theta$ along radial scaling, and $g_N=J_N\theta$.

Weight decay alone would change the function by $-g_\theta$. The loss changes it as well, through the training residuals and the tangent kernel. If we eliminate the residuals, we obtain the following equation.

\begin{theorem}[Kernel tracking]\label{thm:track-gen}
Along the flow in Equation~\ref{eq:gf} with $\lambda>0$, at every time at which $K_{NN}$ is invertible,
\begin{equation}\label{eq:track-gen}
\partial_\tau f=-\bigl(g_\theta-\mathsf I_\theta g_N\bigr)+\mathsf I_\theta\,\partial_\tau F .
\end{equation}
\end{theorem}
\begin{proof}
By the chain rule $\partial_\tau f=\frac1\lambda J\dot\theta=-g_\theta-\frac1{\lambda N}\Kx(F-y)$. On the training inputs this reads $\partial_\tau F=-g_N-\frac1{\lambda N}K_{NN}(F-y)$, so $\frac1{\lambda N}(F-y)=-K_{NN}^{-1}(g_N+\partial_\tau F)$. Substitute.
\end{proof}
The labels no longer appear in Equation~\ref{eq:track-gen}. The first term is the error that the current kernel makes when it interpolates the function $g_\theta$ from the training inputs. The second term carries the remaining change of the training outputs over to the other inputs, and it is small after interpolation. From then on, the function changes at unseen inputs only because the kernel cannot reproduce $g_\theta$ there.

\subsection{Homogeneous Activations}
For homogeneous networks $g_\theta=Qf_\theta$, and the chain rule gives $\partial_\tau f=-Qf-\frac1{\lambda N}\Kx(F-y)$, the equation of \citet{bordelon2022self}. We now eliminate the residual $F-y$ from it. This time we use a ridge, so $K_{NN}$ need not be invertible. Let
\begin{equation}\label{eq:ridge}
f^\lambda_\theta=\Kx A_\theta^{-1}y,\qquad A_\theta=K_{NN}+Q\lambda N\,I,\qquad f^0_\theta=\mathsf I_\theta\,y .
\end{equation}
The function $f^\lambda_\theta$ is the kernel ridge predictor with the current tangent kernel, the ridge $Q\lambda N$, and the true labels $y$. If the kernel were held fixed from now on, training would converge to this function.

\begin{theorem}[Kernel tracking, homogeneous case]\label{thm:track-hom}
Let $f_\theta$ be positively homogeneous of degree $Q$ in $\theta$. Along the flow in Equation~\ref{eq:gf}, for every $\lambda>0$ and all times,
\begin{equation}\label{eq:track-hom}
\partial_\tau f=-Q\bigl(f-f^\lambda_\theta\bigr)+\Kx A_\theta^{-1}\partial_\tau F .
\end{equation}
With $e=f-\fs$ and the \emph{kernel error} $\varepsilon=f^\lambda_\theta-\fs$,
\begin{equation}\label{eq:track-int}
e(\tau)=e^{-Q(\tau-\tau_0)}e(\tau_0)+\int_{\tau_0}^\tau e^{-Q(\tau-s)}\bigl[Q\,\varepsilon(s)+\Kx A_{\theta(s)}^{-1}\partial_sF\bigr]ds .
\end{equation}
\end{theorem}
\begin{proof}
On the data $\lambda N\partial_\tau F=-A_\theta F+K_{NN}y$, so $F=A_\theta^{-1}(K_{NN}y-\lambda N\partial_\tau F)$ and $F-y=-Q\lambda NA_\theta^{-1}y-\lambda NA_\theta^{-1}\partial_\tau F$. Substitute this into $\partial_\tau f=-Qf-\frac1{\lambda N}\Kx(F-y)$ and integrate.
\end{proof}
The first term in Equation~\ref{eq:track-hom} pulls the network toward $f^\lambda_\theta$ at the rate $Q$ in slow time. The function $f^\lambda_\theta$ moves as well, because the kernel depends on $\theta$. Equation~\ref{eq:track-int} solves this equation for the test error. It is an average of the kernel error over the recent past, with a memory of length $1/Q$, plus a contribution from training outputs that are still moving. Figure~\ref{fig:tracking} shows this for two networks with three layers. The theorem has three consequences.

\begin{corollary}[Stationary points are their own kernel predictors]\label{cor:selfkernel}
At a stationary point of a homogeneous network with $\lambda>0$, $f_\theta=f^\lambda_\theta$.
\end{corollary}
\citet{bordelon2022self} obtained this formula for the final function. Equation~\ref{eq:track-hom} contains the same formula with the current kernel and describes how the network gets there.

\begin{corollary}[Fixed kernel]\label{cor:lazy}
If $K$ and $F$ are constant on $[\tau_0,\tau_1]$, then $e(\tau)-\varepsilon=e^{-Q(\tau-\tau_0)}(e(\tau_0)-\varepsilon)$ there. The test error therefore settles at $\norm\varepsilon$ within a slow time of order $1/Q$, and any later change requires the kernel, or the outputs on the data, to move.
\end{corollary}

If the kernel stops changing after the data are fitted, as in lazy training \citep{chizat2019lazy}, the test error thus settles within a slow time of order $1/Q$. A longer delay, as in grokking, requires that the kernel keeps changing. The next proposition describes the parameters $\theta_T$ that represent the target and whose kernel also predicts it.

\begin{proposition}[Parameters that represent the target]\label{prop:compat}
Let $f$ be homogeneous and let $\theta_T$ satisfy $f_{\theta_T}=\fs$. Then
\begin{equation}\label{eq:compat}
\fs-f^0_{\theta_T}=\tfrac1Q\,J\Pi_N\theta_T,\qquad \norm{\Pi_g\theta_T}^2_{G_{\mathrm{pop}}}=Q^2\,\norm{\fs-f^0_{\theta_T}}^2_{L^2_\mu}.
\end{equation}
So the kernel at $\theta_T$ predicts the target from the data if and only if $\Pi_g\theta_T=0$.
\end{proposition}
\begin{proof}
$y=\frac1QJ_N\theta_T$, hence $f^0_{\theta_T}=\frac1QJJ_N^+J_N\theta_T=\frac1QJ(I-\Pi_N)\theta_T$. Also $J\Pi_N\theta_T=J\Pi_g\theta_T$, and $J$ is injective on $\Sg$.
\end{proof}
A network can therefore represent the target exactly although its own kernel does not predict the target from the data. Such a parameter has a component in the grokking subspace, and weight decay moves the network away from it. For linear models and $\lambda\to0$, the condition $\Pi_g\theta_T=0$ is the compatibility condition of \citet{kim2026clock}.

\section{Slow Flow on the Interpolation Fiber}\label{sec:slow}
The previous section shows that the network moves toward its kernel predictor. This section explains, for small weight decay, why the two differ. For homogeneous networks, $Q$ times their difference is the gradient of the representation cost on the interpolation fiber. The network therefore moves so that its function becomes cheaper to represent.

\subsection{The Slow Flow}
Let $\mathcal M=\{\theta:F(\theta)=y\}$ and assume $J_N$ is surjective on $\mathcal M\cap U$. As $\lambda\to0$ the trajectory, viewed in slow time, first reaches $\mathcal M$ and then follows
\begin{equation}\label{eq:slow}
\partial_\tau\theta=-\Pi_N(\theta)\,\theta ,
\end{equation}
the Riemannian gradient flow of $\frac12\norm\theta^2$ on $\mathcal M$. Precise conditions are given by \citet{boursier2025grokking}; see also \citet{musat2025geometry}. From here to the end of the section $\theta(\tau)$ solves Equation~\ref{eq:slow}.

This flow follows $-\theta$ except for the component that would change the training outputs. In function space, it is the equation of Section~\ref{sec:tracking} without the term $\partial_\tau F$.

\begin{proposition}[Slow flow in function space]\label{prop:slowf}
$\partial_\tau f=-J\Pi_N\theta=-\bigl(g_\theta-\mathsf I_\theta g_N\bigr)$. If $f$ is homogeneous, $\partial_\tau f=-Q\,(f-f^0_\theta)$.
\end{proposition}
\begin{proof}
$J\Pi_N\theta=J\theta-JJ_N^+J_N\theta=g_\theta-\mathsf I_\theta g_N$. In the homogeneous case $g_N=Qy$.
\end{proof}

\subsection{Gradient of the Representation Cost}
The slow flow decreases the norm of $\theta$. We therefore expect the function to move so that its representation cost decreases. The next theorem confirms this at parameters of minimal norm.

\begin{theorem}[Gradient on the fiber]\label{thm:fibergrad}
Let Assumptions~\ref{ass:smooth} and~\ref{ass:rank} hold, let $\theta\in U$ be norm-minimal, and let $\Rep$ be differentiable at $f=\Phi(\theta)$. Then
\begin{equation}\label{eq:fibergrad}
J\Pi_N\theta=\grad^{\,\Fib(f)}_{\,\gopt}\Rep(f),
\end{equation}
the gradient of $\Rep$ restricted to $\Fib(f)$, in the optimizer metric at $\theta$. If $f$ is homogeneous and $F(\theta)=y$, the left side equals $Q\,(f-f^0_\theta)$.
\end{theorem}
\begin{proof}
The function $\vartheta\mapsto\frac12\norm\vartheta^2-\Rep(\Phi(\vartheta))$ is nonnegative on $U$ and vanishes at $\theta$, so its derivative there is zero:
\begin{equation}\label{eq:envelope}
d\Rep(f)[Jv]=\ip\theta v\qquad\text{for all }v\in\R^P .
\end{equation}
By Lemma~\ref{lem:horizontal}, $\theta\perp\Npop$, so $\Pi_N\theta\in\Sg$, and by Proposition~\ref{prop:bundle} it is the horizontal lift of $J\Pi_N\theta\in T_f\Fib(f)$. For $h\in T_f\Fib(f)$ with lift $\tilde h\in\Sg$,
\[
\gopt(J\Pi_N\theta,h)=\ip{\Pi_N\theta}{\tilde h}=\ip\theta{\tilde h}=d\Rep(f)[h].
\]
The last claim is Proposition~\ref{prop:slowf}.
\end{proof}
At a parameter of minimal norm, the network thus follows the steepest descent of the cost among the functions that fit the data. If the network is homogeneous, it agrees with its kernel predictor exactly at the points where the cost is stationary on the fiber. In the example of Section~\ref{sec:toy}, the network at $\beta=(0.6,0.4)$ moves toward $(1,0)$ because the cost decreases in this direction.

The assumption of minimal norm is needed. The left side of Equation~\ref{eq:fibergrad} describes the slow flow at every parameter, but it is a gradient only at parameters of minimal norm, and in general the slow flow does not preserve this property. For modular addition, all balanced parameters near the target have minimal norm (Section~\ref{sec:modular}).

\subsection{Long-Time Behavior}
As long as the network differs from its kernel predictor, the slow flow decreases the norm of $\theta$. Since the norm is finite, this cannot go on forever.

\begin{theorem}[Bound on the difference]\label{thm:gap}
Suppose that the solution of Equation~\ref{eq:slow} exists for all $\tau\ge0$. Then $\norm\theta$ is nonincreasing and
\[
\int_0^\infty\norm{\Pi_N\theta}^2d\tau\le\tfrac12\norm{\theta(0)}^2 .
\]
If $f$ is homogeneous, then with $C=\sup_{\tau\ge0}\norm{G_{\mathrm{pop}}(\theta(\tau))}_{\mathrm{op}}<\infty$,
\begin{equation}\label{eq:gap}
\int_0^\infty\norm{f-f^0_\theta}^2_{L^2_\mu}\,d\tau\le\frac{C}{2Q^2}\,\norm{\theta(0)}^2 .
\end{equation}
\end{theorem}
\begin{proof}
$\frac{d}{d\tau}\frac12\norm\theta^2=-\ip\theta{\Pi_N\theta}=-\norm{\Pi_N\theta}^2$. So $\theta$ stays in a compact ball, on which $G_{\mathrm{pop}}$ is bounded. By Proposition~\ref{prop:slowf}, $Q^2\norm{f-f^0_\theta}^2=\norm{J\Pi_N\theta}^2\le C\norm{\Pi_N\theta}^2$.
\end{proof}
The bound does not depend on the task. It implies that the difference becomes arbitrarily small at some late times. It does not imply that the network is then close to the target, and we introduce a separate name for this case.

\begin{definition}[Kernel alignment]\label{def:alignment}
The trajectory \emph{aligns} if $f^0_{\theta(\tau)}\to\fs$ in $L^2_\mu$ as $\tau\to\infty$.
\end{definition}

\begin{corollary}\label{cor:equiv}
Let $f$ be homogeneous and let $\theta(\tau)\to\theta_\infty$ with $J_N(\theta_\infty)$ surjective. Then $f_{\theta_\infty}=f^0_{\theta_\infty}$, and the trajectory aligns if and only if $f_{\theta_\infty}=\fs$.
\end{corollary}
\begin{proof}
The limit is an equilibrium of Equation~\ref{eq:slow}, so $\Pi_N\theta_\infty=0$. Since $J_N$ stays surjective near $\theta_\infty$, $\theta\mapsto f^0_\theta$ is continuous there.
\end{proof}
A homogeneous network and its kernel predictor thus agree at the end of every convergent trajectory whose limit has a surjective $J_N$. Whether they agree on the target depends on the task. We prove that they do for modular addition (Section~\ref{sec:modular}), but we have no criterion for general tasks.

\section{Relaxation Rates at the End of Training}\label{sec:clocks}
In a linear model, free directions decay at the rate $\lambda$. In a nonlinear network the rate is different. At a regularized solution the training residuals are not zero but of order $\lambda$. Multiplied by the second derivative of the network, they add a curvature of order $\lambda$ to the loss, which is as large as the curvature of the weight decay term. This section computes the resulting rates.

\subsection{Relative Curvature}
\begin{assumption}[Regular end point]\label{ass:end}
$(\theta_\lambda)_{0<\lambda<\lambda_1}$ are stationary points of Equation~\ref{eq:gf} with $\norm{\theta_\lambda-\theta_0}=o(\sqrt\lambda)$ as $\lambda\to0$, and $F(\theta_0)=y$.
\end{assumption}
The matrix $J_N$ need not have full rank. This matters because trained networks often contain dead neurons, or have fewer visible directions than there are samples. The assumption excludes only solutions that approach $\theta_0$ more slowly than $\sqrt\lambda$.

\begin{lemma}[Scaled residual]\label{lem:alpha}
Under Assumptions~\ref{ass:smooth} and~\ref{ass:end}, with $J_0=J_N(\theta_0)$,
\[
\alpha:=-\lim_{\lambda\to0}\frac{F(\theta_\lambda)-y}{\lambda N}=(J_0^\top)^+\theta_0,\qquad J_0^\top\alpha=\theta_0 .
\]
\end{lemma}
\begin{proof}
Let $\delta=\theta_\lambda-\theta_0$ and $r=F(\theta_\lambda)-y=J_0\delta+O(\norm\delta^2)$. The component of $r$ outside $\Ran J_0$ is $O(\norm\delta^2)=o(\lambda)$. Stationarity reads $J_N(\theta_\lambda)^\top r=-\lambda N\theta_\lambda$, so $J_0^\top r=-\lambda N\theta_0+o(\lambda)+O(\norm\delta\norm r)$. As $J_0^\top$ is injective on $\Ran J_0$, first $r=O(\lambda)$, and then $J_0^\top r/(\lambda N)\to-\theta_0$. Hence $\theta_0\in\Ran J_0^\top$ and $r/(\lambda N)\to-(J_0^\top)^+\theta_0$.
\end{proof}
The vector $\alpha_i$ is the negative residual at the $i$th sample in units of $\lambda N$. It measures how strongly this sample pulls against weight decay, and it is a Lagrange multiplier for the constraint $f_\theta(x_i)=y_i$.

\begin{definition}[Relative curvature]\label{def:kappa}
The \emph{relative curvature} at $\theta_0$ is the quadratic form on $\Ntr(\theta_0)=\Ker J_0$ given by
\begin{equation}\label{eq:C}
\mathcal C=\Pi_N\Bigl(I-\sum_{i=1}^N\ip{\alpha_i}{\nabla^2_\theta f_\theta(x_i)}\Bigr)\Pi_N .
\end{equation}
Its eigenvalues are denoted $\kappa_j$.
\end{definition}

\begin{theorem}[Relaxation rates]\label{thm:spectrum}
Under Assumptions~\ref{ass:smooth} and~\ref{ass:end}, as $\lambda\to0$ the Hessian of $L_N+\frac\lambda2\norm\cdot^2$ at $\theta_\lambda$ has $\dim\Ntr(\theta_0)$ eigenvalues of the form $\lambda\kappa_j+o(\lambda)$. The others stay bounded below by a positive constant. If $J_0$ is surjective, $\mathcal C$ is the Riemannian Hessian of $\frac12\norm\theta^2$ on $\{F=y\}$ at $\theta_0$.
\end{theorem}
\begin{proof}
Write the regularized Hessian at $\theta_\lambda$ as $G_N(\theta_\lambda)+\lambda(I+\rho_\lambda)$ with $\rho_\lambda=\frac1{\lambda N}\sum_i\ip{f(x_i)-y_i}{\nabla^2f(x_i)}$, which converges to $-\sum_i\ip{\alpha_i}{\nabla^2f_{\theta_0}(x_i)}$ by Lemma~\ref{lem:alpha}. Use the fixed splitting $\Ntr(\theta_0)^\perp\oplus\Ntr(\theta_0)$ and $\delta=\theta_\lambda-\theta_0$. For $v\in\Ntr(\theta_0)$, $J_N(\theta_\lambda)v=O(\norm\delta)\norm v$. So the Hessian is
\[
\begin{pmatrix}G_N(\theta_0)+o(1)&O(\norm\delta+\lambda)\\ O(\norm\delta+\lambda)&\lambda\,\mathcal C+O(\norm\delta^2)+o(\lambda)\end{pmatrix},
\]
where $G_N(\theta_0)\ge\mu_0>0$ on the first block. The Schur complement of that block is $\lambda\,\mathcal C+O((\norm\delta+\lambda)^2)+o(\lambda)=\lambda\,\mathcal C+o(\lambda)$. The same computation applies after subtracting $zI$ with $z=O(\lambda)$, so the eigenvalues of order $\lambda$ are those of $\lambda\,\mathcal C$ up to $o(\lambda)$. For the last claim, $\mathcal C$ is the projected Hessian of the Lagrangian $\frac12\norm\theta^2-\ip\alpha{F-y}$, whose multiplier is fixed by $\theta_0=J_0^\top\alpha$.
\end{proof}
For small $\lambda$, the eigenvalues thus split into those that do not depend on $\lambda$ to leading order and those of the form $\lambda\kappa_j$. The next proposition gives a sufficient condition for Assumption~\ref{ass:end}.

\begin{proposition}[Existence of regularized solutions]\label{prop:branch}
Let $\sigma\in C^3$. Suppose $F(\theta_0)=y$, $\theta_0\in\Ran J_N(\theta_0)^\top$, and $\mathcal C$, with $\alpha=(J_0^\top)^+\theta_0$, is invertible on $\Ntr(\theta_0)$. Then for small $\lambda\ge0$ there is a continuous family of stationary points $\theta_\lambda$ with $\norm{\theta_\lambda-\theta_0}=O(\lambda)$.
\end{proposition}
\begin{proof}
Put $\theta=\theta_0+\lambda\xi$ and $\xi=\xi_\perp+\zeta$ along $\Ntr^\perp\oplus\Ntr$. Divide the $\Ntr^\perp$ component of $\nabla L_N(\theta)+\lambda\theta=0$ by $\lambda$ and the $\Ntr$ component by $\lambda^2$. Both quotients, and their derivatives in $\xi$, extend continuously to $\lambda=0$, because $\sigma\in C^3$, $\Pi_N\theta_0=0$, and $\Pi_NJ_0^\top=0$. At $\lambda=0$ the first reads $G_N\xi_\perp+\theta_0=0$, which determines $\xi_\perp$ and gives $J_0\xi/N=-\alpha$. The second reads $\Pi_N(I-\sum_i\ip{\alpha_i}{\nabla^2f(x_i)})(\xi_\perp+\zeta)=0$, whose derivative in $\zeta$ is $\mathcal C$. The system is block triangular with invertible blocks. The implicit function theorem, in the version that requires only continuity in the parameter $\lambda$, gives a continuous $\xi(\lambda)$.
\end{proof}

\begin{remark}[Continuous symmetries]\label{rem:orbits}
If a compact group acts orthogonally and preserves $f$, then $\mathcal C$ vanishes along its orbits. The proposition then applies on a slice transverse to the orbit.
\end{remark}

A free direction with relative curvature $\kappa$ decays in a time $1/(\kappa\lambda)$. For $\kappa=1$, this is the weight-decay clock of Section~\ref{sec:laws}. An example is the parameter $a_2$ in Section~\ref{sec:toy}. For $\kappa<1$ the residuals slow the decay down, and for $\kappa>1$ they speed it up. At a local minimum all $\kappa_j$ are nonnegative, and a negative value means that the end point is a saddle. With coupled weight decay and momentum $\beta$, all times are shorter by the factor $1-\beta$. Below we also call the eigenvalues of the regularized Hessian at fixed $\lambda>0$, divided by $\lambda$, relative curvatures.

\subsection{Structure of the Residual Curvature}
At a stationary point let $R_N=\frac1N\sum_i\ip{f(x_i)-y_i}{\nabla^2_\theta f(x_i)}$, so that $\nabla^2L_N=G_N+R_N$.

The matrix $R_N$ contains second derivatives of a deep network. On several directions, however, it can be computed exactly.

\begin{theorem}[Residual curvature on special directions]\label{thm:structure}
Let $\theta$ be a stationary point of Equation~\ref{eq:gf} with $\lambda>0$.
\begin{enumerate}[label=(\alph*),leftmargin=2em,itemsep=2pt,topsep=2pt]
\item \textbf{Null directions, any $\sigma\in C^2$.} Let $\mathcal Z=\{v:H_{\ell-1}v_\ell=0\ \forall\ell\}$. Then $\mathcal Z\subseteq\Ntr$, and $\ip v{R_Nw}=0$ for all $v,w\in\mathcal Z$.
\item \textbf{Radial directions, $\sigma$ $k$-homogeneous.} $R_N\theta^{(\ell)}=-\lambda\,(q_\ell\theta-\theta^{(\ell)})$. In particular $R_N\theta=-(Q-1)\lambda\,\theta$.
\item \textbf{One layer at a time, $\sigma$ piecewise linear.} Away from kinks the diagonal blocks of $R_N$ vanish: $\ip v{R_Nv}=0$ if $v$ is supported in a single layer.
\item \textbf{Linear symmetries.} If $A$ is symmetric with $f_{e^{sA}\theta}=f_\theta$, then $(\nabla^2L_N+\lambda I)A\theta=2\lambda\,A\theta$. If $A$ is antisymmetric, then $(\nabla^2L_N+\lambda I)A\theta=0$.
\end{enumerate}
\end{theorem}
\begin{proof}
(a) Let $v\in\mathcal Z$. By induction on $\ell$, the training representations at $\theta+v$ equal those at $\theta$: if $H_{\ell-1}$ is unchanged, so is $H_{\ell-1}(W_\ell+v_\ell)$. Thus $F$ is constant on the affine space $\theta+\mathcal Z$, and both its first and second derivatives along $\mathcal Z$ vanish.

(b) Differentiate $\ip{\theta^{(\ell)}}{\nabla f}=q_\ell f$ in $\theta$: $\nabla^2f\,\theta^{(\ell)}=q_\ell\nabla f-(\nabla f)^{(\ell)}$. Contract with the residual and use $\nabla L_N=-\lambda\theta$. Sum over $\ell$.

(c) With the other layers fixed and no kink crossed, $f(x_i)$ is affine in $W_\ell$.

(d) For any generator, $e^{sA^\top}\nabla L_N(e^{sA}\theta)=\nabla L_N(\theta)$. Differentiate at $s=0$: $\nabla^2L_N\,A\theta=-A^\top\nabla L_N=\lambda A^\top\theta$. So $(\nabla^2L_N+\lambda I)A\theta=\lambda(A+A^\top)\theta$.
\end{proof}
By part (a), the residuals add no curvature within the directions that have no effect on any training representation. By part (c), a change in a single layer of a ReLU network has no such curvature either, so a deviation from $\kappa=1$ requires that several layers move together. By part (d), rescaling directions have $\kappa=2$. Rotational symmetries have $\kappa=0$ and never relax, but they do not change the function.

\subsection{Why the Rate Is \texorpdfstring{$\kappa$ and Not $Q$}{kappa and Not Q}}
Equation~\ref{eq:track-hom} contains the rate $Q$, which is large for deep networks, whereas the rates $\kappa$ are typically of order one or smaller. Both statements are correct, because the kernel predictor changes together with the network. The next theorem computes by how much.

\begin{theorem}[Response of the kernel predictor]\label{thm:carry}
Let $\theta$ be a stationary point of Equation~\ref{eq:gf} with $\lambda>0$ and let $(\nabla^2L_N+\lambda I)v=\kappa\lambda v$.
\begin{enumerate}[label=(\alph*),leftmargin=2em,itemsep=2pt,topsep=2pt]
\item If $f$ is homogeneous of degree $Q$, then
\begin{equation}\label{eq:carry}
D_\theta f^\lambda_\theta[v]=\Bigl(1-\frac\kappa Q\Bigr)Jv+\frac\kappa Q\,\Kx A_\theta^{-1}J_Nv .
\end{equation}
\item For any $\sigma\in C^2$, if $K_{NN}$ is invertible, then $D_\theta\bigl(g_\theta-\mathsf I_\theta g_N\bigr)[v]=\kappa\,\bigl(Jv-\mathsf I_\theta J_Nv\bigr)$.
\end{enumerate}
\end{theorem}
\begin{proof}
Let $V(\theta)=-\nabla L_N(\theta)-\lambda\theta$. The proof of Theorem~\ref{thm:track-hom} is pointwise in $\theta$: for every $\theta$,
\[
\tfrac1\lambda JV=-Q(f_\theta-f^\lambda_\theta)+\tfrac1\lambda\Kx A_\theta^{-1}J_NV .
\]
At a stationary point $V=0$ and $DV[v]=-\kappa\lambda v$. Differentiating in the direction $v$ gives $-\kappa Jv=-Q(Jv-Df^\lambda_\theta[v])-\kappa\Kx A_\theta^{-1}J_Nv$, which is (a). Part (b) follows in the same way from Equation~\ref{eq:track-gen}.
\end{proof}
Suppose that $v$ does not change the training outputs, so that only the first term in Equation~\ref{eq:carry} remains. If the network is perturbed by $v$, its kernel predictor then changes by the fraction $1-\kappa/Q$ of the same perturbation. The difference between the two is only the fraction $\kappa/Q$, and relaxation at the rate $Q$ over this difference gives the rate $\kappa$. With a fixed kernel, the rate would be $Q$.

\begin{example}[Deep linear networks]\label{ex:linear}
Let $f(x)=\varphi(x)W_1\cdots W_L$ with fixed features $\varphi$ whose training matrix is rank deficient. Here $Q=L$, and first-layer null directions have $\kappa=1$. The kernel predictor changes by the fraction $(L-1)/L$ of the perturbation, and the rate is $1$ instead of $L$.
\end{example}

The test loss decays at the same rates, or at twice these rates.

\begin{proposition}[Speed of the test loss]\label{prop:speed}
Let $\theta(\tau)=\theta_*+a\,e^{-\kappa\tau}v+o(e^{-\kappa\tau})$ with $\kappa>0$, $a\ne0$. Then
\[
\Lpop(\theta(\tau))-\Lpop(\theta_*)=a\,\ip{\nabla\Lpop(\theta_*)}{v}\,e^{-\kappa\tau}+o(e^{-\kappa\tau}).
\]
If $f_{\theta_*}=\fs$, then $\Lpop(\theta(\tau))=\frac{a^2}2\norm{Jv}^2_{L^2_\mu}e^{-2\kappa\tau}+o(e^{-2\kappa\tau})$.
\end{proposition}
\begin{proof}
Taylor expansion. If $f_{\theta_*}=\fs$, then $f_\theta-\fs=J(\theta-\theta_*)+O(\norm{\theta-\theta_*}^2)$.
\end{proof}
The second case applies if the end point is the target itself. For $\lambda>0$ the end point is only close to the target. The rate $2\kappa$ is then visible for some time, and the rate $\kappa$ takes over at the very end. \citet{kim2026clock} found the same two rates for linear models.

\subsection{Growth of Dead Neurons}\label{sec:birth}
Weight decay removes neurons that are not used. Whether such a neuron can grow again depends on the behavior of the activation at zero.

Let $\theta$ be a stationary point, $\lambda>0$, and suppose a neuron of hidden layer $\ell$ is \emph{dead}: its incoming weights $u$ and outgoing weights $w$ are zero. Let $\sigma(z)=\sigma_1(z)+o(\abs z)$ at $0$ with $\sigma_1$ positively $1$-homogeneous: $\sigma_1(z)=\sigma'(0)z$ if $\sigma$ is differentiable with $\sigma(0)=0$, and $\sigma_1=\sigma$ for ReLU. Put $h_i=h_{\ell-1}(x_i)$ and $\alpha_i=-(f(x_i)-y_i)/(\lambda N)$. Let $\beta_i\in\R^{d_{\ell+1}}$ be the gradient of $\ip{\alpha_i}{f(x_i)}$ with respect to the preactivations of layer $\ell+1$, assumed to exist. Define
\begin{equation}\label{eq:birth}
\Psi(u,w)=\sum_{i=1}^N\sigma_1(h_iu)\,\ip w{\beta_i},\qquad \rho=\max_{\norm u=\norm w=1}\Psi(u,w)=\max_{\norm u=1}\Bigl\lVert\sum_i\sigma_1(h_iu)\,\beta_i\Bigr\rVert .
\end{equation}

\begin{theorem}[Dead neurons]\label{thm:birth}
Perturbing only the dead neuron to $(u,w)$ changes the regularized loss by
\begin{equation}\label{eq:birthloss}
\lambda\bigl[\tfrac12\norm u^2+\tfrac12\norm w^2-\Psi(u,w)\bigr]+o(\norm u^2+\norm w^2).
\end{equation}
\begin{enumerate}[label=(\alph*),leftmargin=2em,itemsep=2pt,topsep=2pt]
\item If $\rho<1$ the dead neuron is stable: the change is at least $\frac{1-\rho}2\lambda(\norm u^2+\norm w^2)$ to leading order. If $\rho>1$, $\theta$ is not a local minimizer. If moreover $\Psi$ is differentiable at a maximizer $(u_*,w_*)$, the leading-order flow has the invariant ray $(u,w)=c(\tau)(u_*,w_*)$ with $c(\tau)=c(0)e^{(\rho-1)\tau}$.
\item If $\sigma$ is differentiable at $0$ with $\sigma(0)=0$, the dead neuron contributes the relative curvatures $1\pm\abs{\sigma'(0)}s_j$ and $1$, where $s_j$ are the singular values of $\sum_ih_i^\top\beta_i$.
\item If $\sigma(z)=o(\abs z)$ at $0$, then $\Psi=0$. Every relative curvature of a dead neuron equals $1$, whatever the data.
\end{enumerate}
\end{theorem}
\begin{proof}
The neuron adds $\sigma(h_iu)w$ to the preactivations of layer $\ell+1$. To second order this changes $\frac1{2N}\sum_i\norm{f(x_i)-y_i}^2$ by $\frac1N\sum_i\ip{f(x_i)-y_i}{\cdot}=-\lambda\sum_i\sigma(h_iu)\ip w{\beta_i}$; the square of the change in $f$ is of fourth order. There are no cross terms with other parameters, because the added term is bilinear in $(\sigma(h_iu),w)$. This gives Equation~\ref{eq:birthloss}.

(a) By homogeneity $\Psi(u,w)\le\rho\norm u\norm w\le\frac\rho2(\norm u^2+\norm w^2)$. At $(cu_*,cw_*)$ the bracket is $c^2(1-\rho)$. At a maximizer, Lagrange multipliers and Euler's identity give $\nabla_u\Psi=\rho u_*$ and $\nabla_w\Psi=\rho w_*$, so the leading-order flow $\partial_\tau(u,w)=\nabla\Psi-(u,w)$ is radial with rate $\rho-1$.

(b) Here $\Psi(u,w)=\sigma'(0)\,u^\top(\sum_ih_i^\top\beta_i)w$, and the bracket has Hessian $\bigl(\begin{smallmatrix}I&-B\\-B^\top&I\end{smallmatrix}\bigr)$ with $B=\sigma'(0)\sum_ih_i^\top\beta_i$.

Part (c) is immediate.
\end{proof}
The number $\rho$ compares two effects of a small new neuron: the largest possible reduction of the training loss, and the weight decay that the neuron adds. If $\rho>1$, the reduction is larger, and the neuron grows at the rate $\rho-1$. If $\rho<1$, every small neuron decays. Networks with ReLU, tanh, or GELU can therefore add neurons late in training. Networks with $z^2$ or $\max(z,0)^2$ cannot. For these activations, the contribution of a small neuron to the function is of third order in its weights, whereas its weight decay is of second order.

\section{Collapse}\label{sec:collapse}
The second phase takes a time of order $1/\lambda$, so a larger weight decay shortens it. If the weight decay is too large, however, the network does not fit the data at all, and its weights decay to zero. This section bounds the value of $\lambda$ at which this happens. For $Q>2$ the change is abrupt: as $\lambda$ increases, the outputs jump from a size comparable to the labels to zero.

Let $\sigma$ be $k$-homogeneous. We write $\norm F_N^2=\frac1N\norm F^2$, $Y=\norm y_N>0$, and
\[
M=\max_{\norm\theta=1}\norm{F(\theta)}_N,\qquad a=\frac{(Q-2)\,Y}{2(Q-1)} .
\]
Here $M$ is the largest output on the training inputs that the network can produce with weights of norm one, and $a$ is the output size at which the bound in part (a) below allows the largest $\lambda$.

\begin{theorem}[Bounds on the collapse]\label{thm:collapse}
Let $f$ be homogeneous of degree $Q>2$ with $M>0$, and let $\lambda>0$.
\begin{enumerate}[label=(\alph*),leftmargin=2em,itemsep=2pt,topsep=2pt]
\item Every stationary point with $s=\norm{F}_N\neq0$ satisfies
\begin{equation}\label{eq:collapse}
s+\frac{\lambda M^{-2/Q}}Q\,s^{2/Q-1}\le Y .
\end{equation}
If $\lambda>\bar\lambda_c:=Q\,M^{2/Q}\,a^{1-2/Q}\,(Y-a)$, then $\theta=0$ is the only stationary point.
\item If some $\theta$ satisfies $\lambda<(Y^2-\norm{F(\theta)-y}_N^2)/\norm\theta^2$, every global minimizer is nonzero.
\item The point $\theta=0$ is a strict local minimizer for every $\lambda>0$, and stationary points with $F\neq0$ have $\norm F_N$ bounded away from $0$.
\end{enumerate}
\end{theorem}
\begin{proof}
(a) Pair $\nabla L_N=-\lambda\theta$ with $\theta$ and use Equation~\ref{eq:euler}: $\lambda\norm\theta^2=Q\ip{y-F}F_N\le Qs(Y-s)$. By homogeneity $s\le M\norm\theta^Q$, so $\norm\theta^2\ge(s/M)^{2/Q}$. Combine. The resulting bound $\lambda\le QM^{2/Q}s^{1-2/Q}(Y-s)$ is largest at $s=a$. If $s=0$, the first identity gives $\theta=0$.

(b) The objective at $\theta$ is below its value $\frac12Y^2$ at $0$. Minimizers exist by coercivity.

(c) $L_N(\theta)\ge\frac12Y^2-YM\norm\theta^Q$ and $Q>2$. The left side of Equation~\ref{eq:collapse} diverges as $s\to0$.
\end{proof}
Part (b) can be evaluated at any parameter found during training, and it then gives a value of $\lambda$ at which a nonzero solution exists. For deep linear networks, \citet{ziyin2022exact} showed that weight decay can make zero a local minimum if there is more than one hidden layer. Part (c) gives such a statement for all homogeneous networks with $Q>2$. It also says that a stationary point cannot have arbitrarily small nonzero outputs. When $\lambda$ increases, a nonzero solution therefore disappears at a finite size.

\begin{remark}[Order of the transition]\label{rem:order}
For $Q=2$ the same argument gives no stationary point with $F\ne0$ once $\lambda\geq 2YM$, and $s$ may tend to zero continuously. For ReLU networks $Q=L$, so the jump requires at least three layers. For quadratic activations, two layers suffice, since $Q=3$.
\end{remark}

For deep linear networks with whitened inputs, the singular modes decouple, and Equation~\ref{eq:collapse} becomes an equality for each mode. Table~\ref{tab:collapse} compares the two bounds with the measured transition.

\section{Analytic Activations}\label{sec:analytic}
So far we have assumed that ranks are locally constant, that the kernel is invertible, or that training converges. For analytic activations, these properties can be proved. The reason is that a real analytic function that vanishes on a set of positive measure vanishes everywhere. A rank condition that holds at one parameter therefore holds at almost every parameter.

\begin{assumption}[Analytic setting]\label{ass:analytic}
$\sigma$ is real analytic on $\R$. The measure $\mu$ is given by a positive density on a bounded connected open set $O\subset\R^{d_0}$, and $\mathcal K=\overline O$. The training inputs are independent draws from $\mu$. If the input contains a constant coordinate, $O$ is understood as an open subset of the corresponding affine hyperplane, and $d_0$ is replaced by $\dim O$ in the dimension counts below.
\end{assumption}

\paragraph{Covered activations.} The assumption covers tanh, sin, erf, GELU, SiLU, sigmoid, softplus, and all polynomials. It excludes ReLU, leaky ReLU, ELU, and $\max(z,0)^2$. The behavior near zero will matter for collapse. If $\sigma(0)=0$, we write
\[
\sigma(z)=c\,z^k+O(z^{k+1}),\qquad c\neq0 .
\]
Then $k=1$ for tanh and sin (with $c=1$), for erf ($c=2/\sqrt\pi$), and for GELU and SiLU ($c=1/2$), whereas $\sigma(0)\neq0$ for sigmoid and softplus. An analytic activation that is also $k$-homogeneous is $c\,z^k$ with integer $k$. For all other analytic activations, the homogeneous theory enters only through the behavior near $\theta=0$ (Theorem~\ref{thm:origin}).

\subsection{Generic Ranks}
Two facts are used throughout: a real analytic function on a connected open set that is not identically zero has a zero set of measure zero, and in one variable its zeros are isolated \citep{krantz2002primer}.

The following theorem applies these facts to the minors of $J_N$, $H_\ell$, and $G_{\mathrm{pop}}$.

\begin{theorem}[Generic ranks]\label{thm:genrank}
Let Assumption~\ref{ass:analytic} hold and fix the training inputs. There is a closed set $E\subset\R^P$ of measure zero outside of which $\rank G_{\mathrm{pop}}$, $\rank G_N$, all $\rank H_\ell$ and all $\dim\Sg_{\le\ell}$ are locally constant and equal to generic values, the ranks being maximal.
\begin{enumerate}[label=(\alph*),leftmargin=2em,itemsep=2pt,topsep=2pt]
\item Assumption~\ref{ass:rank} holds on the open dense set $\R^P\setminus E$.
\item If $\theta(0)\notin E$, then along the flow in Equation~\ref{eq:gf} $\theta(t)\notin E$ except at isolated times.
\item If $K_{NN}$ is invertible at one time, it is invertible at all but isolated times, and Equation~\ref{eq:track-gen} holds there.
\end{enumerate}
\end{theorem}
\begin{proof}
$f_\theta(x)$ is jointly analytic, so $J_N$, $H_\ell$, $dH_\ell$ and, by integration over the compact set $\mathcal K$, $G_{\mathrm{pop}}$ are analytic in $\theta$. The rank of an analytic matrix is maximal where some minor of maximal order is nonzero, that is, off a proper analytic set. By Equation~\ref{eq:filtration}, $\dim\Sg_{\le\ell}$ is a difference of kernel dimensions of the analytic matrices $dH_\ell$ and $(dH_\ell,G_{\mathrm{pop}})$ restricted to $\{v_{>\ell}=0\}$. Let $E$ be the union of these finitely many proper analytic sets; each is closed and null. This gives (a). The vector field in Equation~\ref{eq:gf} is analytic, so $t\mapsto\theta(t)$ is analytic. Composing with the sum of squares of the relevant minors gives an analytic function of $t$ that is nonzero at one time; its zeros are isolated. This gives (b) and (c).
\end{proof}
For a generic initialization, the geometric description of Section~\ref{sec:bundle} thus needs no extra assumption on ranks. Theorem~\ref{thm:null} for the deeper layers holds at all times except isolated ones, and so does Equation~\ref{eq:track-gen} if $K_{NN}$ is invertible at initialization.

\subsection{How Many Samples Determine the Function}
We now count how many samples are needed until no free direction is left. This is easy for a parameter that is chosen before the data are drawn. A trained parameter depends on the data, however, so we also need a statement that covers all parameters at once.

\begin{theorem}[Sufficient number of samples]\label{thm:sampling}
Let Assumption~\ref{ass:analytic} hold. Let $r^*\le P$ be the maximum of $\rank G_{\mathrm{pop}}(\theta)$ over $\theta$. Almost surely over the training inputs:
\begin{enumerate}[label=(\alph*),leftmargin=2em,itemsep=2pt,topsep=2pt]
\item \textbf{Fixed parameter.} For a given $\theta$, $\Sg(\theta)=\{0\}$ if $N\ge r_{\mathrm{pop}}(\theta)$. For scalar output, exactly
\begin{equation}\label{eq:exactdim}
\dim\Sg(\theta)=\max\{r_{\mathrm{pop}}(\theta)-N,\,0\}.
\end{equation}
Likewise $\Sg_{\le\ell}(\theta)=\{0\}$ if $N\ge\rank M_\ell(\theta)$, where $M_\ell=\int dh_\ell(x)^\top dh_\ell(x)\,d\mu$ is restricted to $\{v_{>\ell}=0\}$.
\item \textbf{Fixed target, all parameters.} Let $\fs$ be analytic on $O$. If $N\ge r^*+1$, then every $\theta$ with $F(\theta)=y$ satisfies $f_\theta=\fs$.
\item \textbf{All parameters at once.} If $N\ge2P$, then $\Sg(\theta)=\{0\}$ for every $\theta\in\R^P$, trained or not.
\end{enumerate}
\end{theorem}
\begin{proof}
(a) Let $V_i=\{v\in\Npop^\perp:J_{x_1}v=\dots=J_{x_i}v=0\}$. If $V_i\neq\{0\}$ pick $0\ne v\in V_i$. The function $x\mapsto J_xv$ is analytic on $O$ and not identically zero, so almost surely $J_{x_{i+1}}v\neq0$ and $\dim V_{i+1}\le\dim V_i-1$, with equality for scalar output. Finally $\Sg=V_N$. The statement for layers is the same argument for $x\mapsto dh_\ell(x)v$ on $\Ker M_\ell^{\perp}$, which gives $A_\ell=B_\ell$.

(b) Decompose $\R^P$ into countably many connected analytic submanifolds on which $\Phi$ has constant rank, by descending induction on dimension over the sets where the rank drops. That rank is at most $r^*$. By the constant-rank theorem each piece is covered by countably many sets on which every function is already attained on an embedded submanifold $T$ with $\dim T\le r^*$. For one such $T$ let
\[
E_T=\{(\theta,x_1,\dots,x_N)\in T\times O^N:\ f_\theta\not\equiv\fs,\ f_\theta(x_i)=\fs(x_i)\ \forall i\}.
\]
For fixed $\theta$ the set $\{x:f_\theta(x)=\fs(x)\}$ is a proper analytic subset of $O$, of dimension at most $d_0-1$. The condition $f_\theta\not\equiv\fs$ is open in $\theta$, so $E_T$ is an analytic subset of an open set, and therefore a countable union of submanifolds. Each fiber over $\theta$ has dimension at most $N(d_0-1)$, so their dimension is at most $r^*+N(d_0-1)<Nd_0$, and its projection to $O^N$ has measure zero.

(c) Apply the same count to $\{(\theta,v,x_1,\dots,x_N):\ \norm v=1,\ Jv\not\equiv0,\ J_{x_i}v=0\ \forall i\}$, whose dimension is at most $2P-1+N(d_0-1)$. This is less than $Nd_0$ if $N\ge2P$.
\end{proof}
In part (a), each sample removes at least one free direction, and exactly one if the output is scalar. Part (b) is the relevant statement for trained networks, because it covers every parameter that fits the data, no matter how it was found. The proof counts dimensions: each sample imposes one condition, and the functions of the network form a family of dimension at most $r^*$.

Counts of this kind are known. \citet{sontag2002experiments} showed that $2r+1$ generic experiments distinguish all pairs of parameters. The finite witness theorem of \citet{amir2023neural}, applied to $\norm{J_xv}^2$ for all $\theta$ and all unit vectors $v$, a family of dimension $2P-1$, gives part (c). Applied to $\norm{f_\theta(x)-\fs(x)}^2$, it gives part (b) for $N\ge P+1$. Our proof counts functions instead of parameters, which replaces $P$ by $r^*$.

Above this sample size, a small training error implies a small test error.

\begin{corollary}[Training error controls test error]\label{cor:nodelay}
Let $\fs$ be analytic, $N\ge r^*+1$. Almost surely, for every $B>0$ there are $C,s>0$ with
\begin{equation}\label{eq:nodelay}
\norm{f_\theta-\fs}_{L^2_\mu}\le C\,\norm{F(\theta)-y}^{s}\qquad\text{whenever }\norm\theta\le B .
\end{equation}
\end{corollary}
\begin{proof}
Both $\norm{f_\theta-\fs}^2_{L^2_\mu}$ and $\norm{F(\theta)-y}^2$ are analytic in $\theta$, and by Theorem~\ref{thm:sampling}(b) the zeros of the second are zeros of the first. Apply {\L}ojasiewicz's inequality on the closed ball.
\end{proof}
The norm does not grow during the second phase, so $B$ can be fixed when this phase begins. For analytic activations, a network can therefore fit the data without matching the target only if $N\le r^*$. In practice, the transition is not this sharp.

\begin{remark}[Rank is not conditioning]\label{rem:conditioning}
Theorem~\ref{thm:sampling} counts ranks. For smooth activations, however, the nonzero eigenvalues of $G_N$ can be many orders of magnitude apart, and weight decay treats directions with eigenvalue below $\lambda$ as free. The number of directions that the data effectively fix is $\tr\bigl(G_N(G_N+\lambda I)^{-1}\bigr)$, which can be far below $\rank G_N$. The delay can therefore persist for $N>r^*$, with a large constant $C$ in Equation~\ref{eq:nodelay}.
\end{remark}

For example, take a tanh network with widths $[4,5,5,1]$ at a random parameter. The rank of $G_{\mathrm{pop}}$ is $50$, the number of parameters, but its eigenvalues range from $1.3$ to $6\cdot10^{-9}$. At $\lambda=10^{-3}$, the effective number of directions $\tr(G_{\mathrm{pop}}(G_{\mathrm{pop}}+\lambda I)^{-1})$ is only $21$.

\subsection{Convergence}
Several results above describe the end point of training. For analytic activations, training always reaches one.

\begin{theorem}[Convergence]\label{thm:lojasiewicz}
Let $\sigma$ be real analytic and $\lambda>0$. From every initial condition, the solution of Equation~\ref{eq:gf} exists for all times, has finite length, and converges to a stationary point $\theta_\infty$. The rate is exponential, or at least polynomial $O(t^{-a})$ for some $a>0$. Consequently, as $t\to\infty$:
\begin{enumerate}[label=(\alph*),leftmargin=2em,itemsep=1pt,topsep=2pt]
\item $Z_\ell\to0$ for every layer;
\item if $\sigma(z)=cz^k$, then $f_{\theta(t)}-f^\lambda_{\theta(t)}\to0$;
\item if $K_{NN}(\theta_\infty)$ is invertible, then $g_\theta-\mathsf I_\theta g_N\to0$.
\end{enumerate}
\end{theorem}
\begin{proof}
$\mathcal U=L_N+\frac\lambda2\norm\cdot^2$ is analytic, coercive and nonincreasing along the flow, so the trajectory is bounded. {\L}ojasiewicz's gradient inequality gives finite length, convergence and the rates \citep{lojasiewicz1984trajectoires}. At $\theta_\infty$, Theorem~\ref{thm:null}, Corollary~\ref{cor:selfkernel} and Equation~\ref{eq:track-gen} give the three limits. For (a), at $\theta_\infty$ we have $W_\ell=H_{\ell-1}^\top A$ for some matrix $A$. Since $P_\ell H_{\ell-1}^\top=0$ at every time, $\norm{Z_\ell(t)}=\norm{P_\ell(W_\ell-H_{\ell-1}^\top A)}\le\norm{W_\ell(t)-H_{\ell-1}(t)^\top A}\to0$.
\end{proof}
The same argument applies to the slow flow in Equation~\ref{eq:slow} on the analytic set $\{F=y\}$: a trajectory that has a limit point at which $J_N$ is surjective converges to this point.

\subsection{Near the Origin and Collapse}
A tanh network is not homogeneous. For small weights, however, it is homogeneous to leading order, and whether the weights collapse to zero is decided in this regime. We first describe the neighborhood of zero and then bound the weight decay for activations that grow at most linearly.

\begin{theorem}[Neighborhood of zero]\label{thm:origin}
Let $\sigma$ be analytic with $\sigma(0)=0$ and leading term $c\,z^k$, and let biases appear only in the first layer. Put $Q_0=1+k+\dots+k^{L-1}$. As $s\to0$, $f_{s\theta}=s^{Q_0}f^{\mathrm{lead}}_\theta+O(s^{Q_0+1})$, where $f^{\mathrm{lead}}$ is the network with activation $c\,z^k$.
\begin{enumerate}[label=(\alph*),leftmargin=2em,itemsep=2pt,topsep=2pt]
\item If $Q_0>2$, then $\theta=0$ is a strict local minimizer for every $\lambda>0$.
\item If $Q_0=2$, that is $L=2$ and $k=1$, then $\theta=0$ is a strict local minimizer if $\lambda>\lambda_0$ and not a local minimizer if $\lambda<\lambda_0$, where $\lambda_0=\abs c\,\bigl\lVert\frac1N\sum_ix_i^\top y_i\bigr\rVert_{\mathrm{op}}$.
\end{enumerate}
\end{theorem}
\begin{proof}
By induction $h_\ell$ has leading degree $D_\ell$ with $D_1=k$, $D_{\ell+1}=k(D_\ell+1)$, and $D_{L-1}+1=Q_0$. Then $L_N(\theta)=\frac1{2N}\norm y^2-\frac1N\ip yF+O(\norm\theta^{2Q_0})$ with $F=O(\norm\theta^{Q_0})$, which gives (a). For (b) the quadratic part of the objective is $\frac\lambda2(\norm{W_1}^2+\norm{W_2}^2)-c\,\ip{\frac1N\sum_ix_i^\top y_i}{W_1W_2}$. It is positive definite if $\lambda>\lambda_0$ and indefinite if $\lambda<\lambda_0$.
\end{proof}
For tanh networks with at least three layers, the zero network is therefore a strict local minimum for every $\lambda>0$, as in the homogeneous case. With two layers, it becomes unstable below $\lambda_0$. For $Q_0>2$, nonzero stationary points also stay away from zero, because they satisfy $\lambda\norm\theta^2=-\frac1N\ip{F-y}{J_N\theta}=O(\norm\theta^{Q_0})$.

\begin{theorem}[Collapse under linear growth]\label{thm:growth}
Let $\abs{\sigma(z)}\le a\abs z$ and $\abs{\sigma'(z)}\le a$, let biases appear only in the first layer, and let $X_N^2=\frac1N\sum_i\norm{x_i}^2$, $M_1=a^{L-1}L^{1-L/2}X_N$. Every stationary point $\theta\neq0$ whose objective value is at most $\mathcal U_0$ satisfies
\begin{equation}\label{eq:growth}
\lambda\le\bar\lambda:=M_1^{2/L}\,(2\,\mathcal U_0)^{(L-1)/L}.
\end{equation}
If $\sigma$ is analytic and $\lambda>\bar\lambda$, every trajectory of Equation~\ref{eq:gf} that starts with objective value at most $\mathcal U_0$ converges to $\theta=0$.
\end{theorem}
\begin{proof}
In $J_x\theta=\sum_\ell J_x\theta^{(\ell)}$ each summand is at most $a^{L-1}\norm x\prod_i\norm{W_i}$, and hence at most $a^{L-1}\norm x(\norm\theta^2/L)^{L/2}$, so $\norm{J_N\theta}_N\le M_1\norm\theta^L$. At stationary points $\lambda\norm\theta^2=-\frac1N\ip{F-y}{J_N\theta}\le\sqrt{2\,\mathcal U_0}\,M_1\norm\theta^L$. Also $\norm\theta^2\le2\,\mathcal U_0/\lambda$. If $\theta\ne0$, combining the two gives Equation~\ref{eq:growth}. The objective decreases along the flow, and Theorem~\ref{thm:lojasiewicz} gives convergence to a stationary point, which must be $0$.
\end{proof}
The theorem covers tanh and sin with $a=1$, and GELU with $a\approx1.13$. For homogeneous activations with $Q>2$, Theorem~\ref{thm:collapse} gives a bound that does not depend on $\mathcal U_0$.

\section{ReLU and Other One-Homogeneous Activations}\label{sec:relu}
ReLU is not differentiable at zero and not analytic, but it is homogeneous of degree one, so $Q=L$. This section shows that the equations of the previous sections remain valid when neurons switch on and off during training. The sampling theorem of Section~\ref{sec:analytic}, by contrast, does not hold for ReLU.

Let $\sigma(z)=\max(z,0)-s\max(-z,0)$ with $0\le s<1$: ReLU for $s=0$, leaky ReLU otherwise. Biases appear only in the first layer. Then $k=1$, $q_\ell=1$ and $Q=L$.

\subsection{Cells}
For fixed training inputs, call a \emph{cell} a connected component of the set of $\theta$ at which no training preactivation vanishes. On a cell $F$ is a polynomial, affine in each $W_\ell$ separately. So the results of Sections~\ref{sec:laws}--\ref{sec:collapse} on the training outputs hold inside a cell, with $Q=L$, for as long as the trajectory stays there. The population objects of Section~\ref{sec:bundle} use $J_x$ for almost every $x$, and Proposition~\ref{prop:bundle} needs in addition that $\Phi$ be $C^1$ into $L^2_\mu$ near $\theta$. Theorem~\ref{thm:structure}(c) applies as well.

For every neuron with incoming weights $u$ and outgoing weights $w$, the rescaling symmetry makes $(u,-w)$ a population-null direction, so that $r_{\mathrm{pop}}<P$ whenever a neuron is alive.

\subsection{Flow Through Kinks}
During training, preactivations of the training inputs cross zero, where the gradient is not defined. We therefore interpret the flow in Equation~\ref{eq:gf} as the differential inclusion
\begin{equation}\label{eq:incl}
\dot\theta(t)\in-\partial L_N(\theta(t))-\lambda\theta(t)\qquad\text{for almost every }t,
\end{equation}
with $\partial$ the Clarke subdifferential \citep{clarke1983optimization}. Trajectories can \emph{slide}, that is, stay for some time on a surface where a training preactivation is zero. Let $\partial f_\theta(x)$ denote the Clarke Jacobian of $\theta\mapsto f_\theta(x)$. The next theorem covers these trajectories as well.

\begin{theorem}[Equations for the nonsmooth flow]\label{thm:relu}
Every solution of Equation~\ref{eq:incl} with $\lambda>0$ exists for all times, has finite length and converges to a point $\theta_\infty$ with $0\in\partial L_N(\theta_\infty)+\lambda\theta_\infty$. Moreover:
\begin{enumerate}[label=(\alph*),leftmargin=2em,itemsep=2pt,topsep=2pt]
\item \textbf{Balance and norm.} For every hidden neuron $\partial_\tau(\norm u^2-\norm w^2)=-2(\norm u^2-\norm w^2)$, and $\frac12\partial_\tau\norm\theta^2=-\norm\theta^2-\frac L{\lambda N}\ip{F-y}F$.
\item \textbf{Null space.} $Z_1(\tau)=e^{-\tau}Z_1(0)$, and $Z_\ell(\theta_\infty)=0$ for all $\ell$.
\item \textbf{Tracking.} There are $V_i(t)\in\partial f_{\theta(t)}(x_i)$ such that, for every $x$, almost every $t$, and every $V_x\in\partial f_{\theta(t)}(x)$, Equation~\ref{eq:track-hom} holds at $x$ with $Q=L$ and with the \emph{selection kernel}
\begin{equation}\label{eq:selection}
K_{NN}=(V_iV_j^\top)_{ij},\qquad \Kx=(V_xV_j^\top)_j .
\end{equation}
At $\theta_\infty$ there is a selection with $f_{\theta_\infty}=f^\lambda_{\theta_\infty}$.
\item \textbf{Collapse.} Theorem~\ref{thm:collapse} (for $L\ge3$) and Theorem~\ref{thm:growth} (with $a=1$) hold for Clarke stationary points and for this flow.
\end{enumerate}
\end{theorem}
\begin{proof}
See Appendix~\ref{app:relu}.
\end{proof}
When a trajectory slides along the kink of a neuron, the neuron is active for a fraction of the time at the corresponding training input. The element $V_i$ contains this fraction, and the kernel in Equation~\ref{eq:selection} is built from it. The kernel of a neighboring cell, in which the neuron is always on or always off, gives a wrong prediction (Table~\ref{tab:slide}).

\subsection{Collapse at Depth Two}
For two layers $Q=2$, and Theorem~\ref{thm:collapse} does not apply. The threshold can, however, be computed exactly.

\begin{theorem}[Two-layer collapse]\label{thm:relu2}
Let $L=2$ and
\begin{equation}\label{eq:lc}
\lambda_c=\max_{\norm u=1}\Bigl\lVert\frac1N\sum_{i=1}^N\sigma(x_iu)\,y_i\Bigr\rVert .
\end{equation}
If $\lambda<\lambda_c$, then $\theta=0$ is not a local minimizer. If $\lambda\ge\lambda_c$, then $\theta=0$ is a global minimizer. If $\lambda>\lambda_c$, it is the only stationary point, and every trajectory of Equation~\ref{eq:incl} converges to it. If $\lambda\le\lambda_c$, every stationary point satisfies $\norm F_N\le Y(\lambda_c/\lambda-1)$ with $Y=\norm y_N$.
\end{theorem}
\begin{proof}
For neurons $(u_r,w_r)$ put $s_r=\norm{u_r}\norm{w_r}$. By homogeneity $\frac1N\ip yF\le\lambda_c\sum_rs_r\le\frac{\lambda_c}2\norm\theta^2$, with equality in the first step for a single neuron along a maximizer. Hence
\[
L_N(\theta)+\tfrac\lambda2\norm\theta^2\ \ge\ L_N(0)+\tfrac1{2N}\norm F^2+\tfrac{\lambda-\lambda_c}2\norm\theta^2 .
\]
This gives global minimality for $\lambda\ge\lambda_c$. For $\lambda<\lambda_c$ a small balanced neuron along a maximizer lowers the objective, as $\norm F^2$ is of fourth order. At a stationary point, pairing with $\theta$ gives $\lambda\norm\theta^2=\frac2N\ip{y-F}F\le\lambda_c\norm\theta^2-\frac2N\norm F^2$, so $\theta=0$ if $\lambda>\lambda_c$. If $\lambda\le\lambda_c$, the same inequality reads $2\norm F_N^2\le(\lambda_c-\lambda)\norm\theta^2$, and $\lambda\norm\theta^2=\frac2N\ip{y-F}F\le2Y\norm F_N$ gives the last bound. Convergence is Theorem~\ref{thm:relu}.
\end{proof}
The condition $\lambda<\lambda_c$ means that a single small neuron reduces the training loss by more than the weight decay that it adds. It is the condition $\rho>1$ of Theorem~\ref{thm:birth} at the zero network. Related conditions appear in convex formulations of two-layer ReLU networks \citep{bach2017breaking,pilanci2020convex}. By the last bound, the solution shrinks to zero continuously as $\lambda$ approaches $\lambda_c$, in contrast to networks with three or more layers.

\subsection{No Sample Size Determines a ReLU Network}
Theorem~\ref{thm:sampling}(b) has no analogue for ReLU.

\begin{theorem}[ReLU networks that agree on the data]\label{thm:persist}
Let the input contain a constant coordinate, let all hidden widths be at least $3$, and let $O$ be open. For every finite set of training inputs there is a $\theta$ with $F(\theta)=0$ and $f_\theta\not\equiv0$ on $O$. More generally, if $f_{\theta'}$ interpolates $y$ and $\theta'$ has three dead neurons in each hidden layer, there is a one-parameter family of interpolating parameters whose functions are pairwise distinct on $O$.
\end{theorem}
\begin{proof}
Choose a direction $a$ along which $O$ has nonempty projection interval, and $b_1<b_3$ in that interval such that no training input has $a\cdot x\in[b_1,b_3]$. With $b_2=\frac12(b_1+b_3)$,
\[
\phi(x)=\sigma(a\cdot x-b_1)-2\sigma(a\cdot x-b_2)+\sigma(a\cdot x-b_3)
\]
is a nonnegative hat supported on the slab $b_1\le a\cdot x\le b_3$: the affine parts cancel because $1-2+1=0$ and $b_1-2b_2+b_3=0$. Three first-layer neurons realize the three terms, one neuron per later hidden layer transmits $\phi\ge0$ unchanged, and the output weight is a free scalar $c$. The resulting network adds $c\,\phi$ and vanishes on the data. Dead neurons do not interact with the rest of $\theta'$, so the same construction works there.
\end{proof}
The proof adds a small bump between the training inputs, where no sample detects it. A nonzero analytic function cannot vanish on an open set, so a tanh network cannot contain such a bump. For ReLU networks, the data alone therefore never exclude all functions other than the target. The selection among them has to come from the training method, for example from weight decay.

\subsection{Comparison}
Table~\ref{tab:compare} compares the two classes. The monomials $z^k$ are both analytic and homogeneous, so the sampling results and the equations for homogeneous networks hold for them. For tanh, the sampling results hold, but the equations for homogeneous networks do not. For ReLU, it is the reverse.

\begin{table}[t]
\centering\footnotesize\setlength{\tabcolsep}{2.5pt}
\begin{tabular}{@{}lccc@{}}
\toprule
 & analytic, $\sigma'(0)\neq0=\sigma(0)$ & monomial $z^k$, $k\ge2$ & ReLU\\
\midrule
degree $Q$ & none; $L$ near $0$ & $1+k+\dots+k^{L-1}$ & $L$\\
equation for the function & Thm.~\ref{thm:track-gen} & Thm.~\ref{thm:track-hom} & Thm.~\ref{thm:relu}\\
exact neuron balance & no & $\norm u^2-k\norm w^2$ & $\norm u^2-\norm w^2$\\
convergence of the flow & Thm.~\ref{thm:lojasiewicz} & Thm.~\ref{thm:lojasiewicz} & Thm.~\ref{thm:relu}\\
constant rank & generic & generic & inside cells\\
samples that fix all interpolators & $r^*+1$ & $r^*+1$ & none\\
growth of dead neurons & if $\rho>1$ & never & if $\rho>1$\\
collapse at depth 2 & local, at $\lambda_0$ & jump ($Q\ge3$) & sharp, at $\lambda_c$\\
collapse at depth $\ge3$ & jump & jump & jump\\
\bottomrule
\end{tabular}
\caption{Results for analytic activations, monomials, and ReLU. The entry ``jump'' means that nonzero solutions disappear at a finite size.}
\label{tab:compare}
\end{table}

\section{Numerical Checks}\label{sec:numerics}
We check the exact equations numerically, test the approximations that one would use in practice, and compare the predicted rates and thresholds with measurements. Unless stated otherwise, the target is a small teacher network, the inputs are Gaussian, and the networks are small enough that the full kernel and the full Hessian can be computed. Appendix~\ref{app:numerics} gives the details.

\paragraph{Exact equations.} The equations for the network function hold numerically to at least ten digits (Table~\ref{tab:checks}). This includes a tanh network with $18{,}912$ parameters and widths $[4,96,96,96,1]$. At the end of training, the squared norms of the three layers of a quadratic network are in the proportion $4:2:1$, as Corollary~\ref{cor:balance} predicts.

\begin{table}[t]
\centering\small
\begin{tabular}{@{}lll@{}}
\toprule
Result & Quantity & Value\\
\midrule
Thm.~\ref{thm:track-gen} & relative residual, tanh, depths 3 and 4, $\lambda=10^{-2}$ & $\le4\cdot10^{-13}$\\
Thm.~\ref{thm:track-hom} & relative residual, $z^2$, $\max(z,0)^2$, ReLU, depth 3 & $\le4\cdot10^{-11}$\\
Cor.~\ref{cor:balance} & $\norm{W_1}^2:\norm{W_2}^2:\norm{W_3}^2$, $z^2$, depth 3 & $1.546:0.773:0.386$\\
Thm.~\ref{thm:null} & $\norm{Z_1(\tau)}e^{\tau}/\norm{Z_1(0)}-1$, tanh, depth 4 & $\sim10^{-15}$\\
Prop.~\ref{prop:discrete} & half-life ratio for $Z_1$, $\beta=0.8,0.9,0.95$ & $0.200,\,0.100,\,0.050$\\
Thm.~\ref{thm:structure}(a),(b) & relative error & $\le10^{-10}$\\
Thm.~\ref{thm:spectrum} & $\kappa_{\min}$ at $\lambda=10^{-3}$: Hessian vs.\ trajectory & $0.2729$ vs.\ $0.2733$\\
\bottomrule
\end{tabular}
\caption{Exact equations and local rates. The first four rows involve no approximation, so their errors come from finite precision and from the integration of the flow.}
\label{tab:checks}
\end{table}

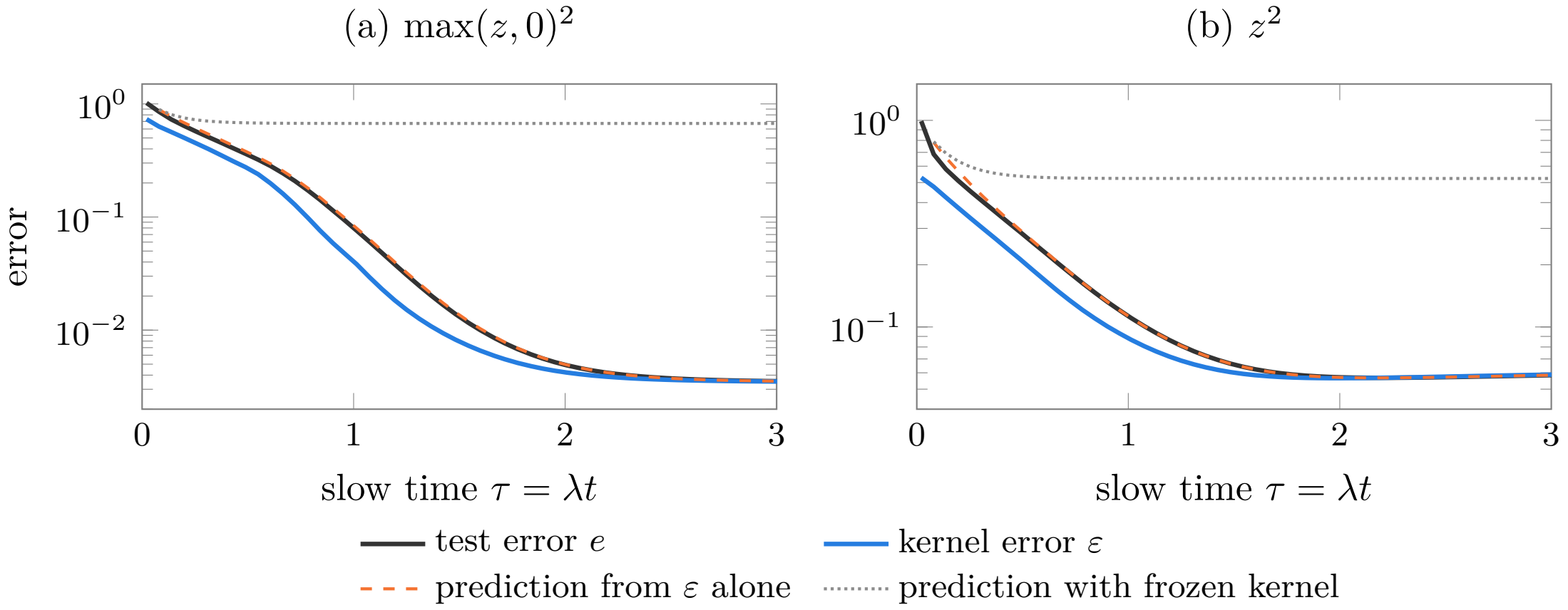
\begin{figure}[t]
\centering
\begin{tikzpicture}
\begin{axis}[name=L,width=0.49\linewidth,height=4.6cm,ymode=log,xmin=0,xmax=3,xlabel={slow time $\tau=\lambda t$},tick label style={font=\footnotesize},label style={font=\small},axis line style={black!50},tick style={black!50},ymin=2e-3,ymax=1.5,ylabel={error},title={\small (a) $\max(z,0)^2$},legend columns=2,legend cell align=left,legend style={font=\footnotesize,draw=none,fill=none,at={(1.12,-0.32)},anchor=north,/tikz/every even column/.append style={column sep=6pt}}]
\addplot[very thick,black!80] coordinates {(0.021,1.02) (0.080,0.8524) (0.138,0.7293) (0.197,0.6417) (0.256,0.5692) (0.314,0.5086) (0.374,0.4534) (0.432,0.4047) (0.489,0.3623) (0.549,0.3211) (0.607,0.2827) (0.666,0.2435) (0.723,0.2078) (0.784,0.1718) (0.841,0.142) (0.902,0.1142) (0.957,0.09375) (1.014,0.07593) (1.075,0.06038) (1.133,0.04834) (1.194,0.0382) (1.251,0.03073) (1.311,0.02462) (1.366,0.02026) (1.423,0.01671) (1.482,0.01385) (1.544,0.01157) (1.599,0.009996) (1.666,0.008513) (1.715,0.007648) (1.776,0.006787) (1.840,0.006089) (1.894,0.005612) (1.950,0.005215) (2.008,0.004886) (2.068,0.004616) (2.129,0.004394) (2.192,0.004213) (2.244,0.004094) (2.310,0.00397) (2.365,0.003888) (2.421,0.00382) (2.478,0.003762) (2.537,0.003714) (2.597,0.003674) (2.658,0.003639) (2.721,0.003612) (2.769,0.003593) (2.834,0.003573) (2.884,0.003559) (2.952,0.003544) (3.005,0.003535)};
\addlegendentry{test error $e$}
\addplot[very thick,figblue] coordinates {(0.021,0.7327) (0.080,0.6305) (0.138,0.5643) (0.197,0.5033) (0.256,0.4479) (0.314,0.399) (0.374,0.3514) (0.432,0.3102) (0.489,0.2759) (0.549,0.2388) (0.607,0.1986) (0.666,0.1606) (0.723,0.1281) (0.784,0.09829) (0.841,0.07595) (0.902,0.05879) (0.957,0.0476) (1.014,0.03831) (1.075,0.02938) (1.133,0.02315) (1.194,0.01837) (1.251,0.01512) (1.311,0.01259) (1.366,0.01082) (1.423,0.009391) (1.482,0.008224) (1.544,0.007269) (1.599,0.006584) (1.666,0.005921) (1.715,0.005526) (1.776,0.005125) (1.840,0.004795) (1.894,0.004567) (1.950,0.004375) (2.008,0.004215) (2.068,0.004081) (2.129,0.00397) (2.192,0.003879) (2.244,0.003818) (2.310,0.003753) (2.365,0.00371) (2.421,0.003674) (2.478,0.003643) (2.537,0.003616) (2.597,0.003594) (2.658,0.003575) (2.721,0.003559) (2.769,0.003548) (2.834,0.003536) (2.884,0.003528) (2.952,0.00352) (3.005,0.003514)};
\addlegendentry{kernel error $\varepsilon$}
\addplot[thick,figorange,dashed] coordinates {(0.080,0.8886) (0.138,0.7749) (0.197,0.684) (0.256,0.6059) (0.314,0.54) (0.374,0.4798) (0.432,0.427) (0.489,0.3812) (0.549,0.3366) (0.607,0.2959) (0.666,0.2549) (0.723,0.2176) (0.784,0.1801) (0.841,0.1489) (0.902,0.1198) (0.957,0.0984) (1.014,0.07974) (1.075,0.06346) (1.133,0.05078) (1.194,0.04006) (1.251,0.03217) (1.311,0.02572) (1.366,0.02112) (1.423,0.01738) (1.482,0.01437) (1.544,0.01197) (1.599,0.0103) (1.666,0.008735) (1.715,0.007823) (1.776,0.006917) (1.840,0.006184) (1.894,0.005684) (1.950,0.00527) (2.008,0.004927) (2.068,0.004647) (2.129,0.004417) (2.192,0.004231) (2.244,0.004108) (2.310,0.003981) (2.365,0.003898) (2.421,0.003828) (2.478,0.003769) (2.537,0.00372) (2.597,0.003679) (2.658,0.003645) (2.721,0.003616) (2.769,0.003598) (2.834,0.003577) (2.884,0.003563) (2.952,0.003548) (3.005,0.003538)};
\addlegendentry{prediction from $\varepsilon$ alone}
\addplot[thick,black!45,densely dotted] coordinates {(0.080,0.8931) (0.138,0.8043) (0.197,0.753) (0.256,0.722) (0.314,0.7037) (0.374,0.692) (0.432,0.6849) (0.489,0.6805) (0.549,0.6775) (0.607,0.6756) (0.666,0.6743) (0.723,0.6735) (0.784,0.6729) (0.841,0.6726) (0.902,0.6724) (0.957,0.6722) (1.014,0.6721) (1.075,0.672) (1.133,0.672) (1.194,0.672) (1.251,0.6719) (1.311,0.6719) (1.366,0.6719) (1.423,0.6719) (1.482,0.6719) (1.544,0.6719) (1.599,0.6719) (1.666,0.6719) (1.715,0.6719) (1.776,0.6719) (1.840,0.6719) (1.894,0.6719) (1.950,0.6719) (2.008,0.6719) (2.068,0.6719) (2.129,0.6719) (2.192,0.6719) (2.244,0.6719) (2.310,0.6719) (2.365,0.6719) (2.421,0.6719) (2.478,0.6719) (2.537,0.6719) (2.597,0.6719) (2.658,0.6719) (2.721,0.6719) (2.769,0.6719) (2.834,0.6719) (2.884,0.6719) (2.952,0.6719) (3.005,0.6719)};
\addlegendentry{prediction with frozen kernel}
\end{axis}
\begin{axis}[at={($(L.east)+(1.3cm,0)$)},anchor=west,width=0.49\linewidth,height=4.6cm,ymode=log,xmin=0,xmax=3,xlabel={slow time $\tau=\lambda t$},tick label style={font=\footnotesize},label style={font=\small},axis line style={black!50},tick style={black!50},ymin=4e-2,ymax=1.5,title={\small (b) $z^2$}]
\addplot[very thick,black!80] coordinates {(0.021,0.9916) (0.080,0.686) (0.138,0.5799) (0.197,0.5093) (0.256,0.4515) (0.314,0.4031) (0.374,0.3591) (0.432,0.3209) (0.489,0.2879) (0.549,0.256) (0.607,0.2289) (0.666,0.2039) (0.723,0.1828) (0.784,0.1629) (0.841,0.1469) (0.902,0.1321) (0.957,0.1208) (1.014,0.1104) (1.075,0.101) (1.133,0.09333) (1.194,0.08647) (1.251,0.08104) (1.311,0.07623) (1.366,0.07252) (1.423,0.06928) (1.482,0.06648) (1.544,0.06411) (1.599,0.0624) (1.666,0.06076) (1.715,0.05979) (1.776,0.05885) (1.840,0.05811) (1.894,0.05764) (1.950,0.05729) (2.008,0.05703) (2.068,0.05686) (2.129,0.05677) (2.192,0.05674) (2.244,0.05676) (2.310,0.05682) (2.365,0.0569) (2.421,0.057) (2.478,0.05712) (2.537,0.05725) (2.597,0.05739) (2.658,0.05755) (2.721,0.05771) (2.769,0.05783) (2.834,0.058) (2.884,0.05813) (2.952,0.0583) (3.005,0.05843)};
\addplot[very thick,figblue] coordinates {(0.021,0.5283) (0.080,0.4771) (0.138,0.4237) (0.197,0.3765) (0.256,0.3349) (0.314,0.2992) (0.374,0.2665) (0.432,0.2377) (0.489,0.2126) (0.549,0.1883) (0.607,0.1678) (0.666,0.1495) (0.723,0.1345) (0.784,0.1208) (0.841,0.1102) (0.902,0.1005) (0.957,0.09325) (1.014,0.08667) (1.075,0.08077) (1.133,0.07606) (1.194,0.0719) (1.251,0.06867) (1.311,0.06587) (1.366,0.06377) (1.423,0.06198) (1.482,0.06049) (1.544,0.05928) (1.599,0.05845) (1.666,0.05771) (1.715,0.0573) (1.776,0.05694) (1.840,0.0567) (1.894,0.05658) (1.950,0.05652) (2.008,0.05652) (2.068,0.05655) (2.129,0.05663) (2.192,0.05674) (2.244,0.05684) (2.310,0.057) (2.365,0.05713) (2.421,0.05728) (2.478,0.05743) (2.537,0.05759) (2.597,0.05776) (2.658,0.05793) (2.721,0.0581) (2.769,0.05822) (2.834,0.05839) (2.884,0.05852) (2.952,0.05868) (3.005,0.0588)};
\addplot[thick,figorange,dashed] coordinates {(0.080,0.7812) (0.138,0.66) (0.197,0.5659) (0.256,0.4891) (0.314,0.4275) (0.374,0.3746) (0.432,0.3308) (0.489,0.2945) (0.549,0.2604) (0.607,0.232) (0.666,0.206) (0.723,0.1842) (0.784,0.1637) (0.841,0.1473) (0.902,0.1323) (0.957,0.1209) (1.014,0.1104) (1.075,0.1009) (1.133,0.09329) (1.194,0.08643) (1.251,0.08101) (1.311,0.07621) (1.366,0.07251) (1.423,0.06926) (1.482,0.06646) (1.544,0.06408) (1.599,0.06236) (1.666,0.06071) (1.715,0.05974) (1.776,0.05879) (1.840,0.05806) (1.894,0.05759) (1.950,0.05724) (2.008,0.05698) (2.068,0.05682) (2.129,0.05673) (2.192,0.05671) (2.244,0.05673) (2.310,0.0568) (2.365,0.05688) (2.421,0.05698) (2.478,0.05711) (2.537,0.05724) (2.597,0.05739) (2.658,0.05755) (2.721,0.05771) (2.769,0.05784) (2.834,0.05802) (2.884,0.05815) (2.952,0.05832) (3.005,0.05845)};
\addplot[thick,black!45,densely dotted] coordinates {(0.080,0.7893) (0.138,0.6932) (0.197,0.6331) (0.256,0.5942) (0.314,0.5697) (0.374,0.5534) (0.432,0.5431) (0.489,0.5366) (0.549,0.5319) (0.607,0.5291) (0.666,0.5271) (0.723,0.5259) (0.784,0.525) (0.841,0.5244) (0.902,0.524) (0.957,0.5238) (1.014,0.5236) (1.075,0.5235) (1.133,0.5235) (1.194,0.5234) (1.251,0.5234) (1.311,0.5233) (1.366,0.5233) (1.423,0.5233) (1.482,0.5233) (1.544,0.5233) (1.599,0.5233) (1.666,0.5233) (1.715,0.5233) (1.776,0.5233) (1.840,0.5233) (1.894,0.5233) (1.950,0.5233) (2.008,0.5233) (2.068,0.5233) (2.129,0.5233) (2.192,0.5233) (2.244,0.5233) (2.310,0.5233) (2.365,0.5233) (2.421,0.5233) (2.478,0.5233) (2.537,0.5233) (2.597,0.5233) (2.658,0.5233) (2.721,0.5233) (2.769,0.5233) (2.834,0.5233) (2.884,0.5233) (2.952,0.5233) (3.005,0.5233)};
\end{axis}
\end{tikzpicture}
\caption{Networks with three layers, $\lambda=10^{-3}$, $Q=7$. The training data are fitted before $\tau=0.05$. Afterwards, the kernel error falls and the test error follows it. The dashed line is the prediction from the kernel error alone, starting at $\tau_0$. For the dotted line, the kernel is also kept fixed at $\tau_0$. Errors are root mean squares relative to labels of size one.}
\label{fig:tracking}
\end{figure}

\paragraph{Prediction from the kernel error alone.} Equation~\ref{eq:track-int} contains the motion of the training outputs. In practice one may want to drop this term and predict the test error from the kernel error alone. We do this from the time $\tau_0$ on at which the training outputs have become slow. Figure~\ref{fig:tracking} shows two typical runs. The prediction can hardly be distinguished from the measured test error. If we also keep the kernel fixed at $\tau_0$, the predicted error stays on a plateau, and the later generalization is missed completely.

We repeated this for $17$ runs, ten with $z^2$, five with $\max(z,0)^2$, and two with ReLU. The coefficient of determination lies between $0.81$ and $0.999$, with median $0.98$. The result depends on $\tau_0$. If we start as soon as the training loss falls below $10^{-3}$, the coefficient can become negative. For ReLU, the training outputs keep moving for a long time because of the kinks, and only two of five runs satisfied our criterion for $\tau_0$ early enough. One should therefore check the size of the dropped term first.

\paragraph{Rates at the end of training.} The smallest relative curvature $\kappa_{\min}$ determines the last phase, and it can be much smaller than one. For one quadratic network, we find $\kappa_{\min}=0.42$ in the limit $\lambda\to0$, so the last phase takes more than twice as long as weight decay alone would need. At $\lambda=10^{-3}$, the value from the Hessian agrees with the rate fitted to the trajectory to within $0.2\%$ (Table~\ref{tab:checks}). For a tanh network at $\lambda=10^{-4}$, the regularized Hessian gives $\kappa_{\min}=0.046$, which makes the last phase about twenty times longer. The smallest singular values of $J_N$ are about $4\cdot10^{-3}$ there, so the corresponding eigenvalues of $G_N$ are far below $\lambda$, and the asymptotic theory does not yet apply (see Remark~\ref{rem:conditioning}). Table~\ref{tab:spectrum} tests Theorem~\ref{thm:spectrum} at end points at which $J_N$ does not have full rank. The error decreases in proportion to $\lambda$.

\begin{table}[t]
\centering\small
\setlength{\tabcolsep}{4pt}\footnotesize
\begin{tabular}{@{}lcccccc@{}}
\toprule
 & & & \multicolumn{4}{c}{$\max_j\abs{\text{eigenvalue}_j/\lambda-\kappa_j}$ at $\lambda=$}\\
network & $\rank J_N$ / $N$ & predicted $\kappa_{\min}$ & $10^{-3}$ & $10^{-4}$ & $10^{-5}$ & $10^{-6}$\\
\midrule
tanh, $[2,4,1]$ & $6/30$ & $0.078$ & $0.39$ & $0.051$ & $0.0053$ & --\\
tanh, $[2,4,1]$ & $6/30$ & $-0.266$ & $0.43$ & $0.060$ & $0.0062$ & --\\
$z^2$, $[4,6,6,1]$ & $7/60$ & $1.0$ & -- & $0.0044$ & $0.00043$ & $0.000043$\\
\bottomrule
\end{tabular}
\caption{Relaxation rates at end points at which $J_N$ does not have full rank (Theorem~\ref{thm:spectrum}). For tanh, the extreme values are the curvatures $1\pm\rho$ of dead neurons in Theorem~\ref{thm:birth}. Six further tanh runs are omitted. In three of them, with $\kappa_{\min}\le-0.95$, the Newton iteration left the branch. In the other three, with larger networks, the smallest nonzero eigenvalues of $G_N$ lie below the smallest $\lambda$.}
\label{tab:spectrum}
\end{table}

\paragraph{Momentum.} For the component $Z_1$, the ratio of the coupled and the decoupled relaxation time is $1-\beta$, as predicted (Table~\ref{tab:checks}). The time at which the test error reaches a given threshold behaves differently. For $\beta=0.9$ and $\lambda=10^{-4}$, the ratios of these times are $0.71$, $0.33$, and $0.26$ at the thresholds $0.2$, $0.1$, and $0.05$, and not $0.10$. The reason is that at equal $\lambda$ the two schemes have different end points (Remark~\ref{rem:leff}). If we compare decoupled decay at $\lambda$ with coupled decay at $(1-\beta)\lambda$, the two runs reach every recorded threshold at the same time to within $0.1\%$.

\paragraph{Sample sizes.} Table~\ref{tab:closure} tests Theorem~\ref{thm:closure-gen} for a network with four layers. The free directions of the three hidden layers disappear at $6$, $12$, and $18$ samples, those of the output only at $114$, the number of visible directions. Each of these sizes equals the lower bound of the theorem. Table~\ref{tab:sampling} compares activations. The five analytic activations follow the formula $\max(r_{\mathrm{pop}}-N,0)$. For widths $[3,4,4,4,1]$, ranks computed in double precision miss the formula by up to three for softplus and $z^2$. This is an effect of rounding: exact arithmetic for $z^2$ and $120$-digit arithmetic for softplus confirm the formula. For ReLU, one free direction is left even at twice the rank. This can happen if no sample falls into a region of the input space in which a certain set of neurons is active.

\begin{table}[t]
\centering\small
\begin{minipage}[t]{0.40\linewidth}
\centering
\begin{tabular}{@{}cccc@{}}
\toprule
$\ell$ & $k_\ell$ & $k_\ell/d_\ell$ & $N_\ell$\\
\midrule
1 & 36 & 6 & 6\\
2 & 72 & 12 & 12\\
3 & 108 & 18 & 18\\
4 & 114 & 114 & 114\\
\bottomrule
\end{tabular}
\caption{Free directions by layer for a tanh network with widths $[6,6,6,6,1]$ at a random parameter: visible directions $k_\ell$, lower bound $k_\ell/d_\ell$, and measured sample size $N_\ell$ (Theorem~\ref{thm:closure-gen}).}
\label{tab:closure}
\end{minipage}\hfill
\begin{minipage}[t]{0.55\linewidth}
\centering\footnotesize\setlength{\tabcolsep}{4pt}
\begin{tabular}{@{}lcccc@{}}
\toprule
run & 1 & 2 & 3 & 4\\
\midrule
fraction of time active & 0.64 & 0.86 & 0.02, 0.02 & 0.59\\
error, selection kernel & 0.080 & 0.014 & 0.002 & 0.007\\
error, neighboring cell & 0.49 & 0.11 & 0.86 & 2.5\\
\bottomrule
\end{tabular}
\caption{Relative error of the predicted $\partial_\tau f$ on four time intervals in which a two-layer ReLU network slides along a kink (Theorem~\ref{thm:relu}(c)), for $200$ test inputs. The error of the selection kernel includes the finite length of the interval.}
\label{tab:slide}
\end{minipage}
\end{table}

\begin{table}[t]
\centering\small
\begin{tabular}{@{}lccccccc@{}}
\toprule
 & & \multicolumn{6}{c}{$\dim\Sg$ at $N=$}\\
activation & $r_{\mathrm{pop}}$ & $5$ & $20$ & $r_{\mathrm{pop}}-1$ & $r_{\mathrm{pop}}$ & $2r_{\mathrm{pop}}$ & $4r_{\mathrm{pop}}$\\
\midrule
tanh, GELU, softplus, sin & 50 & 45 & 30 & 1 & 0 & 0 & 0\\
$z^2$ & 30 & 25 & 10 & 1 & 0 & 0 & 0\\
ReLU & 35 & 30 & 15 & 2 & 1 & 1 & 0\\
\bottomrule
\end{tabular}
\caption{Dimension of the grokking subspace as a function of the sample size (Theorem~\ref{thm:sampling}(a)). Analytic activations follow $\max(r_{\mathrm{pop}}-N,0)$, whereas for ReLU a free direction can survive longer. Widths $[4,5,5,1]$ with a constant input coordinate, $P=50$, random parameter, Gaussian inputs.}
\label{tab:sampling}
\end{table}

\paragraph{Collapse.} In Table~\ref{tab:collapse} we raise the weight decay slowly along a trained solution until the weights collapse to zero. For all networks, including ReLU networks with three and four layers, this happens between the two bounds of Theorem~\ref{thm:collapse}. At the last step before the collapse, the outputs still have size $0.3$ to $0.5$, compared with labels of size one. For two-layer ReLU networks, the weights shrink to zero continuously, and they do so at the threshold of Theorem~\ref{thm:relu2} (right half of Table~\ref{tab:birth}).

\begin{table}[t]
\centering\footnotesize\setlength{\tabcolsep}{4pt}
\begin{tabular}{@{}lcccc@{}}
\toprule
network & lower bound (b) & last $\lambda$ with $F\neq0$ & upper bound $\bar\lambda_c$ & $\norm F_N$ before collapse\\
\midrule
$z^2$, depth 3 & 0.72 & 1.51 & 2.12 & 0.39\\
$z^2$, depth 3 & 0.74 & 1.24 & 2.00 & 0.38\\
$z^2$, depth 3 & 0.97 & 1.99 & 2.32 & 0.47\\
$\max(z,0)^2$, depth 3 & 0.70 & 1.40 & 1.85 & 0.49\\
$\max(z,0)^2$, depth 3 & 0.92 & 1.92 & 2.14 & 0.45\\
ReLU, depth 3 & 0.24 & 0.28 & 0.51 & 0.33\\
ReLU, depth 3 & 0.36 & 0.41 & 0.47 & 0.34\\
ReLU, depth 3 & 0.33 & 0.38 & 0.50 & 0.36\\
ReLU, depth 4 & 0.18 & 0.25 & 0.41 & 0.40\\
ReLU, depth 4 & 0.16 & 0.22 & 0.38 & 0.35\\
ReLU, depth 4 & 0.20 & 0.27 & 0.36 & 0.40\\
\bottomrule
\end{tabular}
\caption{Collapse (Theorem~\ref{thm:collapse}). The hidden widths are $8$ for the first five networks, for which $Q=7$, and $10$ for the ReLU networks, for which $Q$ equals the depth. The labels have $Y=1$. The weight decay is raised in steps of $4\%$. Since $M$ is estimated from $60$ restarts, $\bar\lambda_c$ is a numerical value.}
\label{tab:collapse}
\end{table}

\begin{table}[t]
\centering\small
\begin{tabular}{@{}lccc@{\hspace{1.4em}}lccc@{}}
\toprule
\multicolumn{4}{c}{growth rate, Theorem~\ref{thm:birth}} & \multicolumn{4}{c}{$\max\norm\theta$ after training, Theorem~\ref{thm:relu2}}\\
\cmidrule(r{1.4em}){1-4}\cmidrule{5-8}
activation & \multicolumn{3}{c}{$\rho-1$} & $\lambda/\lambda_c$ & \multicolumn{3}{c}{three data sets}\\
\midrule
ReLU & 5.253 & 5.702 & 5.228 & $0.90$ & 0.391 & 0.336 & 0.413\\
tanh & 1.637 & 0.258 & 2.200 & $0.97$ & 0.214 & 0.181 & 0.226\\
 & & & & $1.03$ & 0.000 & 0.000 & 0.000\\
\bottomrule
\end{tabular}
\caption{Left: predicted growth rate of a small neuron added to a trained network of width one, for three data sets. The measured rates agree to all three decimals. Right: largest norm after training of two-layer ReLU networks of width $12$ from four initializations, for weight decay below and above the threshold $\lambda_c$.}
\label{tab:birth}
\end{table}

\paragraph{Dead neurons and sliding.} The left half of Table~\ref{tab:birth} lists the predicted growth rates $\rho-1$ of a small neuron added to a trained network, which agree with the measured ones. Table~\ref{tab:slide} concerns time intervals in which a ReLU trajectory slides along a kink. The selection kernel of Theorem~\ref{thm:relu} predicts the motion of the function with an error of at most $8\%$. With the kernel of a neighboring cell, the error is between $11\%$ and $255\%$.

\section{Modular Addition}\label{sec:modular}
The general theory does not say whether the kernel ends up predicting the target. For modular addition, we can prove that it does.

Modular addition is the standard test problem for grokking \citep{power2022grokking,nanda2023progress}, and it is hard for fixed kernels: in the kernel regime, a constant fraction of all pairs is needed \citep{mohamadi2024why}. We use its cyclic symmetry to reduce the training dynamics to a small system of equations. As in the example of Section~\ref{sec:toy}, several components compete in this system, and only one of them belongs to the target.

\subsection{Model}
Let $p\ge5$ be prime and $\chi_k(z)=e^{2\pi\mathrm{i}kz/p}$. The network has complex weights $u_r,v_r,w_r\in\C^p$, $r=1,\dots,R$:
\begin{equation}\label{eq:model}
f_\theta(a,b,c)=\sum_{r=1}^{R}u_r(a)\,v_r(b)\,w_r(c),\qquad (a,b,c)\in\Z_p^3 .
\end{equation}
The target is the centered one-hot table
\begin{equation}\label{eq:target}
T(a,b,c)=\mathbf 1[a+b=c]-\tfrac1p=\tfrac1p\sum_{k\neq0}\chi_k(a+b-c).
\end{equation}
The training pairs are $\Om\subset\Z_p^2$, $\abs\Om=N$, all outputs $c$ are observed, and $\mu$ is uniform on $\Z_p^2$. The \emph{diagonal split} with offsets $S_0\subset\Z_p$ is $\Om=\{(a,b):a-b\in S_0\}$, so $N=mp$ with $m=\abs{S_0}$.

\begin{remark}[Relation to the general setting]\label{rem:relation}
Since $uv=\frac14(u+v)^2-\frac14(u-v)^2$, Equation~\ref{eq:model} is a two-layer network with quadratic activation on concatenated one-hot inputs, whose neurons come in tied pairs. It is homogeneous of degree $Q=3$. Complex weights are treated as pairs of real weights; since $f$ is holomorphic in $\theta$, gradient flow is $\dot\theta=-\frac1NJ_N^*(F-y)-\lambda\theta$ with the complex Jacobian, and $K=JJ^*$. Theorems~\ref{thm:moment}, \ref{thm:track-hom}, \ref{thm:fibergrad}, \ref{thm:gap} and~\ref{thm:structure}(b),(d) use only smoothness, homogeneity or symmetry in $\theta$ and apply as stated. The activation $z^2$ is analytic, so Theorem~\ref{thm:lojasiewicz} applies as well: every trajectory converges. The training inputs are discrete, so Theorem~\ref{thm:sampling} does not apply; Theorem~\ref{thm:closure} replaces it. Theorem~\ref{thm:stability} is the explicit form of Theorem~\ref{thm:spectrum}. The hidden representation is $h_r(a,b)=u_r(a)v_r(b)$, and layer one is $(u,v)$.
\end{remark}

\subsection{The Fiber at the Target}
We begin with the geometry near the target. Rescaling the three factors of a neuron by constants with product one does not change the function. For complex weights, these constants include phases.

Let $G=\{(A_r,B_r,C_r)_r\in(\C^*)^{3R}:A_rB_rC_r=1\}$ act by $(u_r,v_r,w_r)\mapsto(A_ru_r,B_rv_r,C_rw_r)$. A parameter is \emph{balanced} if $\norm{u_r}=\norm{v_r}=\norm{w_r}$ for all $r$.

\begin{proposition}[Principal bundle near the target]\label{prop:mabundle}
Let $R=p-1$. The fiber $\Phi^{-1}(T)$ is a single $G$-orbit up to permutation of the neurons. In a neighborhood of this orbit, $\Phi$ is a principal $G$-bundle onto its image $\F$, and
\[
G\cong U(1)^{2(p-1)}\times\R_{>0}^{2(p-1)} .
\]
Balanced points are exactly the norm-minimal points of their orbits. On them the metric $\gopt(\dot f,\dot f)=\ip{\dot f}{K^{-1}\dot f}$ depends only on $f$.
\end{proposition}
Near the target, $\Phi$ is therefore locally a product of the function manifold and the group $G$. All balanced parameters near the target have minimal norm and satisfy the hypotheses of Theorem~\ref{thm:fibergrad}. The difference between the network and its kernel predictor is thus a gradient on this whole set.

\subsection{Reduction to One Equation per Frequency}
We now choose the training diagonals and the initialization symmetrically, so that the flow reduces to one equation per frequency.

Let $S_0=H$ be a subgroup of $\Z_p^\times$ of order $m\ge2$; in particular $0\notin H$. Index neurons by an output frequency $k\neq0$ and a mismatch $j\in\Z_p$, so $R=p(p-1)$, and set
\begin{equation}\label{eq:family}
u_{kj}=\tfrac{x_j}{\sqrt p}\,\chi_{k+j},\qquad v_{kj}=\tfrac{x_j}{\sqrt p}\,\chi_{k-j},\qquad w_{kj}=\tfrac{x_j}{\sqrt p}\,\bar\chi_k .
\end{equation}
Then $u_{kj}v_{kj}w_{kj}=p^{-3/2}x_j^3\,\chi_k(a+b-c)\,\chi_j(a-b)$, and only $j=0$ matches the target. The initialization is $x_j(0)=x_0(0)>0$ for all $j$. Define
\[
\eta_j=\frac1m\sum_{s\in H}\chi_j(s),\qquad \ebar=\max_{j\neq0}\abs{\eta_j}.
\]

The number $\eta_j$ measures how well the mismatched frequency $j$ can imitate the target on the training diagonals. For the matched frequency $j=0$ we have $\eta_0=1$. All other frequencies satisfy $\abs{\eta_j}\le\ebar<1$ as soon as there are at least two diagonals. This difference allows weight decay to separate the target from the other functions that fit the data.

\begin{lemma}[Invariant family]\label{lem:reduction}
From the symmetric initialization, the flow in Equation~\ref{eq:gf} stays in the family in Equation~\ref{eq:family}, and the residual on $\Om$ is $T-f=\frac r{\sqrt p}T$ with $r$ real. The flow reduces to
\begin{equation}\label{eq:reduced}
\dot x_j=\frac r{p^2}\,\bar\eta_j\,\bar x_j^{\,2}-\lambda x_j,\qquad r=\sqrt p-\sum_j\eta_jx_j^3 .
\end{equation}
The kernel ridge prediction in Equation~\ref{eq:ridge} is, with $M=\sum_i\abs{x_i}^4\abs{\eta_i}^2$,
\begin{equation}\label{eq:krr-closed}
f^\lambda_\theta=\frac1p\sum_{k\neq0}\sum_j\frac{\bar\eta_j\abs{x_j}^4}{M+\lambda p^2}\;\chi_k(a+b-c)\,\chi_j(a-b).
\end{equation}
\end{lemma}

By Equation~\ref{eq:krr-closed}, the coefficient of $T$ in $f^0_\theta$ is the \emph{alignment}
\begin{equation}\label{eq:alignment}
\mathcal A(t)=\frac{x_0^4}{\sum_j\abs{x_j}^4\abs{\eta_j}^2}\in(0,1].
\end{equation}

The kernel predicts the target exactly if and only if $\mathcal A=1$.

\subsection{Kernel Alignment}
The main result of this section describes how $\mathcal A$ grows from its initial value $m/p$, the fraction of observed pairs.

\begin{theorem}[Kernel alignment]\label{thm:alignment}
Consider the flow in Equation~\ref{eq:gf} from the symmetric initialization above.
\begin{enumerate}[label=(\alph*),leftmargin=2em,itemsep=2pt,topsep=2pt]
\item \textbf{Start.} $\mathcal A(0)=m/p$, and $f^0_{\theta(0)}$ equals $T$ on $\Om\times\Z_p$ and vanishes on all unseen pairs.
\item \textbf{Monotonicity.} $\mathcal A$ is strictly increasing for every $\lambda\ge0$, as long as $r>0$; and $r>0$ for all time if $\lambda>0$.
\item \textbf{Alignment.} Let $E=\sum_j\abs{\eta_j}\le p/\sqrt m$ and
\begin{equation}\label{eq:lambda-cond}
\xlow=\min\Bigl\{x_0(0),\bigl(\tfrac{\sqrt p}{2E}\bigr)^{1/3}\Bigr\},\qquad 0<\lambda<\frac{\xlow}{2p^{3/2}} .
\end{equation}
Then $x_0(t)\ge\xlow$ for all $t$, and with $\delta(t)=\frac{x_0(0)}{x_0(t)}e^{-\lambda t}$,
\begin{equation}\label{eq:rates}
\max_{j\neq0}\frac{\abs{x_j}}{x_0}\le\frac{\delta(t)}{1-\ebar},\qquad
\frac{\norm{f^0_{\theta(t)}-T}}{\norm T}\le\frac pm\Bigl(\frac{\delta(t)}{1-\ebar}\Bigr)^4 .
\end{equation}
\item \textbf{Limit.} Under the condition in Equation~\ref{eq:lambda-cond}, $f_{\theta(t)}\to\frac{x_+^3}{\sqrt p}\,T$, where $x_+$ is the larger positive root of $x(\sqrt p-x^3)=\lambda p^2$. The relative error is $\lambda p^{3/2}/x_+=O(\lambda)$.
\item \textbf{No weight decay.} If $\lambda=0$, then $\mathcal A(t)$ converges to a limit strictly below $1$, and this limit tends to $m/p$ as $x_0(0)\to\infty$.
\end{enumerate}
\end{theorem}

The proof is given in Appendix~\ref{app:alignment}. After a change of the time variable, the frequencies decouple and can be solved exactly.

The kernel aligns for the following reason. The training residual makes every frequency grow, in proportion to its $\eta_j$, and weight decay shrinks all frequencies at the same rate. In the second phase, the residual is just large enough to balance weight decay for the matched frequency. For all other frequencies $\abs{\eta_j}<1$, so weight decay is stronger, and they shrink. Their share of the kernel shrinks with them. Without weight decay, the residual vanishes as soon as the data are fitted, and all frequencies stop changing. This is part (e) of the theorem.

\paragraph{Alignment time.} For large initialization $x_+\approx p^{1/6}$, and Equation~\ref{eq:rates} shows that the relative error of the kernel is small after the slow time
\begin{equation}\label{eq:time}
\tau_{\mathrm{align}}\approx\log\frac{x_0(0)}{p^{1/6}}+\log\frac1{1-\ebar}+\frac14\log\frac pm .
\end{equation}
The first term is the time needed to reduce the initial weights to their final size. The second term is large if some mismatched frequency imitates the target well on the training diagonals. The third term accounts for the initial value $m/p$ of the alignment. For small initial weights the first term is negative, and there is no visible delay. For large ones, the delay grows with the logarithm of the initial size, as in linear models \citep{kim2026clock} and in the bounds of \citet{truong2026why}.

\subsection{Uniqueness and Stability in the Full Parameter Space}
Theorem~\ref{thm:alignment} concerns a symmetric family of parameters. In the full parameter space, we ask which training sets determine the target locally, and whether the solution found above attracts nearby initializations.

Let $\theta_\star$ have one neuron $\frac{x_+}{\sqrt p}(\chi_k,\chi_k,\bar\chi_k)$ for each $k\neq0$ and all other neurons zero. It is a stationary point for every diagonal split.

\begin{theorem}[Sample sizes]\label{thm:closure}
At $\theta_\star$, for a diagonal split with $m$ offsets, the complex dimensions are
\begin{center}
\begin{tabular}{@{}lccl@{}}
\toprule
 & $\dim_\C\Sg_1$ & $\dim_\C\Sg$ & samples $N$\\
\midrule
$m=1$ & $(p-1)^2$ & $(p-1)(2p-3)$ & $p$\\
$m=2$ & $0$ & $(p-1)(p-2)$ & $2p$\\
$m\ge3$ & $0$ & $0$ & $\ge3p$\\
\bottomrule
\end{tabular}
\end{center}
For a general training set $\Om$, $\Sg(\theta_\star)=\{0\}$ whenever $\Om$ determines additive functions:
\begin{equation}\label{eq:web}
\alpha(a)+\beta(b)+h(a+b)=0\ \text{ on }\Om\quad\Longrightarrow\quad \alpha(a)+\beta(b)+h(a+b)=0\ \text{ on }\Z_p^2 .
\end{equation}
Conversely, $\Sg(\theta_\star)=\{0\}$ requires $N\ge3p-3$.
\end{theorem}

As in Theorem~\ref{thm:closure-gen}, the free directions that are hidden in the first layer disappear earlier, at $2p$ samples, and the remaining ones at $3p$. The general lower bound for the first layer is $N\ge2p-1$.

\begin{theorem}[Stability of the aligned solution]\label{thm:stability}
Let $R\ge p-1$ and let $\Om$ be a diagonal split with $m\ge3$. For all sufficiently small $\lambda>0$, the Hessian of $L_N+\frac\lambda2\norm\cdot^2$ at $\theta_\star$ preserves $\Ntr$, and its eigenvalues there are exactly
\begin{center}
\begin{tabular}{@{}cll@{}}
\toprule
eigenvalue & direction & real multiplicity\\
\midrule
$0$ & phases, compact part of $G$ & $2(p-1)$\\
$\lambda$ & zero neurons & $6p\,(R-p+1)$\\
$2\lambda$ & scales, noncompact part of $G$ & $2(p-1)$\\
\bottomrule
\end{tabular}
\end{center}
All eigenvalues on $\Ntr^\perp$ are bounded below by a positive constant independent of $\lambda$. Hence the phase orbit of $\theta_\star$ is locally exponentially attracting. The slowest rate is exactly $\lambda$ if $R>p-1$, and $2\lambda$ if $R=p-1$.
\end{theorem}

\begin{corollary}[Asymmetric initializations]\label{cor:open}
Let $\abs H\ge3$ and let $\lambda>0$ be small enough for Theorem~\ref{thm:alignment} and Theorem~\ref{thm:stability}. There is an open set of initializations in the full parameter space, containing the symmetric one, from which $\theta(t)$ converges to the phase orbit of $\theta_\star$ and $\norm{f^\lambda_{\theta(t)}-T}/\norm T\to\lambda p^{3/2}/x_+$.
\end{corollary}
\begin{proof}
The symmetric trajectory enters the attracting neighborhood of Theorem~\ref{thm:stability} in finite time. The flow is continuous in its initial condition over finite times, so nearby initializations enter it too. At a stationary point $f=f^\lambda_\theta$ by Corollary~\ref{cor:selfkernel}.
\end{proof}
With $3p$ samples on diagonals, the target is locally unique and stable. This does not guarantee that training reaches it from an arbitrary initialization. Table~\ref{tab:random} shows runs with more than $3p$ samples that fail.

\subsection{Experiments}
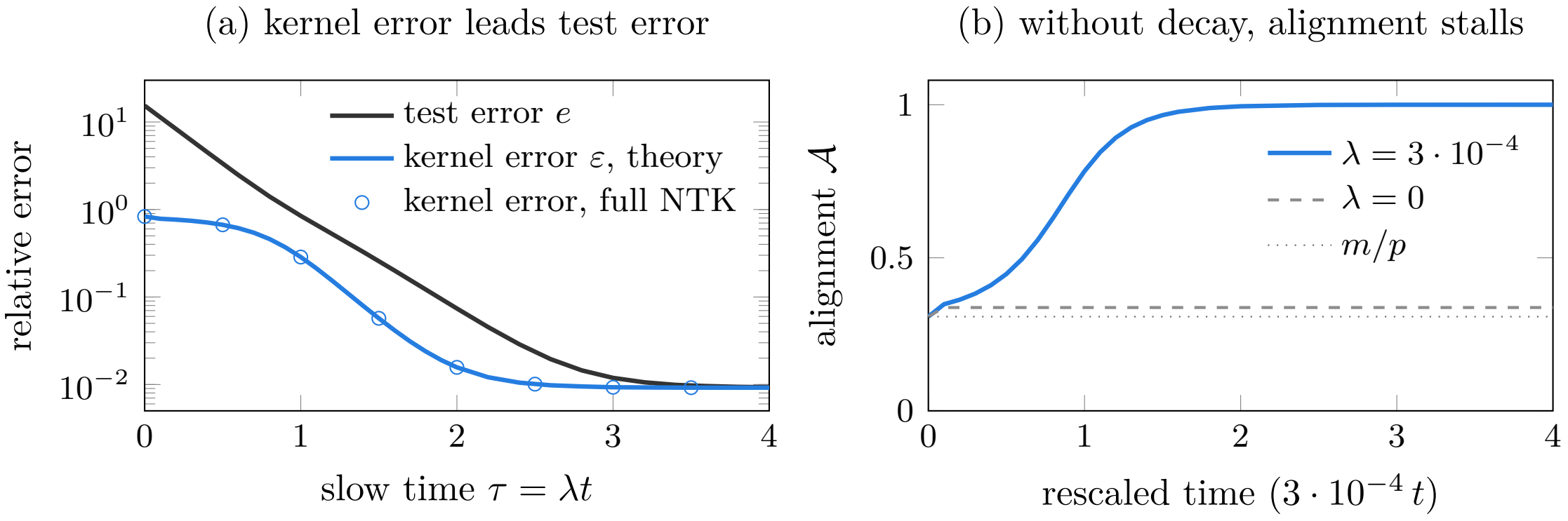
\begin{figure}[t]
\centering
\begin{tikzpicture}
\begin{axis}[name=L,width=0.49\linewidth,height=4.7cm,ymode=log,xmin=0,xmax=4,ymin=5e-3,ymax=30,
  xlabel={slow time $\tau=\lambda t$},ylabel={relative error},
  legend cell align=left,legend style={font=\footnotesize,draw=none,fill=none,at={(0.98,0.98)},anchor=north east},
  tick label style={font=\footnotesize},label style={font=\small},title={\small (a) kernel error leads test error}]
\addplot[very thick,black!80] coordinates {(0.0,15.3777) (0.2,8.3561) (0.4,4.5317) (0.6,2.4794) (0.8,1.4065) (1.0,0.8458) (1.2,0.5266) (1.4,0.3275) (1.6,0.2009) (1.8,0.1219) (2.0,0.0739) (2.2,0.0453) (2.4,0.0288) (2.6,0.0195) (2.8,0.0145) (3.0,0.0119) (3.2,0.0106) (3.4,0.0099) (3.6,0.0096) (3.8,0.0094) (4.0,0.0093)};
\addlegendentry{test error $e$}
\addplot[very thick,figblue] coordinates {(0.0,0.8321) (0.1,0.7837) (0.2,0.7664) (0.3,0.7429) (0.4,0.7111) (0.5,0.6685) (0.6,0.6127) (0.7,0.5425) (0.8,0.4599) (0.9,0.3713) (1.0,0.2862) (1.1,0.2126) (1.2,0.1542) (1.3,0.1106) (1.4,0.0792) (1.5,0.0571) (1.6,0.0417) (1.7,0.0311) (1.8,0.0239) (1.9,0.0190) (2.0,0.0157) (2.2,0.0121) (2.4,0.0105) (2.6,0.0098) (2.8,0.0095) (3.0,0.0093) (3.5,0.0092) (4.0,0.0092)};
\addlegendentry{kernel error $\varepsilon$, theory}
\addplot[only marks,mark=o,mark size=1.8pt,figblue] coordinates {(0,0.8321) (0.5,0.6685) (1.0,0.2862) (1.5,0.0571) (2.0,0.0157) (2.5,0.0101) (3.0,0.0093) (3.5,0.0092)};
\addlegendentry{kernel error, full NTK}
\end{axis}
\begin{axis}[at={($(L.east)+(1.5cm,0)$)},anchor=west,width=0.49\linewidth,height=4.7cm,xmin=0,xmax=4,ymin=0,ymax=1.08,
  xlabel={rescaled time ($3\cdot10^{-4}\,t$)},ylabel={alignment $\mathcal A$},
  legend cell align=left,legend style={font=\footnotesize,draw=none,fill=none,at={(0.98,0.88)},anchor=north east},
  tick label style={font=\footnotesize},label style={font=\small},title={\small (b) without decay, alignment stalls}]
\addplot[very thick,figblue] coordinates {(0.0,0.3077) (0.1,0.3482) (0.2,0.3629) (0.3,0.3829) (0.4,0.4102) (0.5,0.4471) (0.6,0.4959) (0.7,0.5579) (0.8,0.6310) (0.9,0.7091) (1.0,0.7829) (1.1,0.8448) (1.2,0.8922) (1.3,0.9263) (1.4,0.9499) (1.5,0.9660) (1.6,0.9769) (1.8,0.9893) (2.0,0.9950) (2.5,0.9993) (3.0,0.9999) (4.0,1.0)};
\addlegendentry{$\lambda=3\cdot10^{-4}$}
\addplot[thick,black!45,dashed] coordinates {(0.0,0.3077) (0.1,0.3375) (4.0,0.3375)};
\addlegendentry{$\lambda=0$}
\addplot[thin,black!60,dotted] coordinates {(0,0.3077) (4,0.3077)};
\addlegendentry{$m/p$}
\end{axis}
\end{tikzpicture}
\caption{Exact theory and full network for modular addition. (a) Test error of the network, and kernel error from the closed formula in Equation~\ref{eq:krr-closed} (line) and from the assembled tangent kernel (circles), relative to the norm of the target. (b) Alignment $\mathcal A$ with and without weight decay. Parameters: $p=13$, $H=\{1,5,8,12\}$, $R=156$, $x_0(0)=2.5$, $\lambda=3\cdot10^{-4}$.}
\label{fig:exact}
\end{figure}

\begin{table}[t]
\centering
\small
\begin{tabular}{@{}lcccccc@{}}
\toprule
training pairs $N$ & 36 & 42 & 48 & 55 & 64 & 80\\
fraction of $p^2$ & 0.30 & 0.35 & 0.40 & 0.45 & 0.53 & 0.66\\
\midrule
$\Om$ satisfies Equation~\ref{eq:web} & 3 & 6 & 7 & 8 & 8 & 8\\
complex network succeeds & 0 & 6 & 7 & 8 & 8 & 8\\
real network succeeds & 0 & 0 & 0 & 2 & 8 & 8\\
\bottomrule
\end{tabular}
\caption{Random training pairs and Gaussian initialization, outside the assumptions of the theorems. The entries count the runs, out of $8$, that reach $100\%$ accuracy on the unseen pairs. $p=11$, $R=110$, $\lambda=5\cdot10^{-4}$, final time $\tau=30$, entrywise initial standard deviation $1.2/\sqrt p$.}
\label{tab:random}
\end{table}

\paragraph{Closed formulas.} Figure~\ref{fig:exact} compares the closed formulas with a simulation of the full network. The weights agree to $10^{-7}$ or better, and the error of the full tangent kernel agrees with Equation~\ref{eq:krr-closed} to four decimals. The kernel error falls first, and the test error follows. Without weight decay, the alignment stops at $0.34$, close to its initial value $m/p=0.31$.

We repeated the comparison for $p=59$ with $\lambda=2\cdot10^{-4}$ and $29$ diagonals, that is, $1711$ of $3481$ pairs. This network has $605{,}694$ complex weights. Its kernel error agrees with the closed formula to five decimals at all recorded times. It falls from $0.713$ to $0.047$, the regularization error in Theorem~\ref{thm:alignment}(d), and the test error falls from $15.5$ to the same value. We also reproduced the dimensions in Theorem~\ref{thm:closure} for $p=5,7$ and the eigenvalues in Theorem~\ref{thm:stability} for $p=7,11$ with $m=3$.

\paragraph{Two diagonals.} For $m=2$, some free directions remain, and Theorem~\ref{thm:stability} does not apply. The smallest eigenvalue of the regularized Hessian at $\theta_\star$ is then negative, $-0.45\lambda$ for $p=7$ and $-0.58\lambda$ for $p=11$, so $\theta_\star$ is a saddle.

\paragraph{Random pairs.} Table~\ref{tab:random} reports runs with random training pairs and random initialization, which the theorems do not cover. For $N\ge42$, the complex network succeeds exactly in those runs in which the training pairs satisfy the condition in Equation~\ref{eq:web}. At $N=36$, three runs satisfy the condition and still fail, so the condition is not sufficient. Networks with real weights need more data.

\begin{figure}[t]
\centering
\begin{tikzpicture}
\begin{axis}[name=L,width=0.49\linewidth,height=4.6cm,xmin=0,xmax=12,xlabel={slow time $\tau=\lambda t$},tick label style={font=\footnotesize},label style={font=\small},axis line style={black!50},tick style={black!50},legend cell align=left,ymin=0,ymax=1.05,title={\small (a) accuracy on unseen pairs},legend style={font=\footnotesize,draw=none,fill=none,at={(0.5,-0.32)},anchor=north},legend columns=2]
\addplot[very thick,figblue] coordinates {(0.00,0.038) (0.50,0.024) (1.00,0.024) (1.50,0.038) (2.00,0.052) (2.50,0.208) (3.00,0.623) (3.50,0.962) (4.00,1) (4.50,1) (5.00,1) (5.50,1) (6.00,1) (6.50,1) (7.00,1) (7.50,1) (8.00,1) (8.50,1) (9.00,1) (9.50,1) (10.00,1) (10.50,1) (11.00,1) (11.50,1) (12.00,1)};
\addlegendentry{$z^2$}
\addplot[very thick,figorange] coordinates {(0.00,0.019) (0.50,0.014) (1.00,0.005) (1.50,0.009) (2.00,0.028) (2.50,0.052) (3.00,0.09) (3.50,0.198) (4.00,0.401) (4.50,0.627) (5.00,0.825) (5.50,0.958) (6.00,0.986) (6.50,0.995) (7.00,1) (7.50,1) (8.00,1) (8.50,1) (9.00,1) (9.50,1) (10.00,1) (10.50,1) (11.00,1) (11.50,1) (12.00,1)};
\addlegendentry{ReLU}
\end{axis}
\begin{axis}[at={($(L.east)+(1.3cm,0)$)},anchor=west,ymode=log,width=0.49\linewidth,height=4.6cm,xmin=0,xmax=12,xlabel={slow time $\tau=\lambda t$},tick label style={font=\footnotesize},label style={font=\small},axis line style={black!50},tick style={black!50},legend cell align=left,ymin=0.06,ymax=2,title={\small (b) relative error},legend columns=2,legend style={font=\footnotesize,draw=none,fill=none,at={(0.45,-0.32)},anchor=north}]
\addplot[very thick,figblue] coordinates {(0.00,8.823) (0.50,1.03) (1.00,0.866) (1.50,0.7932) (2.00,0.731) (2.50,0.6603) (3.00,0.5751) (3.50,0.4778) (4.00,0.3811) (4.50,0.2984) (5.00,0.2344) (5.50,0.1862) (6.00,0.1502) (6.50,0.1248) (7.00,0.1096) (7.50,0.1014) (8.00,0.0968) (8.50,0.0938) (9.00,0.0917) (9.50,0.09) (10.00,0.0885) (10.50,0.0872) (11.00,0.0861) (11.50,0.0852) (12.00,0.0844)};
\addlegendentry{$z^2$, test error}
\addplot[thick,figblue,dashed] coordinates {(0.00,0.9252) (0.50,0.8778) (1.00,0.8143) (1.50,0.7562) (2.00,0.6911) (2.50,0.6119) (3.00,0.5171) (3.50,0.4157) (4.00,0.3246) (4.50,0.2537) (5.00,0.2013) (5.50,0.1621) (6.00,0.1333) (6.50,0.1143) (7.00,0.104) (7.50,0.0984) (8.00,0.095) (8.50,0.0926) (9.00,0.0907) (9.50,0.0891) (10.00,0.0877) (10.50,0.0865) (11.00,0.0855) (11.50,0.0846) (12.00,0.0839)};
\addlegendentry{$z^2$, kernel error}
\addplot[very thick,figorange] coordinates {(0.00,8.14) (0.50,0.9887) (1.00,0.8698) (1.50,0.819) (2.00,0.7825) (2.50,0.746) (3.00,0.7085) (3.50,0.6689) (4.00,0.6265) (4.50,0.5821) (5.00,0.537) (5.50,0.4923) (6.00,0.4506) (6.50,0.4139) (7.00,0.381) (7.50,0.3524) (8.00,0.3281) (8.50,0.3077) (9.00,0.2898) (9.50,0.275) (10.00,0.2624) (10.50,0.2521) (11.00,0.2436) (11.50,0.2367) (12.00,0.231)};
\addlegendentry{ReLU, test error}
\addplot[thick,figorange,dashed] coordinates {(0.00,0.9225) (0.50,0.877) (1.00,0.8309) (1.50,0.795) (2.00,0.7567) (2.50,0.7168) (3.00,0.6781) (3.50,0.6335) (4.00,0.5895) (4.50,0.5424) (5.00,0.4976) (5.50,0.4542) (6.00,0.4156) (6.50,0.383) (7.00,0.3534) (7.50,0.3289) (8.00,0.3088) (8.50,0.2905) (9.00,0.2753) (9.50,0.2624) (10.00,0.2523) (10.50,0.2436) (11.00,0.2366) (11.50,0.2309) (12.00,0.2264)};
\addlegendentry{ReLU, kernel error}
\end{axis}
\end{tikzpicture}
\caption{Standard real two-layer networks on modular addition with $p=23$, trained on $317$ of $529$ pairs with Gaussian initialization, width $256$, and $\lambda=5\cdot10^{-4}$. (a) The accuracy rises long after the training data are fitted, which happens before $\tau=0.5$. (b) The error of the current kernel predictor falls first, and the test error follows. Errors are relative to the norm of the target.}
\label{fig:real}
\end{figure}
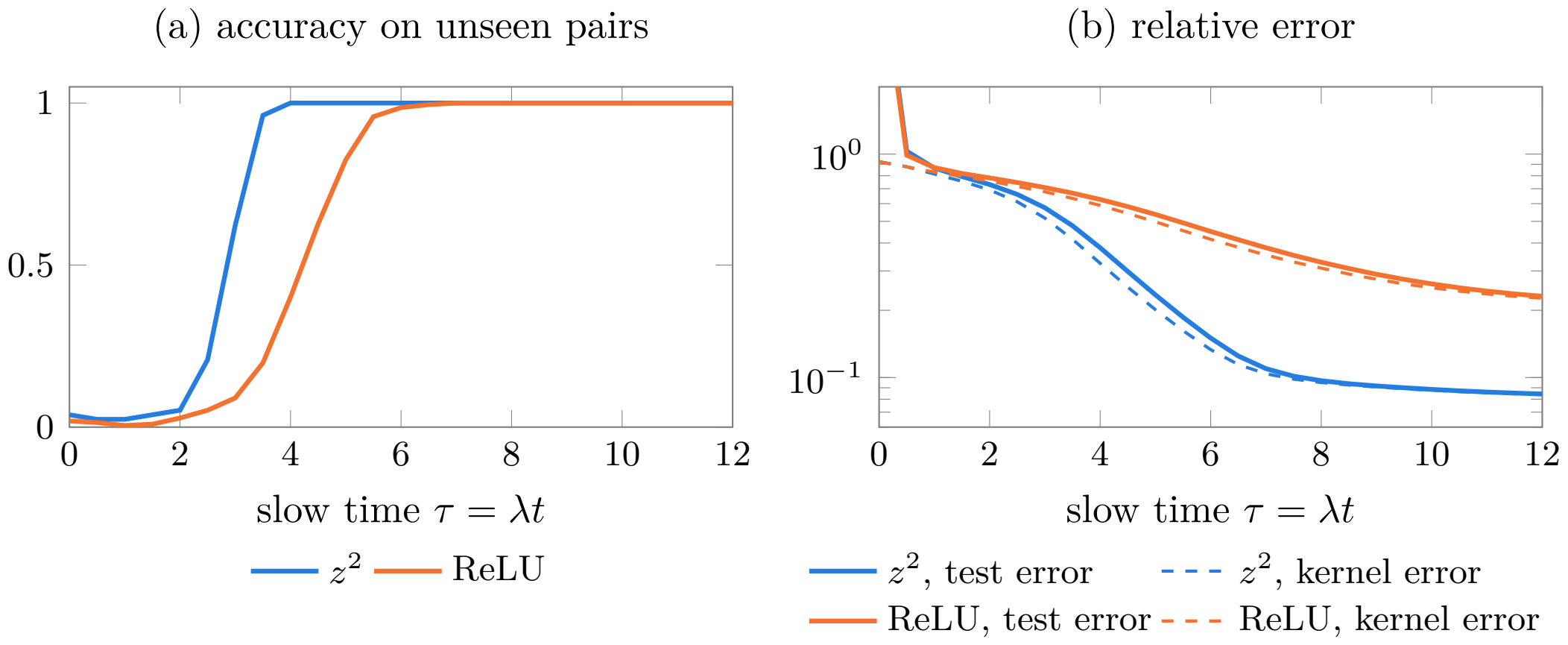

\paragraph{Standard real networks.} We also trained ordinary two-layer networks with real weights for $p=23$. The input consists of two one-hot vectors, the activation is $z^2$ or ReLU, and the initialization is Gaussian. Theorem~\ref{thm:alignment} does not cover this setting, but Equation~\ref{eq:track-hom} does, with $Q=3$ and $Q=2$. Figure~\ref{fig:real} shows the result. Both networks classify all training pairs correctly before $\tau=0.5$ and stay near chance on the unseen pairs until about $\tau=2$. The accuracy then rises to $100\%$, by $\tau=4$ for $z^2$ and by $\tau=7$ for ReLU. In both cases, the kernel error falls first and the test error follows.

For ReLU, we computed the kernel error with the selection kernel of Theorem~\ref{thm:relu}. Between $3\%$ and $11\%$ of the training preactivations switch on and off within a short time window, and the kernel of a single cell overestimates the error by up to $0.03$ at late times. We cannot prove alignment for these networks, but in both runs the kernel error decreases throughout training.

\section{Discussion}\label{sec:discussion}
\subsection{Use During Training}
\paragraph{Monitoring the kernel.} The function $f^\lambda_\theta$ can be computed at any checkpoint from the training labels and the tangent kernel. For a homogeneous network, its test error shows where the test error of the network is heading. Without test labels, one can still compute the difference $f_\theta-f^\lambda_\theta$ on unlabeled inputs. Once the training outputs have settled, this difference is proportional to the speed at which the function changes. It shows whether the network is still learning when the training loss no longer does.

\paragraph{Choosing the weight decay.} A larger weight decay shortens the second phase but increases the final error, and above the collapse threshold the network learns nothing. Part (b) of Theorem~\ref{thm:collapse} can be evaluated along a run and gives a value of $\lambda$ for which a nonzero solution is guaranteed.

\subsection{Limitations and Open Problems}
We consider only full-batch gradient flow on the squared loss. Our experiments are small, because the checks need the full tangent kernel and the full Hessian. The following questions remain open.
\begin{enumerate}[leftmargin=1.6em,itemsep=2pt,topsep=2pt]
\item \textbf{Alignment for other tasks.} We prove that the kernel ends up predicting the target only for modular addition with complex weights and a subgroup of diagonals, and only near a symmetric initialization. For other tasks, Theorem~\ref{thm:fibergrad} suggests studying the points on the interpolation fiber at which the representation cost is stationary. We do not know general conditions under which the target is the only one.
\item \textbf{Size of the relative curvature.} The smallest $\kappa$ determines the length of the last phase. At local minima we know only that $\kappa\ge0$, not how it depends on the width, the depth, and the data. If $\mathcal C$ is singular for reasons other than symmetry, Theorem~\ref{thm:spectrum} gives no rate for the corresponding directions.
\item \textbf{Conditioning.} Theorem~\ref{thm:sampling} counts ranks. For smooth activations, a useful sample size should count the eigenvalues above $\lambda$ instead (Remark~\ref{rem:conditioning}).
\item \textbf{Architectures and training.} Biases in later layers, normalization, and attention mix different degrees of homogeneity. For such networks Equation~\ref{eq:track-gen} still applies, but Equation~\ref{eq:track-hom} does not. We also do not treat classification losses, stochastic gradients, and adaptive optimizers.
\end{enumerate}

\section{Conclusion}\label{sec:conclusion}
We have studied gradient flow with weight decay in deep nonlinear networks after the training data have been fitted. The network function moves toward the predictor of its current tangent kernel, at a rate given by the degree of homogeneity. Generalization is delayed because the kernel itself needs a time of order $1/\lambda$ to change. We have computed the relaxation rates at the end of training, the sample sizes at which the free directions of each layer disappear, and bounds on the weight decay at which the weights collapse to zero.

Some of these results depend on the activation. For analytic activations, finitely many samples determine every network that fits the data. For ReLU this is false, but the equation for the function remains valid through the kinks. For modular addition, we have proved that the kernel ends up predicting the target. For which other tasks this is true remains the main open question.

\acks{T.K.\ is supported by a KIAS Individual Grant (AP102201) at the Korea Institute for Advanced Study.}

\vskip 0.2in
\noindent{\large\bf Use of AI Tools}
\vskip 0.1in
\noindent The fiber structure and the idea of explaining grokking through the dynamics of the tangent kernel are the author's. The author also chose the settings treated here, namely deep networks with general, analytic, and one-homogeneous activations, and modular addition. Under the author's direction, Claude (Anthropic), a large language model, was used to develop the theorems and their proofs, to write the code and run the numerical experiments, to search the literature, and to draft and edit the text. The author has verified the proofs, the code, the numerical results, and the references, and takes full responsibility for the content of the paper.

\appendix
\section{Proof of Theorem~\ref{thm:relu}}\label{app:relu}
\paragraph{Preliminaries.} All functions involved are semialgebraic and locally Lipschitz in $\theta$. We use three facts.
\begin{enumerate}[label=(F\arabic*),leftmargin=2.6em,itemsep=2pt,topsep=2pt]
\item \emph{Chain rule.} For a locally Lipschitz semialgebraic $g$ and an absolutely continuous curve $\theta(t)$, for almost every $t$, $\frac{d}{dt}g(\theta(t))=V\dot\theta(t)$ for \emph{every} $V\in\partial g(\theta(t))$ \citep[Theorem~5.8]{davis2020tame}. This holds componentwise for vector-valued $g$, and rows of elements of the Clarke Jacobian are Clarke subgradients of the components.
\item \emph{Nonsmooth Kurdyka--{\L}ojasiewicz inequality.} It holds for semialgebraic functions \citep{bolte2007clarke}.
\item \emph{Sum rule.} Since $z\mapsto\frac12\norm{z-y_i}^2$ is smooth, $\partial L_N(\theta)\subseteq\frac1N\sum_i\{V_i^\top(f_\theta(x_i)-y_i):V_i\in\partial f_\theta(x_i)\}$ \citep{clarke1983optimization}.
\end{enumerate}

\paragraph{Existence and convergence.} $\mathcal U=L_N+\frac\lambda2\norm\cdot^2$ is locally Lipschitz and coercive, so Equation~\ref{eq:incl} has solutions. By (F1), $\frac{d}{dt}\mathcal U(\theta(t))=-\norm{\dot\theta}^2$ almost everywhere, and $\norm{\dot\theta}=\operatorname{dist}(0,\partial\mathcal U(\theta))$. Trajectories are therefore bounded and global. With (F2), the usual argument bounds $\int\norm{\dot\theta}dt$ by a desingularizing function of $\mathcal U(\theta)-\lim\mathcal U$. So the trajectory converges, and the limit is Clarke stationary because $\partial\mathcal U$ has closed graph.

\paragraph{Identities that pass to Clarke elements.} Let $g$ be locally Lipschitz and $V=\lim J_g(\theta_n)$ with $\theta_n\to\theta$ points of differentiability. If $J_g(\theta)\,\ell(\theta)=m(\theta)$ holds at points of differentiability with $\ell,m$ continuous, then $V\ell(\theta)=m(\theta)$. The set of such $V$ is convex, so the identity holds on all of $\partial g(\theta)$. We apply this three times.

\emph{Euler:} $V_x\theta=Lf_\theta(x)$ for all $V_x\in\partial f_\theta(x)$.

\emph{Rescaling:} $V_x\,(u,-w)=0$ for every hidden neuron, where $(u,-w)$ is embedded in $\R^P$.

\emph{Span:} for $\zeta\in\partial L_N(\theta)$ the block $\zeta_{W_\ell}$ equals $H_{\ell-1}(\theta)^\top\Delta$ for some $\Delta$. Indeed, the Clarke subdifferential is generated by limits of gradients along any set of parameters of full measure. We choose the parameters at which every training preactivation is either nonzero or vanishes identically nearby. There the gradients have this form with $\Delta_n$ bounded, $H_{\ell-1}$ is continuous, and the set $\{H_{\ell-1}^\top\Delta\}$ is a linear space.

\paragraph{(a), (b).} Write $\dot\theta=-\zeta-\lambda\theta$ with $\zeta=\frac1N\sum_iV_i^\top(f(x_i)-y_i)$ by (F3). Pairing with $(u,-w)$ and using the rescaling identity gives the balance law; pairing with $\theta$ and using Euler gives the norm law. The span identity for $\ell=1$ gives $P_1\zeta_{W_1}=0$, hence the law for $Z_1$. At $\theta_\infty$, $\lambda W_\ell=-\zeta_{W_\ell}\in\Ran H_{\ell-1}^\top$, so $Z_\ell=0$.

\paragraph{(c).} Fix $t$ in the full-measure set where the inclusion holds and where (F1) applies to $F$. For each $x$ we remove a further null set of times, while the $V_i$ do not depend on $x$. Let $V_N$ stack the $V_i$ from (F3). By (F1), applied with exactly these $V_i$, $\dot F=V_N\dot\theta=-\frac1NV_NV_N^\top(F-y)-\lambda LF$. For any $V_x\in\partial f_\theta(x)$, likewise $\partial_tf_\theta(x)=-\frac1NV_xV_N^\top(F-y)-\lambda Lf_\theta(x)$. These are the two equations from which Theorem~\ref{thm:track-hom} was derived, with $K$ replaced by Equation~\ref{eq:selection} and $Q=L$. At $\theta_\infty$ stationarity gives $\lambda\theta_\infty=-\frac1NV_N^\top(F-y)$ for some selection; multiply by $V_N$ and by $V_x$ and use Euler.

\paragraph{(d).} The proofs of Theorems~\ref{thm:collapse} and~\ref{thm:growth} use only the pairing $\lambda\norm\theta^2=-\frac1N\ip{F-y}{LF}$ at stationary points, homogeneity, and convergence of the flow. \hfill\BlackBox

\section{Modular Addition: Proof of Proposition~\ref{prop:mabundle}}\label{app:bundle}
\paragraph{Fiber over $T$.} By Equation~\ref{eq:target}, $T$ is a sum of $p-1$ rank-one terms $\frac1p\chi_k\otimes\chi_k\otimes\bar\chi_k$. In each mode the $p-1$ factors are distinct characters, hence linearly independent, so all three Kruskal ranks equal $p-1$. Since $3(p-1)\ge2(p-1)+2$, Kruskal's theorem \citep{kruskal1977three} shows that the decomposition with $p-1$ terms is unique up to permutation and rescaling.

\paragraph{Local bundle.} $G$ acts freely and properly on the open set where all $u_r,v_r,w_r$ are nonzero. By the kernel computation in Appendix~\ref{app:kernel}, $\Ker J$ at the orbit equals the tangent space of the orbit, so $\dim_\C\Ker J=2(p-1)$. This is the smallest possible value on that open set, because $G$-orbits always lie in fibers of $\Phi$; hence $J$ has constant rank near the orbit. Linear independence of the factors is an open condition, so Kruskal uniqueness persists and nearby fibers are single orbits up to permutation. Therefore $\Phi$ is locally the quotient by $G$. Writing $\C^*=U(1)\times\R_{>0}$ gives the stated product.

\paragraph{Balanced points.} On an orbit, $\norm{u_r}\norm{v_r}\norm{w_r}$ is constant. By the AM--GM inequality $\frac12(\norm{u_r}^2+\norm{v_r}^2+\norm{w_r}^2)$ is minimal exactly when the three norms agree. At such points $\theta$ is orthogonal to scale directions $(A_ru_r,B_rv_r,C_rw_r)$ with real $A_r+B_r+C_r=0$. It is always orthogonal, in the real inner product, to phase directions. So balanced points are horizontal: $\theta\perp\Npop$.

\paragraph{Horizontal vectors are tangent to the balanced manifold.} The balanced manifold is the common zero set of $\norm{u_r}^2-\norm{v_r}^2$ and $\norm{v_r}^2-\norm{w_r}^2$. Their gradients are scale directions, which lie in $\Npop$. A horizontal vector is orthogonal to them.

\paragraph{Metric.} On the balanced manifold the remaining fiber is the phase group, which acts by unitary maps and transitively. For a unitary $g\in G$ with $\Phi(g\theta)=\Phi(\theta)$ we have $J(g\theta)g=J(\theta)$, hence $K(g\theta)=K(\theta)$. So $K$, and therefore $\gopt$, depends only on $f$. \hfill\BlackBox

\section{Modular Addition: Proofs of Lemma~\ref{lem:reduction} and Theorem~\ref{thm:alignment}}\label{app:alignment}
\subsection{Proof of Lemma~\ref{lem:reduction}}
\paragraph{Symmetric family.} Let $\mathcal M$ be the set of parameters in Equation~\ref{eq:family} with $x_{hj}=x_j$ for $h\in H$ and $x_{-j}=\bar x_j$. The initialization lies in $\mathcal M$. Since $H$ is a multiplicative group, $\eta_{hj}=\eta_j$ and $\eta_{-j}=\bar\eta_j$.

\paragraph{Residual.} On the diagonal $a-b=s$,
\[
f_\theta(a,b,c)=p^{-3/2}\Bigl(\sum_jx_j^3\chi_j(s)\Bigr)\sum_{k\neq0}\chi_k(a+b-c)=\frac{\gamma(s)}{\sqrt p}\,T(a,b,c),\qquad \gamma(s)=\sum_jx_j^3\chi_j(s).
\]
On $\mathcal M$, $\gamma(hs)=\sum_jx_j^3\chi_{hj}(s)=\gamma(s)$, so $\gamma$ is constant on $H$ and equals its average $\sum_j\eta_jx_j^3$. Also $\overline{\gamma(s)}=\sum_jx_{-j}^3\chi_{-j}(s)=\gamma(s)$, so it is real. Hence $T-f=\frac r{\sqrt p}T$ on $\Om$ with $r=\sqrt p-\sum_j\eta_jx_j^3$ real.

\paragraph{The adjoint on the target.} We compute $J_N^*(T|_\Om)$ on $\mathcal M$. The $u_{kj}$ component at $a$ is
\begin{align*}
\sum_{s\in H}\sum_c\overline{v_{kj}(a-s)w_{kj}(c)}\,T(a,a-s,c)
&=\frac{\bar x_j^2}{p}\sum_{s\in H}\bar\chi_{k-j}(a-s)\,\chi_k(2a-s)\\
&=\frac{\bar x_j^2}{p}\,\chi_{k+j}(a)\sum_{s\in H}\chi_{-j}(s)=\frac{m\,\bar\eta_j\bar x_j^2}{p}\,\chi_{k+j}(a).
\end{align*}
The same computation gives $\frac{m\bar\eta_j\bar x_j^2}{p}\chi_{k-j}$ for $v_{kj}$ and $\frac{m\bar\eta_j\bar x_j^2}{p}\bar\chi_k$ for $w_{kj}$. In the coordinates of Equation~\ref{eq:family}, $J_N^*(T|_\Om)$ is therefore the direction
\begin{equation}\label{eq:adjoint}
\delta x_j=\frac{m}{\sqrt p}\,\bar\eta_j\bar x_j^{\,2},
\end{equation}
which is tangent to $\mathcal M$.

\paragraph{Reduced flow.} Since $-\nabla L_N=\frac1NJ_N^*(T-f)|_\Om=\frac{r}{N\sqrt p}J_N^*(T|_\Om)$ and $N=mp$, Equation~\ref{eq:adjoint} gives $\frac{r}{p^2}\bar\eta_j\bar x_j^2$. This is Equation~\ref{eq:reduced}, and $\mathcal M$ is invariant by uniqueness of solutions.

\paragraph{Kernel prediction.} Applying $J$ to Equation~\ref{eq:adjoint} changes $x_j^3$ by $3x_j^2\delta x_j=\frac{3m}{\sqrt p}\bar\eta_j\abs{x_j}^4$. On $\Om$ this yields, by the averaging argument above, $K_{NN}(T|_\Om)=\frac{3m}{p}M\,T|_\Om$. Since $Q\lambda N=3\lambda mp$, we get $A^{-1}T|_\Om=\frac{p}{3m}(M+\lambda p^2)^{-1}T|_\Om$. Applying $K_{\cdot N}$ gives Equation~\ref{eq:krr-closed}. \hfill\BlackBox

\subsection{Proof of Theorem~\ref{thm:alignment}}
\paragraph{(a)} At $t=0$ all $x_j$ are equal and $\sum_j\abs{\eta_j}^2=p/m$ by Parseval, so $\mathcal A(0)=m/p$. By Equation~\ref{eq:krr-closed} with $\lambda=0$, $f^0$ on the diagonal $a-b=s$ equals $\frac mp\sum_j\bar\eta_j\chi_j(s)\,T=\mathbf 1[s\in H]\,T$.

\paragraph{Positivity of $r$.} Since $0\notin H$, $\sum_j\eta_j=\frac1m\sum_{s\in H}\sum_j\chi_j(s)=0$, so $r(0)=\sqrt p$. Let $\lambda>0$ and let $t_1$ be the first zero of $r$. At $t_1$ we have $\sum_j\eta_jx_j^3=\sqrt p$ and $\dot x_j=-\lambda x_j$, so $\dot r(t_1)=3\lambda\sqrt p>0$. This contradicts $r>0$ on $[0,t_1)$.

\paragraph{Exact solution.} With $x_j=e^{-\lambda t}z_j$ and $\frac{d\sigma}{dt}=\frac{r}{p^2}e^{-\lambda t}>0$, Equation~\ref{eq:reduced} becomes $\frac{dz_j}{d\sigma}=\bar\eta_j\bar z_j^2$. For $j=0$ this integrates to $z_0=x_0(0)/(1-x_0(0)\sigma)$. For $j\neq0$, $\frac{d\abs{z_j}}{d\sigma}\le\abs{\eta_j}\abs{z_j}^2$, which gives $\abs{z_j}\le x_0(0)/(1-\abs{\eta_j}x_0(0)\sigma)$. As $x_0(t)=e^{-\lambda t}z_0$, we get $1-x_0(0)\sigma=\delta(t)$ and
\begin{equation}\label{eq:ratio}
\frac{\abs{x_j}}{x_0}\le\frac{\delta}{1-\abs{\eta_j}(1-\delta)}\le\frac{\delta}{1-\ebar}.
\end{equation}

\paragraph{(b)} Let $q_j=\abs{x_j}/x_0=\abs{z_j}/z_0$. For $j\neq0$ with $\eta_j\neq0$, $\frac{d}{d\sigma}\log q_j\le\abs{\eta_j}\abs{z_j}-z_0<0$, because $\abs{z_j}\le z_0$ and $\abs{\eta_j}<1$. At least one such $j$ exists, since $\sum_{j\neq0}\abs{\eta_j}^2=p/m-1>0$. As $\mathcal A=\bigl(1+\sum_{j\neq0}q_j^4\abs{\eta_j}^2\bigr)^{-1}$, it is strictly increasing. (Strictness $\abs{\eta_j}<1$: for $j\neq0$ the numbers $\chi_j(s)$, $s\in H$, are pairwise distinct and $m\ge2$.)

\paragraph{(c)} \emph{Lower barrier.} Suppose $x_0(t)=\xlow$ and $\dot x_0(t)\le0$ for some $t$. Then $r\le\lambda p^2/\xlow<\sqrt p/2$ by Equation~\ref{eq:lambda-cond}. But $\abs{x_j}\le x_0$ gives $\abs{\sum_j\eta_jx_j^3}\le E\xlow^3\le\sqrt p/2$, so $r\ge\sqrt p/2$, a contradiction. Hence $x_0\ge\xlow$ and $\delta(t)\le\frac{x_0(0)}{\xlow}e^{-\lambda t}\to0$. The bound $E\le p/\sqrt m$ is Cauchy--Schwarz with Parseval.

\emph{Kernel error.} The functions $\chi_k(a+b-c)\chi_j(a-b)$ are orthogonal with equal norms, since $(a,b)\mapsto(a+b,a-b)$ is a bijection for odd $p$. Let $D=\sum_{j\neq0}q_j^4\abs{\eta_j}^2$ and $q=\max_{j\neq0}q_j$. By Equation~\ref{eq:krr-closed} with $\lambda=0$,
\[
\frac{\norm{f^0-T}^2}{\norm T^2}=(1-\mathcal A)^2+\mathcal A^2\sum_{j\neq0}q_j^8\abs{\eta_j}^2\le D^2+q^4D\le q^8\Bigl(\frac pm-1\Bigr)\frac pm\le\Bigl(\frac pm\,q^4\Bigr)^2,
\]
using $D\le q^4(p/m-1)$. Insert Equation~\ref{eq:ratio}.

\paragraph{(d)} By (c), $x_j\to0$ for $j\neq0$, so $x_0$ solves $\dot x=\frac{x}{p^2}\bigl(x(\sqrt p-x^3)-\lambda p^2\bigr)+o(1)$. The concave function $x(\sqrt p-x^3)$ exceeds $\lambda p^2$ at $\xlow$: indeed $\xlow^3\le\sqrt p/(2E)\le\sqrt p/2$, as $E\ge\eta_0=1$, so its value there is at least $\xlow\sqrt p/2>\lambda p^2$. Thus $\xlow$ lies strictly between the two positive roots. Since $x_0(t)\ge\xlow$, the asymptotically autonomous scalar equation forces $x_0(t)\to x_+$. Then $f\to\frac{x_+^3}{\sqrt p}T$ and $1-\frac{x_+^3}{\sqrt p}=\frac{\lambda p^{3/2}}{x_+}$.

\paragraph{(e)} Let $\lambda=0$, so $x_j=z_j$. The function $\Gamma(\sigma)=\sum_j\eta_jz_j^3$ satisfies $\Gamma(0)=0$ and $\Gamma'(\sigma)=3\sum_j\abs{\eta_j}^2\abs{z_j}^4\ge3z_0^4$, so it is strictly increasing and unbounded as $\sigma\uparrow1/x_0(0)$. Hence $\sigma(t)$ increases to the unique $\sigma_\infty<1/x_0(0)$ with $\Gamma(\sigma_\infty)=\sqrt p$, and $r>0$ for all finite $t$. At $\sigma_\infty$, $\frac{d\abs{z_j}}{d\sigma}\ge-\abs{\eta_j}\abs{z_j}^2$ keeps every $z_j$ nonzero, so $\lim\mathcal A<1$. Finally, $\Gamma(\sigma)\ge3x_0(0)^4\sigma$ gives $x_0(0)\sigma_\infty\le\frac{\sqrt p}{3x_0(0)^3}\to0$ as $x_0(0)\to\infty$. All ratios $q_j$ then tend to $1$ and $\lim\mathcal A\to m/p$. \hfill\BlackBox

\section{Modular Addition: Proofs of Theorem~\ref{thm:closure} and Theorem~\ref{thm:stability}}\label{app:closure}
Both proofs use a description of the tangent functions at $\theta_\star$, which we give first.

\subsection{Tangent Functions and the Kernel of $J$}\label{app:kernel}
At $\theta_\star$, zero neurons contribute nothing to first order. A variation of the active neurons changes $f$ by a multiple of
\[
\sum_{k\neq0}\bigl[\alpha_k(a)\chi_k(b)\bar\chi_k(c)+\chi_k(a)\beta_k(b)\bar\chi_k(c)+\chi_k(a+b)\,\omega_k(c)\bigr],
\]
with arbitrary functions $\alpha_k,\beta_k,\omega_k$. Take the coefficient of $\bar\chi_k(c)$. For $k\neq0$, multiply it by $\bar\chi_k(a+b)$; the result has the form
\begin{equation}\label{eq:additive}
\alpha(a)+\beta(b)+h(a+b),\qquad \hat h(-k)=0,
\end{equation}
where $\alpha,\beta$ are arbitrary and the constraint reflects the absence of a neuron with frequency zero. For $k=0$ only a term $h(a+b)$ with $\hat h(0)=0$ appears. All values of $c$ are observed, so a tangent function vanishes on $\Om\times\Z_p$ if and only if each of these functions vanishes on $\Om$.

If Equation~\ref{eq:additive} vanishes on all of $\Z_p^2$, then $\alpha,\beta,h$ are constants with zero sum, since their nonconstant frequencies $(i,0)$, $(0,i)$, $(i,i)$ are pairwise distinct. Undoing the normalization, the active part of $\Ker J$ consists of $(A_ku_k,B_kv_k,C_kw_k)$ with $A_k+B_k+C_k=0$, which is the tangent space of the $G$-orbit. The space of functions in Equation~\ref{eq:additive} has complex dimension $3(p-1)+1-1=3p-3$.

\subsection{Proof of Theorem~\ref{thm:closure}}
\paragraph{General $\Om$.} If $\Om$ satisfies Equation~\ref{eq:web}, every tangent function that vanishes on $\Om\times\Z_p$ vanishes identically, so $\Ntr=\Npop$. Conversely, for fixed $k\neq0$ the functions in Equation~\ref{eq:additive} span $3p-3$ dimensions, so $N\ge3p-3$ is necessary for injectivity of evaluation on $\Om$.

\paragraph{Diagonal splits.} Put $b=a-s$ and take the Fourier coefficient in $a$ at frequency $i$. For $i\neq0$, Equation~\ref{eq:additive} vanishes on the diagonal $s$ if and only if
\begin{equation}\label{eq:quadratic}
\hat\alpha_i+\hat h_{i/2}\,z+\hat\beta_i\,z^2=0,\qquad z=\chi_{-i/2}(s),
\end{equation}
with $i/2$ taken modulo $p$. For $i=0$ the condition says that the constants sum to zero, which is the zero function. The values $z$ for distinct $s$ are distinct, and so are the values $z^2$. The constraint $\hat h(-k)=0$ removes the middle term for exactly one $i\neq0$. Counting solutions for each $k\neq0$:
\begin{itemize}[leftmargin=1.4em,itemsep=1pt,topsep=2pt]
\item $m=1$: two dimensions for each of $p-2$ frequencies and one for the exceptional frequency, in total $2p-3$.
\item $m=2$: one dimension for each of $p-2$ frequencies and none for the exceptional one, in total $p-2$.
\item $m\ge3$: a quadratic with three distinct roots is zero, so there are no solutions.
\end{itemize}
For $k=0$ the condition $\hat h_{i/2}z=0$ leaves no solutions. Multiplying by $p-1$ gives $\dim_\C\Sg$.

\paragraph{Representation modes.} Preserving $u_k(a)v_k(b)$ on $\Om$ with $\delta w=0$ is Equation~\ref{eq:quadratic} without the middle term, $\hat\alpha_i+\hat\beta_iz^2=0$ for all $i\neq0$. It has a one-dimensional solution space for each of $p-1$ frequencies if $m=1$, and none if $m\ge2$. These solutions give nonzero functions, so projection onto $\Sg$ preserves the count. \hfill\BlackBox

\subsection{Proof of Theorem~\ref{thm:stability}}
\paragraph{Stationarity.} With only $j=0$ active, $f=\frac{x^3}{\sqrt p}T$ on every diagonal. The computation of Appendix~\ref{app:alignment} with $\eta_0=1$ holds for any offset set, and gives stationarity when $x(\sqrt p-x^3)=\lambda p^2$.

\paragraph{Invariant directions.} By Theorem~\ref{thm:closure}, $\Ntr=\Npop$, which consists of the $G$-directions and all variations of the zero neurons.

\emph{Scales.} Let $X$ be the real diagonal generator of a rescaling. Invariance of $L_N$ gives $\nabla L_N(e^{sX}\theta)=e^{-sX}\nabla L_N(\theta)$. Differentiating at $s=0$ and using $\nabla L_N(\theta_\star)=-\lambda\theta_\star$,
\[
\nabla^2L_N(\theta_\star)X\theta_\star=-X\nabla L_N(\theta_\star)=\lambda X\theta_\star ,
\]
so $X\theta_\star$ is an eigenvector of the regularized Hessian with eigenvalue $2\lambda$.

\emph{Phases.} These are unitary symmetries of the regularized loss, so their orbit consists of stationary points and the eigenvalue is $0$.

\emph{Zero neurons.} The second derivative of $u_rv_rw_r$ at $u_r=v_r=w_r=0$ vanishes, and distinct neurons do not interact in $\nabla^2f$. So $\nabla^2L_N$ annihilates these directions and the eigenvalue is $\lambda$.

These are exact eigenspaces spanning $\Ntr$, so the symmetric Hessian also preserves $\Ntr^\perp$.

\paragraph{Remaining directions.} On $\Ntr^\perp$ the Gauss--Newton term $\frac1NJ_N^*J_N$ is bounded below by some $\mu>0$, uniformly for small $\lambda$ because $x_+\to p^{1/6}$. The residual term is $O(\lambda)$, since $T-f=\frac{\lambda p^{3/2}}{x_+}T$ on $\Om$. So the eigenvalues there are at least $\mu/2$ for small $\lambda$.

\paragraph{Conclusion.} The kernel of the Hessian is exactly the tangent space of the compact phase orbit. The regularized loss is therefore Morse--Bott along this orbit with positive normal Hessian, and its gradient flow converges exponentially to a point of the orbit from a neighborhood of it. \hfill\BlackBox

\section{Numerical Details}\label{app:numerics}
All computations use double precision unless stated otherwise. The code that produces the tables and figures is included as ancillary files.

\paragraph{Teacher--student networks.} The inputs are standard Gaussian. Their support is not compact, in contrast to Section~\ref{sec:prelim}, but the equations for the network function and Theorem~\ref{thm:sampling}(a) hold for them as well. The input dimension is $4$ (activations $z^2$ and $\max(z,0)^2$) or $5$ (ReLU). The target is a network of the same depth and activation with hidden width $2$, scaled so that the labels have root mean square one. The students have depth three and hidden width $8$ or $10$, with $N=24$ samples for $z^2$, $N=40$ for $\max(z,0)^2$, and $N=30$ for ReLU, and $\lambda\in\{10^{-3},10^{-4}\}$. The weights of layer $\ell$ are initialized as independent Gaussians with standard deviation $c/\sqrt{d_{\ell-1}}$, with $c=1$, $1.2$, and $1.6$, respectively. The flow is integrated with an adaptive Dormand--Prince method. Test errors are root mean squares over $800$ fresh inputs. The prediction from the kernel error alone starts at the first time $\tau_0$ after which the root mean square of $\partial_\tau F$ stays below $0.1\,Q$.

\paragraph{Exact equations and rates.} The tanh networks receive a constant input coordinate, which plays the role of a bias in the first layer. The relative residual of Equations~\ref{eq:track-gen} and~\ref{eq:track-hom} is the norm of the difference of both sides divided by the norm of the left side, evaluated at several times along the flow. The network with $18{,}912$ parameters uses $N=64$ and $\lambda=10^{-2}$. End points are computed by integrating the flow for a long time and then applying a damped Newton method to the regularized loss. The relative curvatures are obtained from the full Hessian and from the projected form in Equation~\ref{eq:C}.

\paragraph{Collapse.} The constant $M$ is estimated by maximizing $\norm{F(\theta)}_N$ on the unit sphere from $60$ random initializations. Starting from a trained solution, we increase $\lambda$ in steps of $4\%$ and train for a time $40/\lambda$ at each step, for ReLU until $\norm F_N$ changes by less than $10^{-5}$. We say that the network has collapsed if $\norm F_N<10^{-3}$. The lower bound in Table~\ref{tab:collapse} is the largest value given by part (b) of Theorem~\ref{thm:collapse} along this path. The ReLU networks are trained with gradient descent with step $5\cdot10^{-3}$ or $2.5\cdot10^{-3}$. If a random teacher vanishes on the whole sample, we draw another one.

\paragraph{Sampling, dead neurons, and sliding.} Ranks are computed from singular values with a relative tolerance, and the population rank is estimated from a large independent sample. For the growth rates, we train a network of width one, add a neuron of very small norm along a maximizer of $\Psi$, and fit its exponential growth. For the sliding segments, we run subgradient descent with a small step, average the activity of each neuron over a short window, and use this average as the element of the Clarke Jacobian.

\paragraph{Modular addition.} The complex flows are integrated with a Runge--Kutta method of order $4(5)$, with relative and absolute tolerances $10^{-8}$ and $10^{-10}$ for Figure~\ref{fig:exact}, $10^{-6}$ and $10^{-8}$ for $p=59$, and $10^{-6}$ and $10^{-9}$ for Table~\ref{tab:random}. The kernel error uses the ridge $3\lambda N$. For $p=13$ it is computed from the assembled kernel of size $Np\times Np$. For $p=59$, the kernel is applied without assembling it, and the linear system is solved by the conjugate gradient method, which converges in one step because the target restricted to the data is an eigenvector of the kernel, as shown in Appendix~\ref{app:alignment}. In Table~\ref{tab:random}, the training pairs are drawn without replacement, and each column uses $8$ seeds.

\paragraph{Real networks.} The networks of Figure~\ref{fig:real} have the form $f_\theta(a,b)=\sigma(e_aW_1+e_bW_1')W_2$ with $256$ hidden neurons and $23$ outputs. All weights are initialized as Gaussians with standard deviation $1.5/\sqrt{23}$. We use full-batch gradient descent with step $0.05$ for $z^2$ and $0.1$ for ReLU, single precision for the gradients, and double precision for the parameters. The kernel predictor is computed from the full tangent kernel with ridge $Q\lambda N$. For ReLU, the activity of each neuron on each input is averaged over $600$ steps to approximate the selection kernel. One run per activation is shown.

\bibliography{references}
\end{document}